\documentclass[11pt]{article}

\usepackage[T1]{fontenc}
\usepackage{lmodern}
\usepackage{microtype}

\usepackage[a4paper, margin=2.5cm]{geometry}
\usepackage{setspace}
\usepackage{booktabs}
\usepackage{threeparttable} 
\usepackage{placeins}

\usepackage{array}
\newcolumntype{L}[1]{>{\raggedright\arraybackslash}p{#1}}
\usepackage{longtable}
\usepackage{threeparttablex}
\makeatletter
\newcommand\insertRuledTableNotes{%
  \noalign{\begingroup
  \setlength\TPTL@width{0pt}%
  \renewcommand\LT@entry[2]{\global\advance\TPTL@width by ##2}%
  \@nameuse{LT@\romannumeral\c@LT@tables}%
  \ifdim\TPTL@width<\TPTminimum\relax\global\TPTL@width=\TPTminimum\fi
  \endgroup}%
  \multicolumn{\LT@cols}{c}{%
    \makebox[0pt][c]{%
      \parbox{\TPTL@width}{%
        \let\TPT@hsize\@empty
        \let\TPToverlap\relax
        \vskip\aboverulesep\hrule\@height\heavyrulewidth
        \begin{tablenotes}[\TPTL@optarg]%
          \TPTL@font
          \TPTL@body
        \end{tablenotes}}}}}
\makeatother
\usepackage{graphicx}
\usepackage{tikz}
\usetikzlibrary{arrows.meta, positioning, fit}
\graphicspath{{figures/}}
\usepackage[font=small, labelfont=bf, justification=centering]{caption}
\newcommand{\fignotes}[1]{%
  \par\vspace{2pt}%
  {\footnotesize\begin{minipage}{\linewidth}\emph{Notes:} #1\end{minipage}\par}}

\usepackage{amsmath}

\usepackage{csquotes}
\usepackage[hidelinks, pdfusetitle]{hyperref}
\usepackage[authordate, backend=biber, doi=true,
            isbn=false]{biblatex-chicago}
\IfFileExists{refs_local.bib}{\addbibresource{refs_local.bib}}{}
\DeclareSourcemap{
  \maps[datatype=bibtex]{
    \map{\step[fieldset=language, null]}
    \map{
      \step[fieldset=eventtitle, null]
      \step[fieldset=pubstate, null]
    }
    \map{
      \step[fieldsource=doi, final]
      \step[fieldset=url, null]
      \step[fieldset=urldate, null]
      \step[fieldset=eprint, null]
      \step[fieldset=eprinttype, null]
    }
    \map{
      \step[fieldsource=eprint, final]
      \step[fieldset=url, null]
      \step[fieldset=urldate, null]
    }
    \map{
      \step[fieldsource=doi, match=\regexp{^10\.48550/}, final]
      \step[fieldsource=date, match=\regexp{^(\d{4}).*}, replace=\regexp{$1}]
    }
    \map{
      \step[fieldsource=eprinttype, match=\regexp{(?i)^arxiv$}, final]
      \step[fieldsource=date, match=\regexp{^(\d{4}).*}, replace=\regexp{$1}]
    }
    \map{
      \pertype{article}
      \step[fieldsource=date, match=\regexp{^(\d{4}).*}, replace=\regexp{$1}]
    }
    \map[overwrite]{
      \step[fieldsource=entrykey, match=\regexp{^bisani2004$}, final]
      \step[fieldset=author, fieldvalue={Bisani, Maximilian and Ney, Hermann}]
      \step[fieldset=pages, fieldvalue={I-409--I-412}]
    }
    \map{
      \pertype{dataset}
      \step[typesource=dataset, typetarget=misc]
      \step[fieldsource=publisher, fieldtarget=organization]
    }
  }
}
\appto{\bibsetup}{\raggedright}
\usepackage[strings,nohyphen]{underscore}
\usepackage{upquote}
\usepackage{pdflscape}

\newcommand{\keywords}[1]{%
  \par\smallskip
  {\small\leftskip=\leftmargini \rightskip=\leftmargini
   \noindent\emph{Keywords:} #1\par}}
\newcommand{\jelcodes}[1]{%
  {\small\leftskip=\leftmargini \rightskip=\leftmargini
   \noindent\emph{JEL codes:} #1\par}}

\newcommand{\startappendices}{%
  \appendix
  \counterwithin{table}{section}
  \counterwithin{figure}{section}}

\usepackage{xcolor}
\newif\ifgtreviewed
\gtreviewedtrue

\newcommand{\nPagesT}{60}
\newcommand{\nPagesX}{60}
\newcommand{\nPages}{120}
\newcommand{\nSourcesT}{6}
\newcommand{\nClustersT}{33}

\newcommand{\nClustersX}{33}

\newcommand{\nRunsLLM}{72}

\newcommand{\nArms}{6}
\newcommand{\nDraws}{10,000}
\newcommand{\nFamily}{12}

\newcommand{\cerTagenticHaiku}{0.077}
\newcommand{\cerTagenticHaikuLo}{0.056}
\newcommand{\cerTagenticHaikuHi}{0.102}
\newcommand{\cerRawTagenticHaiku}{0.131}
\newcommand{\cerRawTagenticHaikuLo}{0.108}
\newcommand{\cerRawTagenticHaikuHi}{0.158}
\newcommand{\werTagenticHaiku}{0.227}

\newcommand{\cerTagenticKimi}{0.045}
\newcommand{\cerTagenticKimiLo}{0.033}
\newcommand{\cerTagenticKimiHi}{0.059}
\newcommand{\cerRawTagenticKimi}{0.092}
\newcommand{\cerRawTagenticKimiLo}{0.073}
\newcommand{\cerRawTagenticKimiHi}{0.114}
\newcommand{\werTagenticKimi}{0.173}

\newcommand{\cerTagenticLuna}{0.175}
\newcommand{\cerTagenticLunaLo}{0.147}
\newcommand{\cerTagenticLunaHi}{0.202}
\newcommand{\cerRawTagenticLuna}{0.216}
\newcommand{\cerRawTagenticLunaLo}{0.186}
\newcommand{\cerRawTagenticLunaHi}{0.246}
\newcommand{\werTagenticLuna}{0.324}

\newcommand{\cerTagenticOpus}{0.028}
\newcommand{\cerTagenticOpusLo}{0.021}
\newcommand{\cerTagenticOpusHi}{0.036}
\newcommand{\cerRawTagenticOpus}{0.060}
\newcommand{\cerRawTagenticOpusLo}{0.048}
\newcommand{\cerRawTagenticOpusHi}{0.073}
\newcommand{\werTagenticOpus}{0.126}

\newcommand{\cerTagenticQwen}{0.059}
\newcommand{\cerTagenticQwenLo}{0.045}
\newcommand{\cerTagenticQwenHi}{0.078}
\newcommand{\cerRawTagenticQwen}{0.112}
\newcommand{\cerRawTagenticQwenLo}{0.091}
\newcommand{\cerRawTagenticQwenHi}{0.134}
\newcommand{\werTagenticQwen}{0.206}

\newcommand{\cerTagenticSol}{0.025}
\newcommand{\cerTagenticSolLo}{0.016}
\newcommand{\cerTagenticSolHi}{0.039}
\newcommand{\cerRawTagenticSol}{0.057}
\newcommand{\cerRawTagenticSolLo}{0.044}
\newcommand{\cerRawTagenticSolHi}{0.073}
\newcommand{\werTagenticSol}{0.113}

\newcommand{\cerTkrakenCatmusPrint}{0.250}
\newcommand{\cerTkrakenCatmusPrintLo}{0.219}
\newcommand{\cerTkrakenCatmusPrintHi}{0.280}
\newcommand{\cerRawTkrakenCatmusPrint}{0.284}
\newcommand{\cerRawTkrakenCatmusPrintLo}{0.254}
\newcommand{\cerRawTkrakenCatmusPrintHi}{0.312}
\newcommand{\werTkrakenCatmusPrint}{0.541}

\newcommand{\cerToneshotstdHaiku}{0.137}
\newcommand{\cerToneshotstdHaikuLo}{0.096}
\newcommand{\cerToneshotstdHaikuHi}{0.177}
\newcommand{\cerRawToneshotstdHaiku}{0.181}
\newcommand{\cerRawToneshotstdHaikuLo}{0.140}
\newcommand{\cerRawToneshotstdHaikuHi}{0.220}
\newcommand{\werToneshotstdHaiku}{0.275}

\newcommand{\cerToneshotstdKimi}{0.112}
\newcommand{\cerToneshotstdKimiLo}{0.067}
\newcommand{\cerToneshotstdKimiHi}{0.165}
\newcommand{\cerRawToneshotstdKimi}{0.146}
\newcommand{\cerRawToneshotstdKimiLo}{0.103}
\newcommand{\cerRawToneshotstdKimiHi}{0.195}
\newcommand{\werToneshotstdKimi}{0.250}

\newcommand{\cerToneshotstdLuna}{0.184}
\newcommand{\cerToneshotstdLunaLo}{0.161}
\newcommand{\cerToneshotstdLunaHi}{0.206}
\newcommand{\cerRawToneshotstdLuna}{0.225}
\newcommand{\cerRawToneshotstdLunaLo}{0.198}
\newcommand{\cerRawToneshotstdLunaHi}{0.252}
\newcommand{\werToneshotstdLuna}{0.324}

\newcommand{\cerToneshotstdOpus}{0.046}
\newcommand{\cerToneshotstdOpusLo}{0.032}
\newcommand{\cerToneshotstdOpusHi}{0.065}
\newcommand{\cerRawToneshotstdOpus}{0.079}
\newcommand{\cerRawToneshotstdOpusLo}{0.062}
\newcommand{\cerRawToneshotstdOpusHi}{0.099}
\newcommand{\werToneshotstdOpus}{0.170}

\newcommand{\cerToneshotstdQwen}{0.068}
\newcommand{\cerToneshotstdQwenLo}{0.047}
\newcommand{\cerToneshotstdQwenHi}{0.095}
\newcommand{\cerRawToneshotstdQwen}{0.110}
\newcommand{\cerRawToneshotstdQwenLo}{0.087}
\newcommand{\cerRawToneshotstdQwenHi}{0.136}
\newcommand{\werToneshotstdQwen}{0.214}

\newcommand{\cerToneshotstdSol}{0.035}
\newcommand{\cerToneshotstdSolLo}{0.021}
\newcommand{\cerToneshotstdSolHi}{0.060}
\newcommand{\cerRawToneshotstdSol}{0.066}
\newcommand{\cerRawToneshotstdSolLo}{0.049}
\newcommand{\cerRawToneshotstdSolHi}{0.092}
\newcommand{\werToneshotstdSol}{0.147}

\newcommand{\cerTsweepHaiku}{0.064}
\newcommand{\cerTsweepHaikuLo}{0.048}
\newcommand{\cerTsweepHaikuHi}{0.083}
\newcommand{\cerRawTsweepHaiku}{0.116}
\newcommand{\cerRawTsweepHaikuLo}{0.097}
\newcommand{\cerRawTsweepHaikuHi}{0.137}
\newcommand{\werTsweepHaiku}{0.216}

\newcommand{\cerTsweepKimi}{0.053}
\newcommand{\cerTsweepKimiLo}{0.035}
\newcommand{\cerTsweepKimiHi}{0.080}
\newcommand{\cerRawTsweepKimi}{0.096}
\newcommand{\cerRawTsweepKimiLo}{0.073}
\newcommand{\cerRawTsweepKimiHi}{0.127}
\newcommand{\werTsweepKimi}{0.174}

\newcommand{\cerTsweepLuna}{0.168}
\newcommand{\cerTsweepLunaLo}{0.147}
\newcommand{\cerTsweepLunaHi}{0.189}
\newcommand{\cerRawTsweepLuna}{0.210}
\newcommand{\cerRawTsweepLunaLo}{0.185}
\newcommand{\cerRawTsweepLunaHi}{0.236}
\newcommand{\werTsweepLuna}{0.319}

\newcommand{\cerTsweepOpus}{0.028}
\newcommand{\cerTsweepOpusLo}{0.019}
\newcommand{\cerTsweepOpusHi}{0.040}
\newcommand{\cerRawTsweepOpus}{0.061}
\newcommand{\cerRawTsweepOpusLo}{0.048}
\newcommand{\cerRawTsweepOpusHi}{0.076}
\newcommand{\werTsweepOpus}{0.122}

\newcommand{\cerTsweepQwen}{0.063}
\newcommand{\cerTsweepQwenLo}{0.047}
\newcommand{\cerTsweepQwenHi}{0.080}
\newcommand{\cerRawTsweepQwen}{0.113}
\newcommand{\cerRawTsweepQwenLo}{0.094}
\newcommand{\cerRawTsweepQwenHi}{0.134}
\newcommand{\werTsweepQwen}{0.212}

\newcommand{\cerTsweepSol}{0.024}
\newcommand{\cerTsweepSolLo}{0.015}
\newcommand{\cerTsweepSolHi}{0.038}
\newcommand{\cerRawTsweepSol}{0.057}
\newcommand{\cerRawTsweepSolLo}{0.044}
\newcommand{\cerRawTsweepSolHi}{0.072}
\newcommand{\werTsweepSol}{0.114}

\newcommand{\cerTtesseractTesseract}{0.216}
\newcommand{\cerTtesseractTesseractLo}{0.180}
\newcommand{\cerTtesseractTesseractHi}{0.255}
\newcommand{\cerRawTtesseractTesseract}{0.258}
\newcommand{\cerRawTtesseractTesseractLo}{0.219}
\newcommand{\cerRawTtesseractTesseractHi}{0.301}
\newcommand{\werTtesseractTesseract}{0.431}

\newcommand{\entryFXagenticHaikuTab}{0.798}

\newcommand{\entryFXagenticHaikuLoTab}{0.742}

\newcommand{\entryFXagenticHaikuHiTab}{0.851}

\newcommand{\entryFXagenticKimi}{.867}
\newcommand{\entryFXagenticKimiTab}{0.867}

\newcommand{\entryFXagenticKimiLoTab}{0.827}

\newcommand{\entryFXagenticKimiHiTab}{0.905}

\newcommand{\entryFXagenticLuna}{.673}
\newcommand{\entryFXagenticLunaTab}{0.673}

\newcommand{\entryFXagenticLunaLoTab}{0.621}

\newcommand{\entryFXagenticLunaHiTab}{0.725}

\newcommand{\entryFXagenticOpus}{.905}
\newcommand{\entryFXagenticOpusTab}{0.905}

\newcommand{\entryFXagenticOpusLoTab}{0.870}

\newcommand{\entryFXagenticOpusHiTab}{0.937}

\newcommand{\entryFXagenticQwenTab}{0.824}

\newcommand{\entryFXagenticQwenLoTab}{0.774}

\newcommand{\entryFXagenticQwenHiTab}{0.871}

\newcommand{\entryFXagenticSol}{.948}
\newcommand{\entryFXagenticSolTab}{0.948}

\newcommand{\entryFXagenticSolLoTab}{0.917}

\newcommand{\entryFXagenticSolHiTab}{0.972}

\newcommand{\entryFXglinerTwoGlinerTwo}{.133}
\newcommand{\entryFXglinerTwoGlinerTwoTab}{0.133}

\newcommand{\entryFXglinerTwoGlinerTwoLoTab}{0.091}

\newcommand{\entryFXglinerTwoGlinerTwoHiTab}{0.176}
\newcommand{\fieldFXglinerTwoGlinerTwo}{.054}

\newcommand{\entryFXoneshotstdHaikuTab}{0.796}

\newcommand{\entryFXoneshotstdHaikuLoTab}{0.741}

\newcommand{\entryFXoneshotstdHaikuHiTab}{0.849}

\newcommand{\entryFXoneshotstdKimiTab}{0.824}

\newcommand{\entryFXoneshotstdKimiLoTab}{0.768}

\newcommand{\entryFXoneshotstdKimiHiTab}{0.877}

\newcommand{\entryFXoneshotstdLuna}{.682}
\newcommand{\entryFXoneshotstdLunaTab}{0.682}

\newcommand{\entryFXoneshotstdLunaLoTab}{0.625}

\newcommand{\entryFXoneshotstdLunaHiTab}{0.736}

\newcommand{\entryFXoneshotstdOpus}{.885}
\newcommand{\entryFXoneshotstdOpusTab}{0.885}

\newcommand{\entryFXoneshotstdOpusLoTab}{0.845}

\newcommand{\entryFXoneshotstdOpusHiTab}{0.921}

\newcommand{\entryFXoneshotstdQwen}{.784}
\newcommand{\entryFXoneshotstdQwenTab}{0.784}

\newcommand{\entryFXoneshotstdQwenLoTab}{0.734}

\newcommand{\entryFXoneshotstdQwenHiTab}{0.832}

\newcommand{\entryFXoneshotstdSol}{.903}
\newcommand{\entryFXoneshotstdSolTab}{0.903}

\newcommand{\entryFXoneshotstdSolLoTab}{0.867}

\newcommand{\entryFXoneshotstdSolHiTab}{0.935}

\newcommand{\entryFXsweepHaikuTab}{0.800}

\newcommand{\entryFXsweepHaikuLoTab}{0.743}

\newcommand{\entryFXsweepHaikuHiTab}{0.854}

\newcommand{\entryFXsweepKimiTab}{0.861}

\newcommand{\entryFXsweepKimiLoTab}{0.818}

\newcommand{\entryFXsweepKimiHiTab}{0.901}

\newcommand{\entryFXsweepLuna}{.701}
\newcommand{\entryFXsweepLunaTab}{0.701}

\newcommand{\entryFXsweepLunaLoTab}{0.654}

\newcommand{\entryFXsweepLunaHiTab}{0.747}

\newcommand{\entryFXsweepOpus}{.916}
\newcommand{\entryFXsweepOpusTab}{0.916}

\newcommand{\entryFXsweepOpusLoTab}{0.884}

\newcommand{\entryFXsweepOpusHiTab}{0.945}

\newcommand{\entryFXsweepQwenTab}{0.809}

\newcommand{\entryFXsweepQwenLoTab}{0.760}

\newcommand{\entryFXsweepQwenHiTab}{0.856}

\newcommand{\entryFXsweepSol}{.946}
\newcommand{\entryFXsweepSolTab}{0.946}

\newcommand{\entryFXsweepSolLoTab}{0.916}

\newcommand{\entryFXsweepSolHiTab}{0.971}
\newcommand{\fieldFXsweepSol}{.885}

\newcommand{\effStdTSol}{-0.011}
\newcommand{\effStdTSolLo}{-0.035}
\newcommand{\effStdTSolHi}{0.004}

\newcommand{\effStdTSolPholmTab}{1.000}
\newcommand{\effStdTLuna}{-0.009}
\newcommand{\effStdTLunaLo}{-0.026}
\newcommand{\effStdTLunaHi}{0.012}

\newcommand{\effStdTLunaPholmTab}{1.000}
\newcommand{\effStdTOpus}{-0.019}
\newcommand{\effStdTOpusLo}{-0.037}
\newcommand{\effStdTOpusHi}{-0.006}

\newcommand{\effStdTOpusPholmTab}{0.194}
\newcommand{\effStdTHaiku}{-0.060}
\newcommand{\effStdTHaikuLo}{-0.103}
\newcommand{\effStdTHaikuHi}{-0.019}

\newcommand{\effStdTHaikuPholm}{.037}
\newcommand{\effStdTHaikuPholmTab}{0.037}
\newcommand{\effStdTQwen}{-0.009}
\newcommand{\effStdTQwenLo}{-0.028}
\newcommand{\effStdTQwenHi}{0.007}

\newcommand{\effStdTQwenPholmTab}{1.000}
\newcommand{\effStdTKimi}{-0.068}
\newcommand{\effStdTKimiLo}{-0.118}
\newcommand{\effStdTKimiHi}{-0.025}

\newcommand{\effStdTKimiPholm}{.057}
\newcommand{\effStdTKimiPholmTab}{0.057}
\newcommand{\effStdXSol}{.045}
\newcommand{\effStdXSolTab}{0.045}
\newcommand{\effStdXSolLo}{.024}
\newcommand{\effStdXSolLoTab}{0.024}
\newcommand{\effStdXSolHi}{.069}
\newcommand{\effStdXSolHiTab}{0.069}

\newcommand{\effStdXSolPholm}{.002}
\newcommand{\effStdXSolPholmTab}{0.002}
\newcommand{\effStdXLuna}{-.010}
\newcommand{\effStdXLunaTab}{-0.010}

\newcommand{\effStdXLunaLoTab}{-0.053}

\newcommand{\effStdXLunaHiTab}{0.035}

\newcommand{\effStdXLunaPholmTab}{1.000}
\newcommand{\effStdXOpus}{.020}
\newcommand{\effStdXOpusTab}{0.020}

\newcommand{\effStdXOpusLoTab}{0.002}

\newcommand{\effStdXOpusHiTab}{0.041}

\newcommand{\effStdXOpusPholmTab}{0.276}
\newcommand{\effStdXHaiku}{.001}
\newcommand{\effStdXHaikuTab}{0.001}

\newcommand{\effStdXHaikuLoTab}{-0.035}

\newcommand{\effStdXHaikuHiTab}{0.035}

\newcommand{\effStdXHaikuPholmTab}{1.000}
\newcommand{\effStdXQwen}{.039}
\newcommand{\effStdXQwenTab}{0.039}

\newcommand{\effStdXQwenLoTab}{-0.007}

\newcommand{\effStdXQwenHiTab}{0.090}

\newcommand{\effStdXQwenPholmTab}{0.660}
\newcommand{\effStdXKimi}{.043}
\newcommand{\effStdXKimiTab}{0.043}

\newcommand{\effStdXKimiLoTab}{0.005}

\newcommand{\effStdXKimiHiTab}{0.084}

\newcommand{\effStdXKimiPholmTab}{0.257}

\newcommand{\effSweepTSol}{-0.001}
\newcommand{\effSweepTSolLo}{-0.003}
\newcommand{\effSweepTSolHi}{0.001}

\newcommand{\effSweepTSolPholmTab}{1.000}
\newcommand{\effSweepTLuna}{-0.007}
\newcommand{\effSweepTLunaLo}{-0.027}
\newcommand{\effSweepTLunaHi}{0.011}

\newcommand{\effSweepTLunaPholmTab}{1.000}
\newcommand{\effSweepTOpus}{0.000}
\newcommand{\effSweepTOpusLo}{-0.007}
\newcommand{\effSweepTOpusHi}{0.007}

\newcommand{\effSweepTOpusPholmTab}{1.000}
\newcommand{\effSweepTHaiku}{-0.013}
\newcommand{\effSweepTHaikuLo}{-0.037}
\newcommand{\effSweepTHaikuHi}{0.008}
\newcommand{\effSweepTHaikuNoPilot}{-0.014}
\newcommand{\effSweepTHaikuNoPilotLo}{-0.037}
\newcommand{\effSweepTHaikuNoPilotHi}{0.002}

\newcommand{\effSweepTHaikuPholmTab}{1.000}
\newcommand{\effSweepTQwen}{0.003}
\newcommand{\effSweepTQwenLo}{-0.011}
\newcommand{\effSweepTQwenHi}{0.018}

\newcommand{\effSweepTQwenPholmTab}{1.000}
\newcommand{\effSweepTKimi}{0.008}
\newcommand{\effSweepTKimiLo}{-0.004}
\newcommand{\effSweepTKimiHi}{0.031}

\newcommand{\effSweepTKimiPholmTab}{1.000}

\newcommand{\effSweepXSolTab}{-0.002}

\newcommand{\effSweepXSolLoTab}{-0.016}

\newcommand{\effSweepXSolHiTab}{0.014}

\newcommand{\effSweepXSolPholmTab}{1.000}
\newcommand{\effSweepXLuna}{.028}
\newcommand{\effSweepXLunaTab}{0.028}
\newcommand{\effSweepXLunaLo}{-.003}
\newcommand{\effSweepXLunaLoTab}{-0.003}
\newcommand{\effSweepXLunaHi}{.061}
\newcommand{\effSweepXLunaHiTab}{0.061}
\newcommand{\effSweepXLunaNoPilot}{.024}

\newcommand{\effSweepXLunaNoPilotLo}{-.008}

\newcommand{\effSweepXLunaNoPilotHi}{.059}

\newcommand{\effSweepXLunaPholm}{.966}
\newcommand{\effSweepXLunaPholmTab}{0.966}

\newcommand{\effSweepXOpusTab}{0.011}

\newcommand{\effSweepXOpusLoTab}{-0.001}

\newcommand{\effSweepXOpusHiTab}{0.026}

\newcommand{\effSweepXOpusPholmTab}{1.000}

\newcommand{\effSweepXHaikuTab}{0.003}

\newcommand{\effSweepXHaikuLoTab}{-0.026}

\newcommand{\effSweepXHaikuHiTab}{0.030}

\newcommand{\effSweepXHaikuPholmTab}{1.000}

\newcommand{\effSweepXQwenTab}{-0.015}

\newcommand{\effSweepXQwenLoTab}{-0.062}

\newcommand{\effSweepXQwenHiTab}{0.031}

\newcommand{\effSweepXQwenPholmTab}{1.000}

\newcommand{\effSweepXKimiTab}{-0.006}

\newcommand{\effSweepXKimiLoTab}{-0.037}

\newcommand{\effSweepXKimiHiTab}{0.023}

\newcommand{\effSweepXKimiPholmTab}{1.000}

\newcommand{\costkTagenticHaiku}{5.17}
\newcommand{\costkTagenticHaikuDisc}{5.17}

\newcommand{\costkTagenticKimi}{912.10}

\newcommand{\costkTagenticLuna}{4.35}

\newcommand{\costkTagenticSol}{128.83}
\newcommand{\costkTagenticSolDisc}{64.41}

\newcommand{\costkToneshotstdHaiku}{2.10}
\newcommand{\costkToneshotstdHaikuDisc}{1.05}

\newcommand{\costkToneshotstdKimi}{97.55}

\newcommand{\costkToneshotstdLuna}{2.07}

\newcommand{\costkToneshotstdSol}{47.41}
\newcommand{\costkToneshotstdSolDisc}{23.71}

\newcommand{\costkTsweepKimi}{2,179.19}

\newcommand{\costkXagenticSol}{119.25}

\newcommand{\costkXoneshotstdSol}{45.78}

\newcommand{\toolsTSol}{9.66}
\newcommand{\toolsTSolMedian}{8}

\newcommand{\shareViewToolTSolPct}{94\%}

\newcommand{\toolsTLuna}{3.73}
\newcommand{\toolsTLunaMedian}{3}

\newcommand{\shareViewToolTLunaPct}{48\%}

\newcommand{\toolsTOpus}{7.33}
\newcommand{\toolsTOpusMedian}{4}

\newcommand{\shareViewToolTOpusPct}{75\%}

\newcommand{\toolsTHaiku}{5.12}
\newcommand{\toolsTHaikuMedian}{4}

\newcommand{\shareViewToolTHaikuPct}{57\%}

\newcommand{\toolsTQwen}{17.43}
\newcommand{\toolsTQwenMedian}{16}

\newcommand{\shareViewToolTQwenPct}{98\%}

\newcommand{\toolsTKimi}{19.29}
\newcommand{\toolsTKimiMedian}{16}

\newcommand{\shareViewToolTKimiPct}{97\%}

\newcommand{\toolsXSol}{8.14}

\newcommand{\shareViewToolXSolPct}{74\%}

\newcommand{\toolsXLuna}{6.72}

\newcommand{\shareViewToolXLunaPct}{48\%}

\newcommand{\toolsXOpus}{7.22}

\newcommand{\shareViewToolXOpusPct}{54\%}

\newcommand{\toolsXHaiku}{5.83}

\newcommand{\shareViewToolXHaikuPct}{52\%}

\newcommand{\toolsXQwen}{10.93}

\newcommand{\shareViewToolXQwenPct}{97\%}

\newcommand{\toolsXKimi}{14.07}

\newcommand{\shareViewToolXKimiPct}{90\%}

\newcommand{\rhoToolsTLuna}{-.03}

\newcommand{\rhoToolsTOpus}{-.31}

\newcommand{\rhoToolsTHaiku}{-.21}

\newcommand{\rhoToolsTAll}{-.16}

\newcommand{\rhoToolsXAll}{.01}

\newcommand{\effStdTSolReich}{0.014}

\newcommand{\effStdTLunaReich}{-0.086}
\newcommand{\effStdTLunaWhitaker}{0.053}

\newcommand{\effStdTOpusReich}{-0.057}

\newcommand{\effStdTHaikuMichelin}{-0.018}

\newcommand{\effStdTHaikuReich}{-0.318}

\newcommand{\effStdTQwenReich}{-0.062}

\newcommand{\effStdTKimiMichelin}{-0.173}
\newcommand{\effStdTKimiRecipe}{-0.064}
\newcommand{\effStdTKimiReich}{-0.076}
\newcommand{\effStdTKimiWhitaker}{-0.086}

\newcommand{\effStdXSolGreif}{.039}

\newcommand{\effStdXSolRecipe}{.000}

\newcommand{\effStdXSolReich}{.086}

\newcommand{\effStdXSolWhitaker}{.144}

\newcommand{\effStdXHaikuWhitaker}{.017}

\newcommand{\effStdXKimiReich}{.095}

\newcommand{\effStdXKimiWhitaker}{.111}

\newcommand{\cerTagenticHaikuReich}{0.241}

\newcommand{\cerTagenticLunaReich}{0.712}

\newcommand{\cerToneshotstdHaikuReich}{0.559}

\newcommand{\cerToneshotstdLunaReich}{0.798}

\newcommand{\cerTsweepHaikuReich}{0.151}

\newcommand{\effStdTSolNoReichOne}{-0.014}
\newcommand{\effStdTSolNoReichOneLo}{-0.038}
\newcommand{\effStdTSolNoReichOneHi}{-0.004}
\newcommand{\effStdTSolFold}{-0.008}

\newcommand{\effStdTOpusFold}{-0.012}
\newcommand{\effStdTOpusFoldLo}{-0.030}
\newcommand{\effStdTOpusFoldHi}{0.000}
\newcommand{\effStdTHaikuNoReichOne}{-0.059}
\newcommand{\effStdTHaikuNoReichOneLo}{-0.101}
\newcommand{\effStdTHaikuNoReichOneHi}{-0.017}
\newcommand{\effStdTHaikuFold}{-0.063}

\newcommand{\effStdTKimiNoTrunc}{-0.020}
\newcommand{\effStdTKimiNoTruncLo}{-0.044}
\newcommand{\effStdTKimiNoTruncHi}{-0.003}

\newcommand{\nKimiTrunc}{8}
\newcommand{\longsShareFoldOpus}{37\%}

\newcommand{\nNearEmptyOneshot}{18}
\newcommand{\nNearEmptyAgentic}{4}
\newcommand{\nNearEmptyOneshotReich}{17}
\newcommand{\nNearEmptyOneshotSol}{1}

\newcommand{\nNearEmptyOneshotLuna}{11}
\newcommand{\nNearEmptyAgenticLuna}{3}

\newcommand{\nNearEmptyOneshotHaiku}{6}
\newcommand{\nNearEmptyAgenticHaiku}{1}

\newcommand{\nPageRunsT}{720}

\newcommand{\nLongsPages}{28}
\newcommand{\longsGT}{155.07}
\newcommand{\longsTagenticHaiku}{6.71}

\newcommand{\longsTagenticKimi}{23.64}

\newcommand{\longsTagenticLuna}{3.77}

\newcommand{\longsTagenticOpus}{61.11}

\newcommand{\longsTagenticQwen}{41.20}

\newcommand{\longsTagenticSol}{26.05}

\newcommand{\longsTkrakenCatmusPrint}{0.00}

\newcommand{\longsToneshotstdHaiku}{13.34}

\newcommand{\longsToneshotstdKimi}{8.29}

\newcommand{\longsToneshotstdLuna}{6.27}

\newcommand{\longsToneshotstdOpus}{5.79}

\newcommand{\longsToneshotstdQwen}{51.46}

\newcommand{\longsToneshotstdSol}{15.66}

\newcommand{\longsTtesseractTesseract}{117.21}

\newcommand{\markupRatioagenticKimi}{2.06}
\newcommand{\markupRatioagenticLuna}{1.24}
\newcommand{\markupRatioagenticOpus}{2.17}
\newcommand{\markupRatioagenticQwen}{1.88}
\newcommand{\markupRatioagenticSol}{2.29}

\newcommand{\markupRatiooneshotstdKimi}{1.30}
\newcommand{\markupRatiooneshotstdLuna}{1.23}
\newcommand{\markupRatiooneshotstdOpus}{1.70}
\newcommand{\markupRatiooneshotstdQwen}{1.61}
\newcommand{\markupRatiooneshotstdSol}{1.87}

\newcommand{\markupRatiosweepSol}{2.37}
\newcommand{\markupRatiotesseractTesseract}{1.20}

\newcommand{\wallTagenticHaiku}{27}
\newcommand{\wallTagenticKimi}{625}

\newcommand{\wallTagenticSol}{104}
\newcommand{\wallToneshotstdHaiku}{11}
\newcommand{\wallToneshotstdKimi}{118}

\newcommand{\wallToneshotstdSol}{42}

\newcommand{\costRatioMinT}{2.10}
\newcommand{\costRatioMaxT}{9.35}
\newcommand{\costRatioMinX}{1.97}
\newcommand{\costRatioMaxX}{4.74}
\newcommand{\sweepRatioMin}{1.12}
\newcommand{\sweepRatioMax}{2.86}

\newcommand{\hwMainTMin}{0.015}
\newcommand{\hwMainTMax}{0.047}
\newcommand{\hwMainXMin}{.019}
\newcommand{\hwMainXMax}{.048}

\newcommand{\rhoDensTSol}{-.28}
\newcommand{\rhoDensTSolLo}{-.50}
\newcommand{\rhoDensTSolHi}{-.05}
\newcommand{\rhoDensTLuna}{.37}
\newcommand{\rhoDensTLunaLo}{.08}
\newcommand{\rhoDensTLunaHi}{.62}
\newcommand{\rhoDensTOpus}{.06}

\newcommand{\rhoDensTHaiku}{.33}
\newcommand{\rhoDensTHaikuLo}{.04}
\newcommand{\rhoDensTHaikuHi}{.57}
\newcommand{\rhoDensTQwen}{.19}

\newcommand{\rhoDensTKimi}{-.04}

\newcommand{\rhoDensTAll}{.12}
\newcommand{\rhoDensTAllLo}{.02}
\newcommand{\rhoDensTAllHi}{.23}

\newcommand{\rhoDensXLuna}{-.19}

\newcommand{\rhoDensXHaiku}{.20}

\newcommand{\rhoDensXAll}{.05}
\newcommand{\rhoDensXAllLo}{-.05}
\newcommand{\rhoDensXAllHi}{.15}

\newcommand{\nSoftCapPageRuns}{62}
\newcommand{\nHardCapPageRuns}{8}
\newcommand{\nCappedPageRunsTotal}{2,880}
\newcommand{\pageCostMaxOverMean}{22.9}

\newcommand{\gtPagesCorrected}{111}
\newcommand{\gtPagesUnchanged}{9}

\newcommand{\gtDraftCerTGreif}{0.050}
\newcommand{\gtDraftCerTMichelin}{0.003}
\newcommand{\gtDraftCerTRecipe}{0.036}
\newcommand{\gtDraftCerTReich}{0.072}
\newcommand{\gtDraftCerTWhitaker}{0.001}
\newcommand{\gtDraftCerT}{0.029}

\newcommand{\gtDraftEntryFXRecipe}{1.000}

\newcommand{\gtDraftFieldFXRecipe}{.967}

\newcommand{\gtDraftEntryFXWhitaker}{.920}

\newcommand{\gtDraftFieldFXWhitaker}{.843}

\newcommand{\gtDraftEntryFX}{.972}

\newcommand{\gtDraftFieldFX}{.935}

\title{Agents in the Archive: Does an Agentic Loop Improve LLM Transcription and
Extraction of Historical Print?}

\author{Paul G\"otz\thanks{Sociological Institute (SUZ), University of
Zurich. Correspondence: goetz@soziologie.uzh.ch.}}

\date{November 2026}

\begin{document}

\maketitle

\begin{abstract}
When digitizing historical sources with Large Language Models, researchers usually let
the model process a page in one request. But does performance improve if the model
checks its output against the page? I introduce Mabillon, an open-source agent that
zooms in on uncertain areas of each page and checks its output before going on to the
next. On \nPages{} printed pages from six sources including gazettes and city
directories, it is compared with one call of the same model for six models, with the
image and schema unchanged and the prompt differing only in the loop instructions. Two of the \nFamily{} comparisons are significant
after correction for multiple comparisons, both driven by sources where one call clearly
failed, producing a near-empty transcription or leaving out entries from its extraction.
Claude Haiku~5.5 lowers its character error rate in transcription from
\cerToneshotstdHaiku{} to \cerTagenticHaiku{}, and GPT-6.1 Sol raises F1 over extracted
entries from \entryFXoneshotstdSol{} to \entryFXagenticSol{}. In the other comparisons,
the agent costs \costRatioMinX{} to \costRatioMaxT{} times as much with no significant
gain. Model choice matters more than workflow. With one call, character error rates
range from \cerToneshotstdSol{} to \cerToneshotstdLuna{} across models, compared to
\cerTtesseractTesseract{} with the Tesseract OCR engine. For historians, the agent is
worth testing where a pilot shows such errors. Elsewhere, a good model and a random,
hand-checked sample are more important for valid estimates.
\end{abstract}

 \jelcodes{N01; C81; C45}

\clearpage

\section{Introduction}
\label{sec:introduction}

On page 342 of a March 1841 issue of the Prussian state gazette (the later
\emph{Reichsanzeiger}, henceforth named as such), three columns of foreign news are set
in small blackletter type. Claude Haiku 5.5, when instructed to transcribe the page in a
single API call, returns only 385 of the 21,732 characters in the hand-corrected
reference transcription---the page number, one heading, a dateline and eight markers for
text it was unable to read. \enquote{The body text is too small and dense at this
resolution to be read reliably, so only the headings and the page number are transcribed
here, with gaps marked for the body text}, argues the model in the field it uses to
describe its analysis of the image.

Run as an agent, the same model fares better. An agent chooses its next tool calls after
it has seen the results of the earlier ones. Here it is given the same image, the same
output schema (the fixed JSON format, with its fields and flags, that the answer must
follow), and the same prompt except for instructions on the loop, plus a tool to look at
the page again. Haiku then cuts nine crops from the full-resolution scan, three by three
across the columns, and reaches a character error rate (CER) of 0.05, or about one error
in 20 characters.

The gap matters beyond this single page. Social science historians often turn such
transcriptions into variables for regressions, where errors can bias the estimates even
when average accuracy is high \parencite{egami2023, ludwig2025, battaglia2025}, and more
so when, as here, the error depends on the type of page. Still, one page shows only what
an individual model does. It does not show whether other models gain as much on other
sources, or whether the gain is worth its cost.

\begin{table}[p]
\centering
\caption{Prior evaluations of language models on historical pages.}
\label{tab:prior_evals}
\begin{threeparttable}
\setstretch{1}\footnotesize\setlength{\tabcolsep}{4pt}
\begin{tabular}{@{}L{0.13\linewidth}L{0.16\linewidth}L{0.15\linewidth}L{0.16\linewidth}L{0.17\linewidth}L{0.13\linewidth}@{}}
\toprule
Study & Source and period & Test set & Workflow & Metric, best result & Repeats, uncertainty \\
\midrule
\textcite{crosilla2025} & Handwriting, five historical datasets (15th--19th c.) and two modern & 1,003 pages, 787 of them historical & One call; three prompted re-readings by the same model & CER 0.080 (Bentham) to 0.71 (READ2016), best LLM per dataset & One run \\ \addlinespace[4pt]
\textcite{greif2025} & German city directories, 1753--1870 & 30 pages from ten directories & One call with image and OCR text & Normalized CER 0.0084 (0.0191 unnormalized) & One run \\ \addlinespace[4pt]
\textcite{griesshaber2025} & German patent registers, 1877--1918 & 41 pages, one per volume; 1,385 entries & Fixed two-stage pipeline & 99.49\% of entries and 95.07\% of fields matched & One run \\ \addlinespace[4pt]
\textcite{humphries2025} & English handwriting, 1761--1827 & 50 pages, 33 hands & One call; LLM correction of HTR or LLM output & CER 0.057 in one call; 0.018 after LLM correction of HTR output & Ten runs; range and SD \\ \addlinespace[4pt]
\textcite{kim2025} & Belgian probate records, handwritten tables, 1921 & 20 scans (283 rows) & One call per scan or row; few-shot; iterative refinement & Median CER 0.17 (whole scan, headers excluded) & One run; distribution over pages \\ \addlinespace[4pt]
\textcite{levchenkoEvaluatingLLMsHistorical2025} & Russian civil-type print, 18th c. & 1,029 pages from 428 books & One call per page, line, or window & CER 0.034 & One run; stability over seven days (20 documents) \\ \addlinespace[4pt]
\textcite{semnani2025} & Print and handwriting, 3rd c.\ BCE to 20th c., 155 corpora & 1,170 test pages, 29 language clusters & One call; fine-tuned 3B model against zero-shot models & Normalized Levenshtein similarity 82.3\% (print), 70.1\% (handwriting) & One run \\ \addlinespace[4pt]
\textcite{backer-peral2026} & US vehicle-registration tables, early 20th c. & 285 of 364 tables (50,653 cells in all) & Fixed multi-stage pipeline & Cell error 4.6\% & Clustered SE on downstream regressions \\ \addlinespace[4pt]
\textcite{buhler2026} & Munich city directories, 1845--1953 & 29 volumes, 15,179 pages, 3.4 million records & One call per page or column & CER 0.007 & CER by volume; clustered SE on downstream regressions \\ \addlinespace[4pt]
\textcite{hufe2026} & German patents; French trade directories, 1798--1861; US newspapers & 41 scans (1,363 entries); 78 pages (8,765 entries); 10 pages (506 records) & Agent builds the workflow; one VLM call per page reads & Record F1 0.996; 0.991; 0.696 & One run \\
\midrule
This paper & Six print sources, 1500s--2008 & \nPages{} pages; \nClustersT{} clusters per task & One call, agent, and sweep of the same model & CER \cerTagenticSol{}; entry F1 \entryFXagenticSolTab{} (Sol with the loop) & Two repeats; cluster bootstrap; Holm correction \\
\bottomrule
\end{tabular}
\begin{tablenotes}[flushleft]
\footnotesize
\item \emph{Notes:} Studies in which a language model reads images of historical
pages and is compared against a reference on a stated test set. Best results are
from the best system reported by the study, and the workflow column shows how it
was produced. CER is the character error rate, HTR handwritten text recognition,
VLM vision-language model, SD standard deviation, and SE standard error. Metrics
and test sets differ by row.
\item \emph{Sources:} The cited studies; for this paper, Table~\ref{tab:means}.
\end{tablenotes}
\end{threeparttable}
\end{table}

There is reason to believe that an agent loop could reduce these types of error at the
source systematically. According to \textcite{gou2023}, self-correction works when an
outside tool provides feedback, while \textcite{huang2023} find that it mostly does not
without it. Zooming, in turn, restores the detail lost in a downscaled view
\parencite{wu2023, shen2024, hu2024}. Evidence closer to this task is less promising.
\textcite{crosilla2025} find that prompted re-reading of transcriptions of handwriting
yields little or inconsistent gain. In question answering over long modern documents, a
model not trained for zooming does not gain on average from a zoom tool
\parencite[7]{li2026}. \textcite[186]{humphries2025} find that correcting a
transcription against the page image improves performance when a second model does it,
but that a model correcting its own output does not improve performance significantly.
Chronos, an agent designed to extract data from historical sources, outsources the
reading of pages to a single call per page to another model because, in the judgment of
\textcite[4]{hufe2026}, the images of pages in its own context, the text and images it
holds while it works, hurt performance. Yet no one, to my knowledge, has compared an
agent with one call of the same model on the same historical pages with the same prompt
but with different workflows, including an agentic one (Table~\ref{tab:prior_evals}).

Hence, I ask a simple question: does an agentic loop perform better than one call to the
same model, with the same prompt (excluding the instructions only the agentic run can
follow), image, schema, and item context? An \emph{agentic} loop is where the agent
reads its page output against the image, corrects it with tools, then submits its final
output to a programmatic validator against a predetermined JSON schema, before
proceeding to the next page. I implement this agentic loop in \emph{Mabillon}, an
open-source agent that views the page, zooms into the page, writes its output to a file,
and validates the file. Mabillon is based on the open-source pi agent harness
\parencite{zechner2026pi}.

I benchmark Mabillon on \nPages{} printed pages, from \nSourcesT{} different sources
(\nPagesT{} transcription, \nPagesX{} extraction) with \nArms{} different models, two of
which are open-weight. The sources are gazettes, city directories and an address book, a
restaurant guide (the Michelin Red Guide), historical printed cookbooks, and a
bibliography of English cookery books. I chose these sources because they were available
to me, they are the types of sources social science historians draw from when creating
datasets, and they vary the features most likely to lead to error (layout, typeface,
language, period). Each model was run twice under three conditions: (1) one call
(one-shot), (2) agentic (default agent), and (3) sweep (the agent rechecks its draft
section by section). The optical character recognition (OCR) engines Tesseract
\parencite{smith2007} and Kraken \parencite{kiessling2019} serve as baseline
transcription models, and GLiNER2 \parencite{zaratiana2025} on Tesseract text serves as
the baseline extraction model. All were compared to a model-drafted, human-reviewed
ground truth. Intervals were derived from a bootstrap that resampled whole volumes and
issues. Tests were corrected for the number of comparisons.

The loop pays off mainly where one call visibly fails, by returning a near-empty
transcription or leaving entries out, which a historian can see by checking the one-call
output of a pilot against the page. Of the \nFamily{} comparisons between agent and one
call, one per model and task, two remain significant after the correction, both
concentrated in a few sources. Claude Haiku's transcription CER falls from
\cerToneshotstdHaiku{} to \cerTagenticHaiku{}, almost entirely on the
\emph{Reichsanzeiger}, and GPT-6.1 Sol's F1 score over extracted entries (entry F1,
which balances entries missed against entries invented, with 1 as a perfect score) rises
from \entryFXoneshotstdSol{} to \entryFXagenticSol{}, mostly on the bibliography of
English cookery books and the \emph{Reichsanzeiger}. In the other comparisons, the agent
yields no significant gain over one call, which costs a fraction as much, and neither
does the sweep over the default agent in any of its \nFamily{} comparisons. One call
fails in a clear pattern, as \nNearEmptyOneshotReich{} of \nNearEmptyOneshot{}
near-empty one-shot answers fall on \emph{Reichsanzeiger} pages. The agent fails
differently, sometimes dropping a block of text it had already read or adding layout
markup that was not requested by the schema it validates against.

The choice of model moves error more than the choice of workflow. With one call, Sol
transcribes at a CER of \cerToneshotstdSol{} and GPT-6 Luna at \cerToneshotstdLuna{},
against \cerTtesseractTesseract{} for Tesseract, and in extraction the best one-shot
entry F1 of \entryFXoneshotstdSol{} compares with \entryFXglinerTwoGlinerTwo{} for
GLiNER2. At list price, the agent costs \costRatioMinT{} to \costRatioMaxT{} times as
much as one call in transcription and \costRatioMinX{} to \costRatioMaxX{} times as much
in extraction. I conclude that, for historians who compile datasets, the loop may be
worth its cost on pages where one call visibly fails; elsewhere, a strong model and a
random, hand-checked sample of pages do more for valid estimates, provided the sample is
used to correct them \parencite{egami2023}.

This paper makes three contributions. (1) It produces, to my knowledge, the first
controlled comparison of an agent with one call of the same model on examples of print
relevant to social science history, with the same prompt, intervals from a cluster
bootstrap, and a correction for multiple comparisons. (2) It releases Mabillon as an
open-source tool. (3) It maps cost against accuracy for closed and open-weight models on
six types of pages that social science historians digitize, extending the single-source
comparisons of \textcite{buhler2026} and \textcite{backer-peral2026} to multiple sources
and comparisons of workflows.

This paper is organized as follows. After reviewing the state of the art for reading
historical documents by machine, from optical character recognition to language models
and agents (Section~\ref{sec:background}), I first describe Mabillon
(Section~\ref{sec:mabillon}) and the benchmark (Section~\ref{sec:benchmark_design}) and
then present the results (Section~\ref{sec:results}). I then discuss in
Section~\ref{sec:discussion} when the loop pays off and what a transcription records,
and turn the results into recommendations for historians. Finally, I conclude in
Section~\ref{sec:conclusion}.

\section{Reading Historical Pages by Machine}
\label{sec:background}

Historians have previously used text recognition software that scans text line by line,
often trained on transcriptions of text with similar characteristics
\parencite[see, for instance,][]{kiessling2019, reulOCR4allOpenSourceTool,
nockelsUnderstandingApplicationHandwritten2022}. The quality of these systems depends on
the similarity between the training data and the text to be processed, so that a new
typeface or a new hand may require a new model \parencite{wick2020calamari,
muehlberger2019}. Historians now consider text thus created a source in its own right;
\textcite[196]{cordell2017} calls it an edition created by software with its own errors.
The evaluation of language models has also inherited two lessons from this earlier
history of text recognition: that output must be evaluated against a reference
transcription, and that output and provenance must be documented as part of the source.

\subsection{OCR, HTR, and Their Errors in Historical Research}
\label{subsec:ocr_htr}

Two of the most widely used open-source engines are Tesseract \parencite{smith2007} and
Kraken \parencite{kiessling2019}, which recognizes text line by line with models that
users can retrain on their own transcriptions, for instance, CATMuS-Print for historical
print \parencite{gabay2024catmusprint}. Both run on the user's own machine and serve as
baselines in this paper (Section~\ref{subsec:conditions}). Another option available to
researchers is OCR4all, a semi-automatic workflow for historical printings in which
users decide how much of the process to automate \parencite{reulOCR4allOpenSourceTool}.
Transkribus is often used by historians to transcribe handwriting (handwritten text
recognition, HTR); in the best cases, its trained models reach a CER below 0.05
\parencite[962]{muehlberger2019}.
\textcite[367, 370, 376]{nockelsUnderstandingApplicationHandwritten2022} count 381
publications from 2015 to 2020 that mention it, two thirds of them humanities
applications. \textcite{wick2020calamari} show how much accuracy depends on training
data: models trained on modern or nineteenth-century print yield CERs of up to 0.50 on
three incunabula (books printed before 1501), so that each work may need its own model,
trained on hand-transcribed lines.

To produce novel datasets, social science history has also increasingly built its own
pipelines. \textcite{dell2023} combine custom layout detection with custom OCR on nearly
20 million newspaper scans, attaining a CER of 0.051 on ten labeled pages. Their OCR
step uses lightweight models that run faster than Tesseract \parencite{bryan2023}. Error
rates matter most for numbers, since, as \textcite{dell2024} argues, one wrong digit can
bias a downstream statistical analysis. Dell also notes that generic OCR tends to get
worse in languages with little training data. Even in mostly English sources, a low CER
does not guarantee usable fields, as \textcite[6, 8]{solares2026} show. They build a
pipeline of OCR, segmentation, cleaning, and validation without a language model, for
about 130,000 individuals and 50,000 firms from alumni lists, membership lists, and
corporate directories of the mining sector. On two validation samples, it scores CERs of
0.010 and 0.023, but word error rates (WER) of 0.10 and 0.27 on company names.

OCR text can, in turn, be read as a source with its own errors. Keyword search changed
how historians find sources \parencite{putnam2016}, and the text behind it is
increasingly made by software. As \textcite[1231, 1233]{jarlbrink2017} show on the
\emph{Aftonbladet} archive, OCR garbled words by the million and automatic segmentation
cut up as many articles, and in the earlier newspaper evaluations they review, OCR error
is the most common kind of noise. \textcite{hill2019} measure the OCR text of Eighteenth
Century Collections Online (ECCO) against hand-keyed transcriptions of the same books by
the Text Creation Partnership (TCP) to assess the effect of OCR error on quantitative
analysis. They find a strong effect below an accuracy of 70 to 75\%, and errors that are
not random, as OCR garbled words with a long s or certain ligatures more often than
others. \textcite[204--205]{cordell2017} argues that the provenance of OCR output
(scanner, microfilm, software) belongs in the source description.

As \textcite[3]{piotrowskiNaturalLanguageProcessing} notes, one fundamental issue is
that most language technologies expect one correct form per word, whereas historical
texts spell words differently within a period and even within one author's text. A
transcription must therefore decide how far to keep the letters as printed and how far
to regularize them \parencite[19--20]{piotrowskiNaturalLanguageProcessing}. The choice
changes the error rate. CER counts the character edits (insertions, deletions,
substitutions) needed to turn the output into the reference, per reference character,
and WER does the same for words. Both can exceed 1 when the output is much longer than
the reference, and both depend on how the scorer normalizes characters, orders regions,
and aligns the two texts \parencite[14, 16]{neudecker2021}. OCR errors also lower the
accuracy of named-entity recognition \parencites[14]{neudecker2021}{abadie2022}.

In regression analyses, variables generated by machine learning or language models can
bias estimates in either direction, and their confidence intervals cover the true value
less often than stated \parencite{egami2023, battaglia2025}. The risk grows when errors
depend on the type of page, because page type varies with source, period, and region, so
that the error correlates with the variables in the regression. Automated census linking
shows how large such errors can be. In a widely used set of links for nineteenth-century
Irish immigrants, \textcite[240]{ograda2023} find that between one third and one half of
the links are false, enough to distort estimates of their mobility. Pipeline error is
thus an input to the historian's analysis. Yet while there is a large literature on OCR
error rates and their consequences \parencite{neudecker2021, hill2019}, those error
rates are mostly point estimates. A traditional rule-based OCR engine returns the same
text on every run, but its test pages are still a sample: ten pages in
\textcite{dell2023}, a few hundred records in \textcite[6]{solares2026}. Neither reports
an interval for the uncertainty that comes from which pages were drawn. Language models
add a second source of uncertainty, since their output is non-deterministic and varies
from run to run.

\subsection{Language Models on Historical Pages}
\label{subsec:llm_pages}

For historical pages, early results with vision-language models (VLMs) that transcribe a
page in one step, without a separate engine, are promising for print and handwriting
alike. On print, Gemini and Qwen models beat traditional OCR on eighteenth-century
Russian books but add archaic letters not on the page
\parencite{levchenkoEvaluatingLLMsHistorical2025}. Across print and handwriting from 155
corpora, an open-weight model of 3 billion parameters, fine-tuned on historical pages,
surpasses frontier models used without such training \parencite{semnani2025}. Many
studies, however, test handwriting alone, with the same general-purpose models.
\textcite[185]{humphries2025} find that some of the models they test match or beat HTR
on eighteenth- and nineteenth-century English handwriting, and \textcite{kim2025} that
GPT-4o and Claude 3.5 Sonnet outperform conventional OCR and HTR on handwritten Belgian
probate tables of 1921. \textcite[1, 9, 13]{crosilla2025} report that large language
models (LLMs) transcribe English handwriting well and other languages less so; they are
ahead of Transkribus on modern hands but show no consistent ranking on historical ones.
Inserting archaic letters is one fidelity problem, silently correcting the text another.
Given words with scrambled letters, many of the VLMs that \textcite[1]{lee2026} test
return the correctly spelled word instead of what the image shows. On their English
pages, the rise in WER on perturbed pages ranges from under one point for traditional
OCR to 6.9 points for general-purpose VLMs. In both cases, the tidied transcription
reads more easily but lies further from the page.

Another, older, route---correcting OCR output with a language model---gives mixed
results. \textcite[116]{thomas2024} tune Llama 2 on correction instructions and lower
CER on British newspapers of the nineteenth century (the BLN600 corpus) by 54.51\%.
Their baseline, BART, is a smaller model of the kind most earlier work trained to turn
OCR text into its correction, and it lowers CER by 23.30\%. Across fourteen models,
several languages, and several document types, however, LLM correction mostly degrades
the input \parencite[139]{boros2024}. \textcite{kanerva2025} observe gains for
historical English with open models, but no practically useful results for Finnish.
\textcite{ehrmann2026} report that systems in the HIPE-OCRepair competition improve
noisy input but overcorrect clean input. A corrector that sees only the text has to
guess what the page says. By contrast, with the page image beside the OCR text,
\textcite[4, 11--12]{greif2025} obtain a normalized CER of 0.0084 on German directories
(0.0191 unnormalized).

In social science history, structured data are often the main goal of digitization. For
such tasks, \textcite{griesshaber2025} find tentative evidence that Gemini 2.5 builds a
better dataset from German patent registers than research assistants do, at a 205th of
the cost. On Munich city directories, \textcite[9, 15]{buhler2026} measure a
person-level CER of 0.007, and the model's data yield estimates indistinguishable from
those of manual transcription. \textcite{backer-peral2026} show that, when turning
vehicle-registration tables into panel data, a fixed multi-stage pipeline errs on 4.6\%
of cells. Python code written for the source does better than LLMs at extracting data
from German local heritage books, mainly because the models omit or invent entries
\parencite{stelterDataRetrievalLocal2026}. One-shot LLM pipelines, such as
ChronoTranscriber and ChronoMiner \parencite{goetz2026}, transcribe each page in one
request, then fill extraction schemas from the transcription in token chunks, at varying
quality, although text-only zero-shot extractors, such as GLiNER2, may be cheaper where
a transcription already exists \parencite{zaratiana2025}.

Another issue with LLM-based processing is that VLMs often downscale images to a pixel
or patch budget \parencite{openai2026images, anthropic2026vision}, so dense pages lose
resolution (profiles in Section~\ref{subsec:images}). \textcite[181]{humphries2025}
resized pages to at most 2,048 px on the longer side for the models then available.
\textcite{tu2026fico} find that accuracy on rendered text drops with density and lower
resolution; resizing and tiling degrade document understanding
\parencite{nacson2025docvlm}, and higher resolution helps with dense text
\parencite{li2024monkey}. On the Munich city directories studied by
\textcite[6, 10]{buhler2026}, Gemini 3 Flash spends a fixed 2,280 visual tokens on every
image, and a crowded page leaves little of that budget for each entry; cut into columns,
pages from the eight densest directory-years (1887--1905) yield 89.6\% exact person
matches, against 87.7\% for the whole image. Full-resolution crops avoid the budget,
which invites the question of whether a model would benefit from being able to zoom into
the page on its own.

The literature also treats the run-to-run variation of language models unevenly
(Table~\ref{tab:prior_evals}). \textcite{humphries2025} average ten runs and report
their range and standard deviation, and \textcite{levchenkoEvaluatingLLMsHistorical2025}
tests stability over seven days. \textcite{buhler2026} and \textcite{backer-peral2026}
put clustered standard errors on their downstream regressions, but not on accuracy. The
other studies report accuracy as a point estimate of one run \parencite{greif2025,
crosilla2025, griesshaber2025, semnani2025, stelterDataRetrievalLocal2026, hufe2026}.
These results are also informative only for a narrow range of workflows: one call per
page, one call plus correction, or a fixed pipeline. None compares an agent with one
call of the same model and prompt, and in none can the model request a new view of the
page, such as a full-resolution crop.

\subsection{Agents, Self-Correction, and Zooming}
\label{subsec:tools_feedback}

In contrast to such one-shot transcription, transcription correction, or extraction
approaches using LLMs, there are now also numerous frameworks that let LLMs act with
tools to improve their performance. For example, \textcite{yao2023} introduce ReAct, in
which a model alternates between reasoning steps and actions, such as a query to a
Wikipedia API, and uses what each action returns to plan the next step. Generally, as
\textcite{yang2024} show for software engineering, the way agents interface with tools
shapes performance: what an agent achieves on a given task depends on its tools and
checks.

Whether models can correct themselves without this feedback is debatable. Own-judgment
revision works for some generative tasks, such as generating dialogue responses
\parencite{madaan2023}. However, \textcite{huang2023} find that without feedback from
outside the model, LLM reasoning does not improve, and it may even get worse. Current
research suggests that it is a dependable check from outside the model that makes
self-correction work. In general tasks, feedback from a prompted LLM itself has not been
demonstrated to work \parencite{kamoi2024}. \textcite{gou2023} find the same thing: the
gain comes from direct tool feedback. Based on these findings, Mabillon has feedback
from its schema validator and from the consistency rules it is given in both agentic
conditions, for example, the rule that a page flagged as having no text should have an
empty body (Section~\ref{subsec:verification}).

The most direct test of self-correction on historical pages is that of
\textcite[8, 11]{crosilla2025}: three further passes over the image and the model's own
transcription (for spelling errors, for layout errors, and a final pass) yield small and
inconsistent gains, and open-source models increase their error rates. They thus
conclude that LLM post-correction cannot replace human correction.
\textcite[186--188]{humphries2025} let a model correct a handwriting transcription
against the image, but find it only works when a second model corrects, not when a model
corrects itself. They hypothesize that a model uses the same weights that caused its
errors, which makes those errors look probable to the model.

I designed Mabillon to lie somewhere between self-correction and correction with outside
feedback. Mabillon checks its own output against the image, but it has outside feedback
on the form of the output, from a schema validator that refuses malformed output and
inconsistent flags and warns of generation loops, but does not catch a misread word. It
also has new evidence, in the form of full-resolution, zoomed, and rotated crops instead
of the same downscaled image. The question of whether these two additions improve
performance, in a situation where re-reading the same image does not (according to the
research to date), remains open.

On zooming, other research allows models to look at parts of an image again, mostly in
photographs rather than document pages
\parencites[V*:][]{wu2023}[ZoomEye:][]{shen2024}[Visual Sketchpad:][]{hu2024}.
\textcite[8, 10]{wang2026} introduce AgenticOCR, which performs selective region
recognition for retrieval, but provides the agent with only one tool and no correction
loop. They report that their trained model of 8 billion parameters, which crops and
reads only the regions a question needs, lets a generator (Gemini-2.5-Pro) answer
questions on long documents with an accuracy of 66.4, above the human expert baseline of
65.8, but often extracts tables incompletely, returning a single row or cell without its
headers. \textcite[7]{li2026} present InSight-doc, an agent trained to zoom into long
documents, and find that the base model, given the same zoom tool without training,
gains nothing (50.4 against 50.5\% at the lowest resolution), while their trained agent
reaches 66.9\%, 16.4 points above the base model, averaged over four document
question-answering benchmarks. Both agents are trained on recorded examples of tool use,
whereas Mabillon uses publicly available open-weight and commercial models without
further training or fine-tuning.

Moreover, these papers use question-answering and reasoning benchmarks with short
answers, not full-page transcription against an exact reference with a character-level
metric. The nearest approach to this paper is Chronos \parencite{hufe2026}, an agent
built on pi that runs extraction workflows in conjunction with a historian. Chronos has
each page read by a separate non-agentic VLM, one call per page, which keeps the page
images out of the agent's context. With the images there, \textcite[4--5]{hufe2026}
report, the agent did markedly worse, though they give no numbers. Its record-level F1
of .996 on patents, .991 on French trade directories, and .696 on American newspapers
with dense multi-column layouts therefore measures one-call reading. The study does not
compare the agent with one call, or report repeats.

This leads to the question of this paper: if an agent re-reads its page output against
the image, corrects it with tools, and passes its result to a validator before the next
page, does that beat one call of the same model with the same prompt, image, schema, and
item context? Answering this question speaks to two broader questions: (1) do feedback
and zooming carry over to a task scored against an exact reference, and (2) does a
costlier workflow\footnote{All else equal, the agentic condition will consume more
tokens due to additional reasoning and output tokens between tool calls.} lower error
enough to change how much to validate?

\section{Mabillon}
\label{sec:mabillon}

To answer this question, I built Mabillon, an open-source agent that transcribes
historical sources and extracts data from them---named after Jean Mabillon (1632--1707),
whose \emph{De re diplomatica} founded the critical study of documents---against a
user-defined JSON schema.\footnote{The code is released under the MIT license
\parencite{goetz2026mabillon}.} It runs on the pi agent harness: model connections,
conversation loop, file tools, and session logs are taken from pi
\parencite{zechner2026pi}. Each Mabillon release pins one pi version and is updated to
new pi releases. Each run record names the code commit, and with it the pi version used
(1.0.0 in all benchmark runs). Mabillon can be invoked via command-line (CLI) arguments
by human users and other agents, or launched interactively through \texttt{mabillon
tui}, pi's interactive terminal with Mabillon's \texttt{view} and \texttt{verify} tools
but without the unit protocol (Section~\ref{subsec:unit_protocol}).

Using the pi agent harness instead of building a custom harness has a number of
advantages: it is open source, supports a wide variety of models, and is actively
maintained. Some commercial providers---such as OpenAI---also allow users to use their
subscriptions in pi \parencite{zechner2026pi}, so that they need no additional API
credits to use it, and this carries over to using Mabillon. For better comparability,
the benchmark nevertheless prices all runs at API rates.

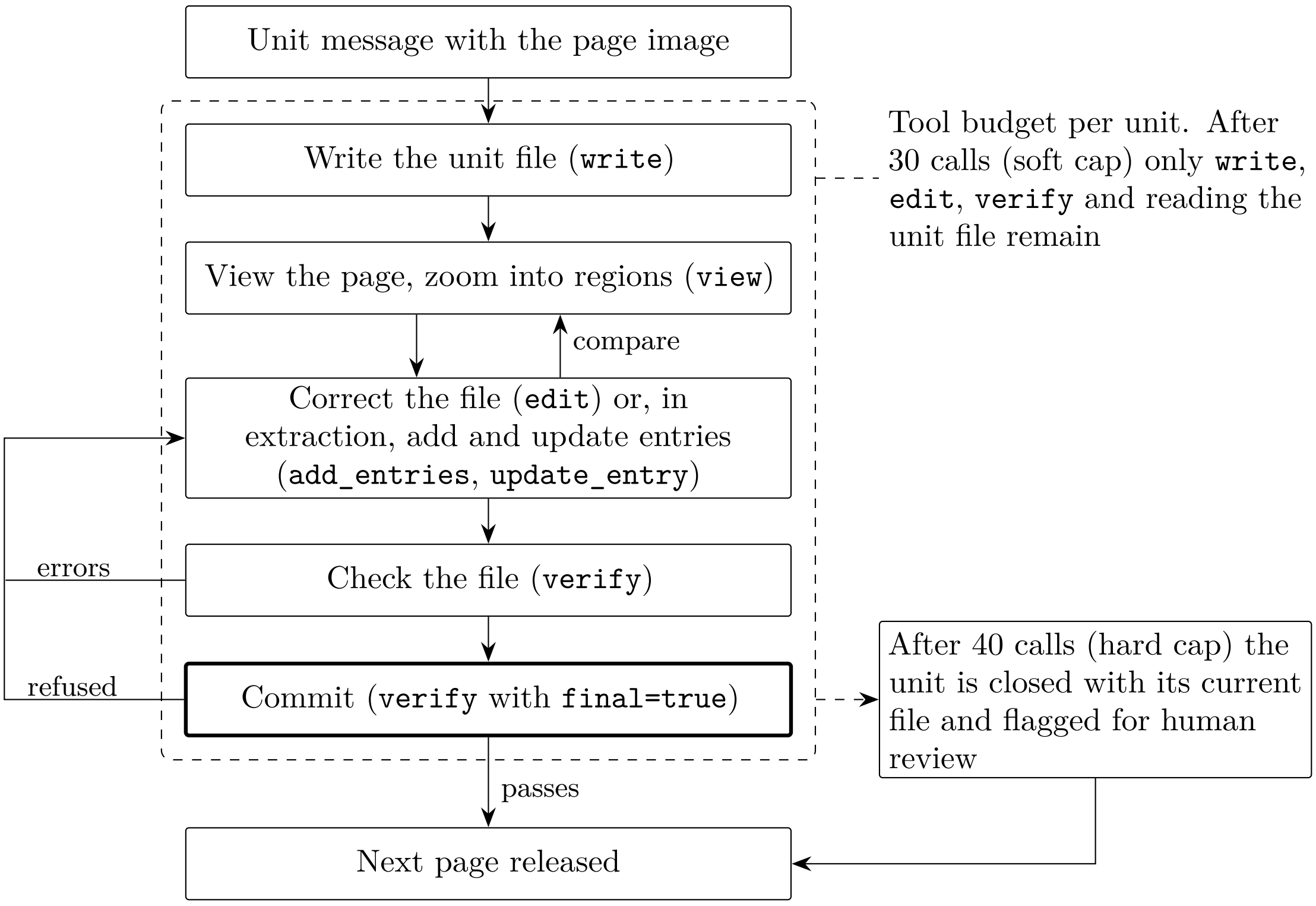
\begin{figure}[htbp]
\centering
\begin{tikzpicture}[
    font=\small,
    node distance=5mm,
    >={Stealth[length=2.2mm]},
    every node/.append style={
      execute at begin node={\hyphenpenalty=10000\relax}},
    stage/.style={draw, rounded corners=1pt, align=center, text width=66mm,
      minimum height=8mm, inner sep=2pt},
    gate/.style={stage, very thick},
    side/.style={draw, rounded corners=1pt, align=left, text width=46mm,
      inner sep=3pt},
    note/.style={align=left, text width=46mm, inner sep=3pt},
    lab/.style={font=\footnotesize, inner sep=1pt},
  ]
  \node[stage] (unit) {Unit message with the page image};
  \node[stage, below=of unit] (write) {Write the unit file (\texttt{write})};
  \node[stage, below=of write] (view)
    {View the page, zoom into regions (\texttt{view})};
  \node[stage, below=7mm of view] (edit)
    {Correct the file (\texttt{edit}) or, in extraction, add and update
    entries (\texttt{add\_entries}, \texttt{update\_entry})};
  \node[stage, below=of edit] (check) {Check the file (\texttt{verify})};
  \node[gate, below=of check] (commit)
    {Commit (\texttt{verify} with \texttt{final=true})};
  \node[stage, below=10mm of commit] (next) {Next page released};

  \foreach \a/\b in {unit/write, write/view, edit/check, check/commit}
    \draw[->] (\a) -- (\b);
  \draw[->] ([xshift=-8mm]view.south) -- ([xshift=-8mm]edit.north);
  \draw[->] ([xshift=8mm]edit.north) -- node[lab, right=1mm] {compare}
    ([xshift=8mm]view.south);
  \draw[->] (commit) -- node[lab, pos=0.62, right=1mm] {passes} (next);

  \draw[->] (commit.west) -- node[lab, pos=0.62, above] {refused} ++(-20mm, 0)
    |- (edit.west);
  \draw (check.west) -- node[lab, pos=0.62, above] {errors} ++(-20mm, 0);

  \node[draw, dashed, rounded corners=3pt, inner sep=2.5mm,
    fit=(write) (view) (edit) (check) (commit)] (budget) {};
  \node[note, anchor=north west] (soft) at ([xshift=7mm]budget.north east)
    {Tool budget per unit. After 30 calls (soft cap) only \texttt{write},
    \texttt{edit}, \texttt{verify} and reading the unit file remain};
  \node[side, anchor=west] (review) at ([xshift=7mm]budget.east |- commit)
    {After 40 calls (hard cap) the unit is closed with its current file and
    flagged for human review};
  \draw[dashed] (budget.east |- soft.west) -- (soft.west);
  \draw[->, dashed] (budget.east |- review.west) -- (review.west);
  \draw[->] (review.south) |- (next.east);
\end{tikzpicture}
\caption{The loop of one page in Mabillon.}
\label{fig:loop}
\fignotes{The agent receives the page as a unit, writes its file, views the page
and zoomed regions, edits the file, and calls the validator. A successful commit
or a closure for review releases the next page. The model chooses the order of its
calls within a page.}
\end{figure}

The schema format used for Mabillon is built on the JSON schemas of ChronoTranscriber
and ChronoMiner, the one-shot LLM transcription and extraction pipelines described in
\textcite{goetz2026}. The one-call condition of the benchmark, however, sends the
request that Mabillon's own code builds for the page (Section~\ref{subsec:conditions}).
The difference between the one-shot pipelines and the agent lies in the units of work
and how they are processed. One-shot pipelines send one request per page or chunk and
keep the answer, whereas for Mabillon, one agent is dispatched per document (in the
benchmark, each page is its own document). That agent then views the page, writes its
file, zooms into doubtful regions, compares its draft with the image, corrects, and
validates its output before moving on to the next page (Figure~\ref{fig:loop}). Mabillon
can thus re-read its own output against the page, which a single API call cannot. The
precise run settings are given in Online Appendix~\ref{app:settings}.

\subsection{Units and Tool-Call Caps}
\label{subsec:unit_protocol}

The unit that Mabillon works on is either a PDF or image-folder page, or a text chunk of
about 2,500 tokens (the benchmark uses pages only). Mabillon works on one unit at a
time, with its output written to a file in the working folder. The unit is committed,
that is, its file is locked, when the agent chooses to commit it using \texttt{verify}
with \texttt{final=true} and the checks pass. Only a commit, or a closure for review
(below), releases the next unit. The harness, not the prompt, enforces this order (the
unit protocol). Calls opening later units are blocked until the current unit is
released, while the model chooses the order of its calls within a unit. The rationale is
simple: a prompt rule can be ignored, but a blocked call cannot. The file tools
available to the model write only the current unit's output file, a notes file, and
files in a scratch folder. Once committed, individual units are immutable, since
Mabillon keeps the committed copy outside the agent's working folder, and the final
outputs are assembled from these committed copies. This also means that every committed
page in the agentic conditions has gone through the unit protocol, and none has been
skipped or rewritten after the commit. For the benchmark results, this committed version
is scored, whereas a page closed for review is scored on its last file. The item context
goes into the system prompt in all three conditions (Online Appendix~\ref{app:oneshot}).

Per unit, a limit on tool calls prevents runaway cost, since an agent decides for itself
when a page is finished. The soft cap is set at 30 tool calls, after which only
finishing tools (write, edit, verify, reading the unit's file) remain available to the
agent. After 40 calls, further tool calls are hard-capped: the unit is closed and its
current file output becomes the final output, flagged for review, and the next unit then
follows. A stuck page thus costs a bounded number of calls and shows up as a failure.
Both values are a judgment call, set high enough for a dense page and low enough to
bound its cost. For the benchmark, this meant soft-cap blocks on \nSoftCapPageRuns{} and
hard-cap closures on \nHardCapPageRuns{} of \nCappedPageRunsTotal{} agentic and sweep
page-runs (120 pages, six models, two conditions, two repeats), with the costliest
page-run at \pageCostMaxOverMean{} times the mean page-run of its model and condition.
If an agent stops before it commits, it is told to continue up to three times, and, if
that too leads to no commit, one fresh session, a new conversation with empty memory,
gets one more attempt before the unit is closed for review. Three consecutive units
closed for review stop the document, as this usually points to the wrong model (i.e.,
one not sufficiently capable), schema, or item context being used. For long documents,
work is split into at most 20 units per session. After a session, a handoff of agent
notes and the end of the previous unit is created, which is given to the fresh session
that continues. Within a session, compaction replaces an overlong conversation at a unit
boundary with a fixed summary, without a model call. In the benchmark, each page is its
own document, so handoffs and document stops never came into play.

An example page may better demonstrate the workflow (the \emph{Reichsanzeiger} page of
the introduction, read by Claude Haiku 5.5, \texttt{reich\_t\_02}, repeat 1; session
log). The agent (1) made nine \texttt{view} calls in a three-by-three grid over the
columns in its first two turns (a turn is one model response, which may hold several
tool calls), each region 1,386 by 1,970 px of the 4,951 by 6,568 px scan, shown at full
resolution, then (2) made two \texttt{write} calls to the unit file, and an
\texttt{edit} that was refused (text to replace not found exactly) and then retried with
success, before, finally, the first \texttt{verify} with \texttt{final=true} (i.e., the
request to commit) passed and committed. All in all, there were seven turns, and, since
the checks passed at once, most gains likely came from the additional view operations,
not from the validator's feedback.

\subsection{Tools}
\label{subsec:tools}

The pi agent comes with the following tools: \texttt{read}, \texttt{write}, and
\texttt{edit}, which Mabillon confines to its working folder. Mabillon additionally
provides \texttt{view} and \texttt{verify}, as well as two entry tools in extraction
mode. A shell and, from version 0.9.0, a Python tool are opt-in but were turned off in
the benchmark runs, so that the agent could not, for instance, run an OCR engine, and
the comparison remains one of workflow with the same model. These tool decisions rest on
small test runs on development pages excluded from the benchmark and on the observation
by \textcite[2--3]{yang2024} that an interface built for the task raises an agent's
performance with the model held fixed.

In more detail, the tools work as follows. \texttt{view} allows the agent to see the
current, previous, or next page (in the benchmark, each document has one page), as a
whole or as a zoomed region in page fractions. Zooms are cut from the full-resolution
page, whereas the whole-page view is downscaled to the model's limit
(Section~\ref{subsec:images}). For hard regions, the agent can adjust contrast,
sharpening, threshold, and rotation. In version 0.7, a call shows one region at up to
four times magnification; in the sweep's version 0.9.0, up to four regions at up to
eight times. This follows the finding that active zooming helps VLMs in visual question
answering \parencite{wu2023, shen2024}, although not, without training, on long
documents \parencite[7]{li2026}. Transcription differs, as every region matters, so the
agent must cover the whole page.

Of the extraction tools, \texttt{add\_entries} adds small batches of entries without
resending entries it has already sent, whereas \texttt{update\_entry} updates a single
field of an entry by its entry number. Each entry is checked against the JSON schema's
entry structure; if invalid, it is refused and marked pending. Refusals block the first
request to commit from a unit. Thus a directory page of about 100 entries can be built
up by batches sent by an agent, checked as they are added, rather than all in a single
answer, where entries may be lost (Section~\ref{subsec:when_loop_pays}).

\subsection{Verification}
\label{subsec:verification}

Mabillon's output formats build on one advantage of language models over OCR engines. A
model can generate its reading in the format of the requested schema, so the program can
check the output, retry a failed page, and pass on the answer without manual cleaning
\parencite{goetz2026}. As in \textcite{goetz2026}'s ChronoTranscriber, a transcription
is a text file in Markdown format, a plain text format where special characters (such as
\texttt{*italic*} and \texttt{\# heading}) and tags (for page numbers and footnotes)
mark typographical features, so that the program can pass them on, remove them, or count
them in the next step. An extraction is a JSON object, a list of named fields each of
whose type and valid values are specified by a schema. Each page thus becomes rows in a
dataset. The other schema fields of a transcription are given in YAML front matter, a
block of \texttt{field: value} lines before the body of a Markdown file. These are a
description of the image (\texttt{image\_analysis}) and two flags,
\texttt{no\_transcribable\_text} for a page without text and
\texttt{transcription\_not\_possible} for a page whose text cannot be read.
\texttt{verify} combines the front matter and the body into the schema object that one
call returns as JSON. The file can thus be read by the agent and a human checking the
file, and the agent can edit the file line by line, which would be more difficult if the
body were a long JSON string with escaped quotes and newlines.

The verification runs the same checks, in fixed order, on every call to the verification
tool. It parses the YAML front matter plus the Markdown transcription for the
transcription tasks, or the JSON file for the extraction tasks, and returns marked
errors with line and column to the model. The verification covers the full JSON Schema,
not only the provider-enforced subset, since providers that enforce a schema while the
model writes support only part of the standard \parencite{openai2026structured}. I also
introduce certain consistency rules: if either of the two flags is set, the body must be
empty; an extraction flagged as having no content must list no entries; and markers for
page numbers, footnotes, unclear readings, and gaps need to be well formed. The tool
also performs several quality checks. Tool markup in the text is refused, while leaked
schema text, generation loops, and repeated lines raise warnings. For text sources,
verbatim fields must occur in the source text, but, like the missing-entry warning, this
check did not run on the benchmark's page images. Any errors block the commit, warnings
are recorded, and a missing-entry warning needs a second commit call. The one call's
answer, by contrast, is checked against the same JSON schema alone, without the
consistency rules or a chance to fix it. A schema-invalid answer is scored as returned,
one that is not a correct JSON object as missing.

These technical decisions implement the validator as external feedback the model can
iterate against (Section~\ref{subsec:tools_feedback}). Gains come with tool reports
\parencite{gou2023}, and the validator is such a tool, but one that checks only the form
of the output. It cannot tell a misread name from a correct one, so the reading is
checked by the agent with the zoom tool. The check is of form only because checking
readings would need a reference the agent does not have, and a second model as checker
would make the condition a two-model workflow, which would substantially complicate the
workflow, raise API cost, and make the comparison with the one-call condition more
difficult. The prompt underlying the tool use of the agent is short. It instructs the
agent to compare its draft with the image line by line for transcriptions, and, for
extraction, to compare every field, and to zoom into names, numbers, abbreviations, and
faint passages. The benchmark therefore measures the validator and zoomed re-reading
together.

\subsection{Image Resolution}
\label{subsec:images}

Mabillon renders, crops, and encodes images itself, using a single JPEG encoding from
lossless data, at quality 90 where the host's byte limit allows (otherwise at a lower
quality or size), at the largest size each model accepts. These limits differ by an
order of magnitude. For the GPT-6 series, the API keeps images at full resolution under
\texttt{detail: "original"} or the default \texttt{"auto"}, and it rejects any image
that needs more than 30,000 patches of 32 px, about 30 megapixels
\parencite{openai2026images}; Mabillon sends their images under the same setting and
limit, which each run record names. For the Claude 5.5 model series, the limit is 3.75
megapixels and 2,576 px on the longer side \parencite{anthropic2026vision}; for Qwen 3.8
27B, it is 16.8 megapixels \parencite{qwen2026qwen38}, and for Kimi K3, 12.8 megapixels
\parencite{moonshot2026kimik3}, the last two here taken from the published
image-processor configurations. For the open-weight models, the API generally provides
no image detail parameter, and the model host instead rounds the image to a
predetermined token grid. To adhere to that grid, Mabillon pads images with white
instead of resampling and informs the agent about the padding. For reproducibility, each
session records its image profile. In the benchmark, the fallback to a lower image
profile after a rejection was disabled, so that a rejected image stops the page and is
not silently replaced by a smaller one.\footnote{One host limits the image bytes per
request, which stopped three Kimi pages; all were rerun at the same image profile.
Mabillon 0.7.2 keeps the requests of Kimi models below that limit (28 instead of 32 MB;
Online Appendix~\ref{app:incidents}).}

These settings are relevant because a downscaled view may be read less accurately in a
single API call, whereas a zoom restores full resolution. Claude Haiku, for instance,
sees the \emph{Reichsanzeiger} page of the introduction at about a third of its scanned
width. The one-call condition gets the byte-identical image, so the conditions differ in
the workflow, not in the first image the model receives.

\subsection{The Run Record}
\label{subsec:run_record}

Every output carries a record of its run, including the version of Mabillon, the code
commit it runs on, as well as any uncommitted changes to the code. The record also holds
the settings used for the run, i.e., the tool set, the tool-call caps, the image
settings, and hashes of the context files and the system prompt. Per session, the model,
reasoning level, tools, and image profile are logged. When using OpenRouter, a service
that routes requests to the hosts of open-weight models, the routing preferences sent
and the upstream providers that served the request are saved as well. Per unit, it
records the committing session, remaining warnings, and whether the tool budget shaped
it. Mabillon refuses to resume a run when a work-shaping setting changes, such as the
tool set, the caps, or the system prompt. The benchmark decides the validity of each run
from the record. For historians, this has the advantage that a dataset produced with
Mabillon is traceable, since it can cite the run, model, and settings, and readers can
check whether its parts were made the same way, much as an edition states its editorial
principles. Exact reproduction is not guaranteed, however, unless users utilize models
they host themselves, since commercially hosted models may change or become unavailable
as providers retire models from their APIs.

\section{Benchmark Design}
\label{sec:benchmark_design}

The benchmark compares a single call against two agentic runs, the default agent and the
sweep, for each of six models. All three conditions receive the same pages, first image,
schema, and item context, and a prompt that differs only in the instructions for the
loop. This section describes the pages, the conditions, models, and baselines, the
reference against which outputs are scored, the metrics, and the inference.

\subsection{Sources and Sampling}
\label{subsec:sources}

The page types used for the benchmark are meant as a subset of typical data types used
in social science history studies (Table~\ref{tab:app_sources}). They are (1) printed
cookbooks, sixteenth to nineteenth century; (2) the \emph{Deutscher Reichsanzeiger}
(1820--1939) \parencite{schmidt2023reichsanzeiger}, here used as the series name of the
dataset, which includes the predecessor titles of the Prussian state gazette before
1871; (3) the German city directories (1753--1870) used by \textcite{greif2025}; (4) a
Basel address book of 1900; (5) pages from the English edition of the Michelin Red Guide
France (2008) \parencite{michelin2008france}; and (6) a bibliography of English cookery
books \parencite{oxford1913}. Their layouts range from running text in the cookbooks to
dense lists in the directories and the bibliography; the gazette sets up to three
columns of small blackletter type; the Michelin guide marks its ratings with symbols.
The typeface ranges from roman through blackletter to italic, and the sources cover a
temporal range from the 1500s to 2008. They come in eight languages, with German and
English the most frequent among them. Extraction turns each page into entries, which are
recipes, gazette notices, directory entries, guide listings, or bibliographic entries,
depending on the source. The address book and the bibliography are described in more
detail in \textcite{goetz2026}.

The benchmark scores ten transcription and ten different extraction pages per source,
for a total of \nPages{} pages. The pages are chosen at random, within strata for the
cookbooks, the \emph{Reichsanzeiger} and the Michelin guide (Online
Appendix~\ref{app:items}), excluding the development pages of the test runs of
04.10.2026. The transcription pages need at least 100 letters in the source's existing
transcription (except Michelin) to avoid sampling empty pages. The pages are also
clustered by volume or issue (\nClustersT{} clusters in transcription, \nClustersX{} in
extraction), which the bootstrap resamples.

\subsection{Conditions, Models, and Baselines}
\label{subsec:conditions}

Each model reads every page in all three conditions. The one-shot condition uses one API
call without any tools, as well as Mabillon's image preparation, routing and JSON
schema, and the byte-identical image of the agentic run. For the one-shot condition, the
prompt is Mabillon's prompt for the page minus the agentic loop-only instructions: the
work organization, the tool descriptions, the explanation of the unit file and commit
step, as well as the zoom hints, session lines and compare-and-correct and verification
steps (Online Appendix~\ref{app:oneshot}). Thus, the conditions differ in the workflow
as a whole. In the one-shot condition, the output of each API call is capped at the
model's maximum output, while the agent can spread a page over several \texttt{write}
and \texttt{edit} calls.

In the agentic condition, Mabillon defaults to the settings described in
Section~\ref{subsec:unit_protocol}. The sweep condition is the agentic condition on
Mabillon 0.9.0,\footnote{Version 0.9.0 (13.10.2026) added the band-by-band check and the
multi-region \texttt{view} call that define the sweep condition. The agentic runs used
versions 0.7.1 and 0.7.2, which share loop, prompt, settings, and inputs apart from the
image budget for Kimi models (Section~\ref{subsec:images}); each run record names its
commit.} with a band-by-band check of the draft at the needed magnification and a
completion section in the prompt (Online Appendix~\ref{app:agentic}).

The sweep was chosen from six configurations (default, Python-tool variants) on a Sol
pilot of 18 benchmark pages (ten hard transcription, eight extraction), so its results
are also reported without these pages. The prompt and the tool change together, so the
second family (Section~\ref{subsec:inference}) tests the configuration as a whole. The
models tested range from large to small (in assumed parameter size) and from closed to
open-weight. In particular, I test the following models: GPT-6.1 Sol and GPT-6 Luna;
Claude Opus 5.5 and Claude Haiku 5.5; Qwen 3.8 27B and Kimi K3. All models run on medium
reasoning except Kimi K3, which runs on high throughout, as it has no medium reasoning
level, so its contrasts also hold the reasoning level constant. All runs are performed
with two repeats per page and condition. The baseline conditions are run once each
(Online Appendix~\ref{app:baselines}). They are Tesseract~5.5 \parencite{smith2007} and
Kraken with CATMuS-Print Large \parencite{kiessling2019, gabay2024catmusprint} for
transcription, and Tesseract text passed into GLiNER2 \parencite{zaratiana2025} for
extraction.

\subsection{Ground Truth}
\label{subsec:ground_truth}

All outputs, including those of the baselines, are scored against one reference per
page. The ground truth (GT) was created by having GPT-6.1 Sol, itself one of the six
models (Section~\ref{subsec:limitations}), at high effort draft a reference from the
image for both extraction and transcription. I then reviewed each draft against the
image in two marimo notebooks. Every changed line or field is logged in their outputs.
In this review, \gtPagesCorrected{} of \nPages{} drafts were corrected and
\gtPagesUnchanged{} remained unchanged. The drafts created by GPT-6.1 Sol are kept for
reproducibility, but the reviewed version is the reference ground truth against which
error rates are calculated. In drafting and correcting the GT, the guidelines of the
Deutsches Textarchiv were used where applicable \parencite{dta2026richtlinien}. Text was
transcribed as printed, with long s, superscript-e umlauts, u/v, i/j, and \ss{} kept and
consonant ligatures resolved. Letter-spaced (\emph{gesperrt}) words were left without
spaces. For Michelin, its symbols are transcribed as the characters of the template the
models received (Table~\ref{tab:app_context}). For the extraction, as-printed fields
follow the source, normalized fields the schema (Online Appendix~\ref{app:schemas}).

\subsection{Metrics}
\label{subsec:metrics}

Against this reference, transcriptions are scored by character and word error rates, and
extractions by F1 over matched entries. For transcription, CER and WER are calculated in
two variants, both reported in the main results. In \texttt{raw}, markup formatting
adherence is graded, with Unicode normalization only. In \texttt{strip}, which is the
main metric used throughout, markup is not graded: markup and tags are removed and
content kept, HTML whitespace entities such as \texttt{\&nbsp;} become spaces, and
whitespace is collapsed. The latter is thus more easily comparable with standard OCR
text.

Both are graded because markup is part of what LLM transcription delivers and OCR does
not (headings, emphasis, page-number tags) \parencite{goetz2026}, and may include
properly transcribing tables and symbols. The gap between the two shows how much of the
remaining error comes from grading markup. As a sensitivity check, the long s is folded
into the round s (Online Appendix~\ref{app:tables}). Since CER depends on implementation
\parencite{neudecker2021}, the scorer is part of the replication material. A missing or
abandoned page is scored as a CER of 1.

For extraction, I use a one-to-one pairing by key similarity per schema (Online
Appendix~\ref{app:schemas}). Entry F1 is the main metric, field scores and null
agreement are secondary, and a missing or unparsable output counts as an F1 of 0. The
process measures are tool calls, views, and verification steps per page, and wall time.
Cost is tallied as the list-price equivalent per 1,000 pages from the recorded average
tokens. The 50\% batch (or flex processing) discounts that OpenAI and Anthropic offer
\parencite{openai2026batch, openai2026flex, anthropic2026pricing} are given beside the
list prices.

\subsection{Inference}
\label{subsec:inference}

I resample at both the cluster and repeat levels because pages within one volume or
issue are not independent \parencite{cameron2008, miller2024, dror2018}, and each page
runs twice. I use a two-level paired cluster bootstrap with \nDraws{} draws, stratified
by track and source. The outer level resamples clusters within source, and the inner
level resamples repeats within page, or for single-cluster sources, pages within source.
The outer draws are shared across conditions, which gives paired differences
\parencite{bisani2004, miller2024}. The main family is the agentic-minus-one-shot
difference per model and task, with \nFamily{} contrasts, null-shifted $p$-values, and
Holm correction for the \nFamily{} tests.

The second family, sweep minus agentic, has \nFamily{} contrasts with the same tests and
is also repeated without the 18 pilot pages. All other results are descriptive and
uncorrected. There are two sensitivity analyses (the main family without
\texttt{reich\_t\_01}, a page that the models read in different orders; Kimi without its
truncated one-shot pages, Section~\ref{subsec:res_failures}). All results should be
treated with caution, given the small number of clusters and pages. As
\textcite{bowyer2025} show, the bootstrap may under-cover below a few hundred items, and
given few and unequal clusters, inference is problematic \parencite{mackinnon2016}.
\textcite{card2020} show that underpowered designs make significant effects appear
larger than they actually are. The interval estimates show the precision reached, and
non-significance there is not equivalence. The interval half-widths in the main family
are \hwMainTMin{} to \hwMainTMax{} CER in transcription, and \hwMainXMin{} to
\hwMainXMax{} entry F1 in extraction (uncorrected). Effects smaller than these
half-widths are unlikely to be detected.

Whether a run is counted is decided by its run record (Section~\ref{subsec:run_record}).
Invalid runs are rejected and run again, and all \nRunsLLM{} LLM runs are valid.
Validity rules, incidents, and data handling are described in Online
Appendix~\ref{app:validity}.

\section{Results}
\label{sec:results}

The ranking is determined more by the model than by the workflow. For both tasks, Sol is
best, Opus second, and Luna last, in every condition (Table~\ref{tab:means}). After Holm
correction, the agent is better than one call of the same model in two of the \nFamily{}
main contrasts, and the sweep is better than the default agent in none of its \nFamily{}
(Table~\ref{tab:contrasts}). All scores are measured relative to the reviewed ground
truth. All 95\% intervals are uncorrected cluster-bootstrap intervals, and $p$-values
are Holm-corrected where indicated.

\begin{table}[htbp]
\centering
\caption{Accuracy by model and condition.}
\label{tab:means}
\begin{threeparttable}
\setstretch{1}\footnotesize
\begin{tabular*}{\linewidth}{@{\extracolsep{\fill}}l r c r c r c@{}}
\toprule
 & \multicolumn{2}{c}{One-shot} & \multicolumn{2}{c}{Agentic} & \multicolumn{2}{c}{Sweep} \\
\cmidrule(lr){2-3}\cmidrule(lr){4-5}\cmidrule(l){6-7}
Model & Mean & 95\% interval & Mean & 95\% interval & Mean & 95\% interval \\
\midrule
\multicolumn{7}{@{}l}{\emph{Panel A. Transcription, CER (markup not graded)}} \\
GPT-6.1 Sol & \cerToneshotstdSol & [\cerToneshotstdSolLo, \cerToneshotstdSolHi] & \cerTagenticSol & [\cerTagenticSolLo, \cerTagenticSolHi] & \cerTsweepSol & [\cerTsweepSolLo, \cerTsweepSolHi] \\
GPT-6 Luna & \cerToneshotstdLuna & [\cerToneshotstdLunaLo, \cerToneshotstdLunaHi] & \cerTagenticLuna & [\cerTagenticLunaLo, \cerTagenticLunaHi] & \cerTsweepLuna & [\cerTsweepLunaLo, \cerTsweepLunaHi] \\
Claude Opus 5.5 & \cerToneshotstdOpus & [\cerToneshotstdOpusLo, \cerToneshotstdOpusHi] & \cerTagenticOpus & [\cerTagenticOpusLo, \cerTagenticOpusHi] & \cerTsweepOpus & [\cerTsweepOpusLo, \cerTsweepOpusHi] \\
Claude Haiku 5.5 & \cerToneshotstdHaiku & [\cerToneshotstdHaikuLo, \cerToneshotstdHaikuHi] & \cerTagenticHaiku & [\cerTagenticHaikuLo, \cerTagenticHaikuHi] & \cerTsweepHaiku & [\cerTsweepHaikuLo, \cerTsweepHaikuHi] \\
Qwen 3.8 27B & \cerToneshotstdQwen & [\cerToneshotstdQwenLo, \cerToneshotstdQwenHi] & \cerTagenticQwen & [\cerTagenticQwenLo, \cerTagenticQwenHi] & \cerTsweepQwen & [\cerTsweepQwenLo, \cerTsweepQwenHi] \\
Kimi K3 & \cerToneshotstdKimi & [\cerToneshotstdKimiLo, \cerToneshotstdKimiHi] & \cerTagenticKimi & [\cerTagenticKimiLo, \cerTagenticKimiHi] & \cerTsweepKimi & [\cerTsweepKimiLo, \cerTsweepKimiHi] \\
Tesseract 5.5 & \cerTtesseractTesseract & [\cerTtesseractTesseractLo, \cerTtesseractTesseractHi] & & & & \\
Kraken (CATMuS-Print) & \cerTkrakenCatmusPrint & [\cerTkrakenCatmusPrintLo, \cerTkrakenCatmusPrintHi] & & & & \\
\midrule
\multicolumn{7}{@{}l}{\emph{Panel B. Transcription, CER (markup graded)}} \\
GPT-6.1 Sol & \cerRawToneshotstdSol & [\cerRawToneshotstdSolLo, \cerRawToneshotstdSolHi] & \cerRawTagenticSol & [\cerRawTagenticSolLo, \cerRawTagenticSolHi] & \cerRawTsweepSol & [\cerRawTsweepSolLo, \cerRawTsweepSolHi] \\
GPT-6 Luna & \cerRawToneshotstdLuna & [\cerRawToneshotstdLunaLo, \cerRawToneshotstdLunaHi] & \cerRawTagenticLuna & [\cerRawTagenticLunaLo, \cerRawTagenticLunaHi] & \cerRawTsweepLuna & [\cerRawTsweepLunaLo, \cerRawTsweepLunaHi] \\
Claude Opus 5.5 & \cerRawToneshotstdOpus & [\cerRawToneshotstdOpusLo, \cerRawToneshotstdOpusHi] & \cerRawTagenticOpus & [\cerRawTagenticOpusLo, \cerRawTagenticOpusHi] & \cerRawTsweepOpus & [\cerRawTsweepOpusLo, \cerRawTsweepOpusHi] \\
Claude Haiku 5.5 & \cerRawToneshotstdHaiku & [\cerRawToneshotstdHaikuLo, \cerRawToneshotstdHaikuHi] & \cerRawTagenticHaiku & [\cerRawTagenticHaikuLo, \cerRawTagenticHaikuHi] & \cerRawTsweepHaiku & [\cerRawTsweepHaikuLo, \cerRawTsweepHaikuHi] \\
Qwen 3.8 27B & \cerRawToneshotstdQwen & [\cerRawToneshotstdQwenLo, \cerRawToneshotstdQwenHi] & \cerRawTagenticQwen & [\cerRawTagenticQwenLo, \cerRawTagenticQwenHi] & \cerRawTsweepQwen & [\cerRawTsweepQwenLo, \cerRawTsweepQwenHi] \\
Kimi K3 & \cerRawToneshotstdKimi & [\cerRawToneshotstdKimiLo, \cerRawToneshotstdKimiHi] & \cerRawTagenticKimi & [\cerRawTagenticKimiLo, \cerRawTagenticKimiHi] & \cerRawTsweepKimi & [\cerRawTsweepKimiLo, \cerRawTsweepKimiHi] \\
Tesseract 5.5 & \cerRawTtesseractTesseract & [\cerRawTtesseractTesseractLo, \cerRawTtesseractTesseractHi] & & & & \\
Kraken (CATMuS-Print) & \cerRawTkrakenCatmusPrint & [\cerRawTkrakenCatmusPrintLo, \cerRawTkrakenCatmusPrintHi] & & & & \\
\midrule
\multicolumn{7}{@{}l}{\emph{Panel C. Extraction, entry F1}} \\
GPT-6.1 Sol & \entryFXoneshotstdSolTab & [\entryFXoneshotstdSolLoTab, \entryFXoneshotstdSolHiTab] & \entryFXagenticSolTab & [\entryFXagenticSolLoTab, \entryFXagenticSolHiTab] & \entryFXsweepSolTab & [\entryFXsweepSolLoTab, \entryFXsweepSolHiTab] \\
GPT-6 Luna & \entryFXoneshotstdLunaTab & [\entryFXoneshotstdLunaLoTab, \entryFXoneshotstdLunaHiTab] & \entryFXagenticLunaTab & [\entryFXagenticLunaLoTab, \entryFXagenticLunaHiTab] & \entryFXsweepLunaTab & [\entryFXsweepLunaLoTab, \entryFXsweepLunaHiTab] \\
Claude Opus 5.5 & \entryFXoneshotstdOpusTab & [\entryFXoneshotstdOpusLoTab, \entryFXoneshotstdOpusHiTab] & \entryFXagenticOpusTab & [\entryFXagenticOpusLoTab, \entryFXagenticOpusHiTab] & \entryFXsweepOpusTab & [\entryFXsweepOpusLoTab, \entryFXsweepOpusHiTab] \\
Claude Haiku 5.5 & \entryFXoneshotstdHaikuTab & [\entryFXoneshotstdHaikuLoTab, \entryFXoneshotstdHaikuHiTab] & \entryFXagenticHaikuTab & [\entryFXagenticHaikuLoTab, \entryFXagenticHaikuHiTab] & \entryFXsweepHaikuTab & [\entryFXsweepHaikuLoTab, \entryFXsweepHaikuHiTab] \\
Qwen 3.8 27B & \entryFXoneshotstdQwenTab & [\entryFXoneshotstdQwenLoTab, \entryFXoneshotstdQwenHiTab] & \entryFXagenticQwenTab & [\entryFXagenticQwenLoTab, \entryFXagenticQwenHiTab] & \entryFXsweepQwenTab & [\entryFXsweepQwenLoTab, \entryFXsweepQwenHiTab] \\
Kimi K3 & \entryFXoneshotstdKimiTab & [\entryFXoneshotstdKimiLoTab, \entryFXoneshotstdKimiHiTab] & \entryFXagenticKimiTab & [\entryFXagenticKimiLoTab, \entryFXagenticKimiHiTab] & \entryFXsweepKimiTab & [\entryFXsweepKimiLoTab, \entryFXsweepKimiHiTab] \\
Tesseract + GLiNER2 & \entryFXglinerTwoGlinerTwoTab & [\entryFXglinerTwoGlinerTwoLoTab, \entryFXglinerTwoGlinerTwoHiTab] & & & & \\
\bottomrule
\end{tabular*}
\begin{tablenotes}[flushleft]
\footnotesize
\item \emph{Notes:} Means from \nPagesT{} transcription and \nPagesX{}
extraction pages and two repeats. 95\% intervals in brackets from a
two-level paired cluster bootstrap (\nDraws{} draws), stratified by source.
Panel A strips markup before scoring; Panel B grades it
(Section~\ref{subsec:metrics}). Lower CER and higher entry F1 are better.
Baselines ran once and are listed in the one-shot column; Kraken uses the
CATMuS-Print Large model (Online Appendix~\ref{app:baselines}).
\item \emph{Sources:} Author's calculations from the benchmark runs.
\end{tablenotes}
\end{threeparttable}
\end{table}

\subsection{Transcription}
\label{subsec:res_transcription}

Panel A of Table~\ref{tab:means} details the results for the transcription task (CER
without markup). In the one-call run, Sol reaches \cerToneshotstdSol{}
[\cerToneshotstdSolLo{}, \cerToneshotstdSolHi{}], Opus \cerToneshotstdOpus{}, and Qwen
\cerToneshotstdQwen{}; Kimi and Haiku follow at \cerToneshotstdKimi{} and
\cerToneshotstdHaiku{}, and Luna comes last at \cerToneshotstdLuna{}, about five times
Sol's error. The agentic run puts Sol at \cerTagenticSol{} and Opus at
\cerTagenticOpus{} first; Kimi moves up to third place at \cerTagenticKimi{}, less than
half its one-call error, ahead of Qwen and Haiku, and Luna remains last at
\cerTagenticLuna{}. The sweep keeps this order. Tesseract reaches
\cerTtesseractTesseract{} [\cerTtesseractTesseractLo{}, \cerTtesseractTesseractHi{}].
Five models' intervals lie below its lower limit in every condition. Luna's intervals
overlap Tesseract's in all three conditions, and thus there is no automatic advantage
for language models. Kraken with CATMuS-Print reaches \cerTkrakenCatmusPrint{}
[\cerTkrakenCatmusPrintLo{}, \cerTkrakenCatmusPrintHi{}], an interval that overlaps
Tesseract's. Every model's interval lies below Kraken's lower limit in every condition,
which separates even the weakest model from Kraken, though not from Tesseract.

In Panel B, markup, too, is graded. Consequently, every CER rises, but the ranking
remains unchanged. In relative terms, the rise is largest for Sol and Opus. With one
call, their raw CER is \markupRatiooneshotstdSol{} and \markupRatiooneshotstdOpus{}
times the stripped CER, and in the agentic run, the factors grow to
\markupRatioagenticSol{} and \markupRatioagenticOpus{}, more than twice the stripped
CER. Luna's factors, \markupRatiooneshotstdLuna{} and \markupRatioagenticLuna{}, are
close to Tesseract's \markupRatiotesseractTesseract{}, so most of Luna's error lies in
the text itself. Sol's and Opus's raw CER falls under the loop by about as much as the
stripped CER, so the loop seems to correct characters, but to leave markup largely
uncorrected. The gap is widest on the Michelin pages, where the text reads almost
without error, whereas the markup does not. Online Appendix~\ref{app:tables} contains
further WER and CER variants.

\subsection{Extraction}
\label{subsec:res_extraction}

In Panel C, as for the transcription task, Sol performs best in the rankings, with a
one-shot entry F1 of \entryFXoneshotstdSol{}, agentic F1 of \entryFXagenticSol{}, and
sweep F1 of \entryFXsweepSol{}, followed closely by Opus at \entryFXoneshotstdOpus{},
\entryFXagenticOpus{}, and \entryFXsweepOpus{}. Kimi, Qwen, and Haiku are between
\entryFXoneshotstdQwen{} and \entryFXagenticKimi{}, while Luna is between
\entryFXagenticLuna{} and \entryFXsweepLuna{}. The best field F1, which also counts the
content of the field, is the sweep of Sol at \fieldFXsweepSol{}, while GLiNER2 on the
Tesseract text is \entryFXglinerTwoGlinerTwo{} for entry and
\fieldFXglinerTwoGlinerTwo{} for field F1, far worse than any model.
Table~\ref{tab:app_fields} details results for the JSON schemas. With a single call, the
lowest field F1 is for Sol, Opus, Qwen, and Kimi on the bibliographic entries and for
Luna and Haiku on the gazette notices.

\subsection{Contrasts Between Conditions}
\label{subsec:res_contrasts}

\begin{table}[htbp]
\centering
\caption{Agentic minus one-shot and sweep minus agentic, by model and task.}
\label{tab:contrasts}
\begin{threeparttable}
\setstretch{1}\footnotesize
\begin{tabular*}{\linewidth}{@{\extracolsep{\fill}}l r c r r c r@{}}
\toprule
 & \multicolumn{3}{c}{CER (markup not graded)} & \multicolumn{3}{c}{Entry F1} \\
\cmidrule(lr){2-4}\cmidrule(l){5-7}
Model & Difference & 95\% interval & Holm $p$ & Difference & 95\% interval & Holm $p$ \\
\midrule
\multicolumn{7}{@{}l}{\emph{Panel A. Agentic minus one-shot (main family)}} \\
GPT-6.1 Sol & $\effStdTSol$ & [$\effStdTSolLo$, $\effStdTSolHi$] & \effStdTSolPholmTab & $\effStdXSolTab$ & [$\effStdXSolLoTab$, $\effStdXSolHiTab$] & \effStdXSolPholmTab \\
GPT-6 Luna & $\effStdTLuna$ & [$\effStdTLunaLo$, $\effStdTLunaHi$] & \effStdTLunaPholmTab & $\effStdXLunaTab$ & [$\effStdXLunaLoTab$, $\effStdXLunaHiTab$] & \effStdXLunaPholmTab \\
Claude Opus 5.5 & $\effStdTOpus$ & [$\effStdTOpusLo$, $\effStdTOpusHi$] & \effStdTOpusPholmTab & $\effStdXOpusTab$ & [$\effStdXOpusLoTab$, $\effStdXOpusHiTab$] & \effStdXOpusPholmTab \\
Claude Haiku 5.5 & $\effStdTHaiku$ & [$\effStdTHaikuLo$, $\effStdTHaikuHi$] & \effStdTHaikuPholmTab & $\effStdXHaikuTab$ & [$\effStdXHaikuLoTab$, $\effStdXHaikuHiTab$] & \effStdXHaikuPholmTab \\
Qwen 3.8 27B & $\effStdTQwen$ & [$\effStdTQwenLo$, $\effStdTQwenHi$] & \effStdTQwenPholmTab & $\effStdXQwenTab$ & [$\effStdXQwenLoTab$, $\effStdXQwenHiTab$] & \effStdXQwenPholmTab \\
Kimi K3 & $\effStdTKimi$ & [$\effStdTKimiLo$, $\effStdTKimiHi$] & \effStdTKimiPholmTab & $\effStdXKimiTab$ & [$\effStdXKimiLoTab$, $\effStdXKimiHiTab$] & \effStdXKimiPholmTab \\
\midrule
\multicolumn{7}{@{}l}{\emph{Panel B. Sweep minus agentic (second family)}} \\
GPT-6.1 Sol & $\effSweepTSol$ & [$\effSweepTSolLo$, $\effSweepTSolHi$] & \effSweepTSolPholmTab & $\effSweepXSolTab$ & [$\effSweepXSolLoTab$, $\effSweepXSolHiTab$] & \effSweepXSolPholmTab \\
GPT-6 Luna & $\effSweepTLuna$ & [$\effSweepTLunaLo$, $\effSweepTLunaHi$] & \effSweepTLunaPholmTab & $\effSweepXLunaTab$ & [$\effSweepXLunaLoTab$, $\effSweepXLunaHiTab$] & \effSweepXLunaPholmTab \\
Claude Opus 5.5 & $\effSweepTOpus$ & [$\effSweepTOpusLo$, $\effSweepTOpusHi$] & \effSweepTOpusPholmTab & $\effSweepXOpusTab$ & [$\effSweepXOpusLoTab$, $\effSweepXOpusHiTab$] & \effSweepXOpusPholmTab \\
Claude Haiku 5.5 & $\effSweepTHaiku$ & [$\effSweepTHaikuLo$, $\effSweepTHaikuHi$] & \effSweepTHaikuPholmTab & $\effSweepXHaikuTab$ & [$\effSweepXHaikuLoTab$, $\effSweepXHaikuHiTab$] & \effSweepXHaikuPholmTab \\
Qwen 3.8 27B & $\effSweepTQwen$ & [$\effSweepTQwenLo$, $\effSweepTQwenHi$] & \effSweepTQwenPholmTab & $\effSweepXQwenTab$ & [$\effSweepXQwenLoTab$, $\effSweepXQwenHiTab$] & \effSweepXQwenPholmTab \\
Kimi K3 & $\effSweepTKimi$ & [$\effSweepTKimiLo$, $\effSweepTKimiHi$] & \effSweepTKimiPholmTab & $\effSweepXKimiTab$ & [$\effSweepXKimiLoTab$, $\effSweepXKimiHiTab$] & \effSweepXKimiPholmTab \\
\bottomrule
\end{tabular*}
\begin{tablenotes}[flushleft]
\footnotesize
\item \emph{Notes:} Differences of the same model on the same pages and
repeats. Negative CER and positive F1 differences favor the agentic run
(Panel A) and the sweep (Panel B). 95\% intervals in brackets (uncorrected);
$p$-values from the null-shifted bootstrap, Holm-corrected in each panel for
\nFamily{} contrasts.
\item \emph{Sources:} Author's calculations from the benchmark runs.
\end{tablenotes}
\end{threeparttable}
\end{table}

\begin{figure}[htbp]
\centering
\includegraphics[width=\linewidth]{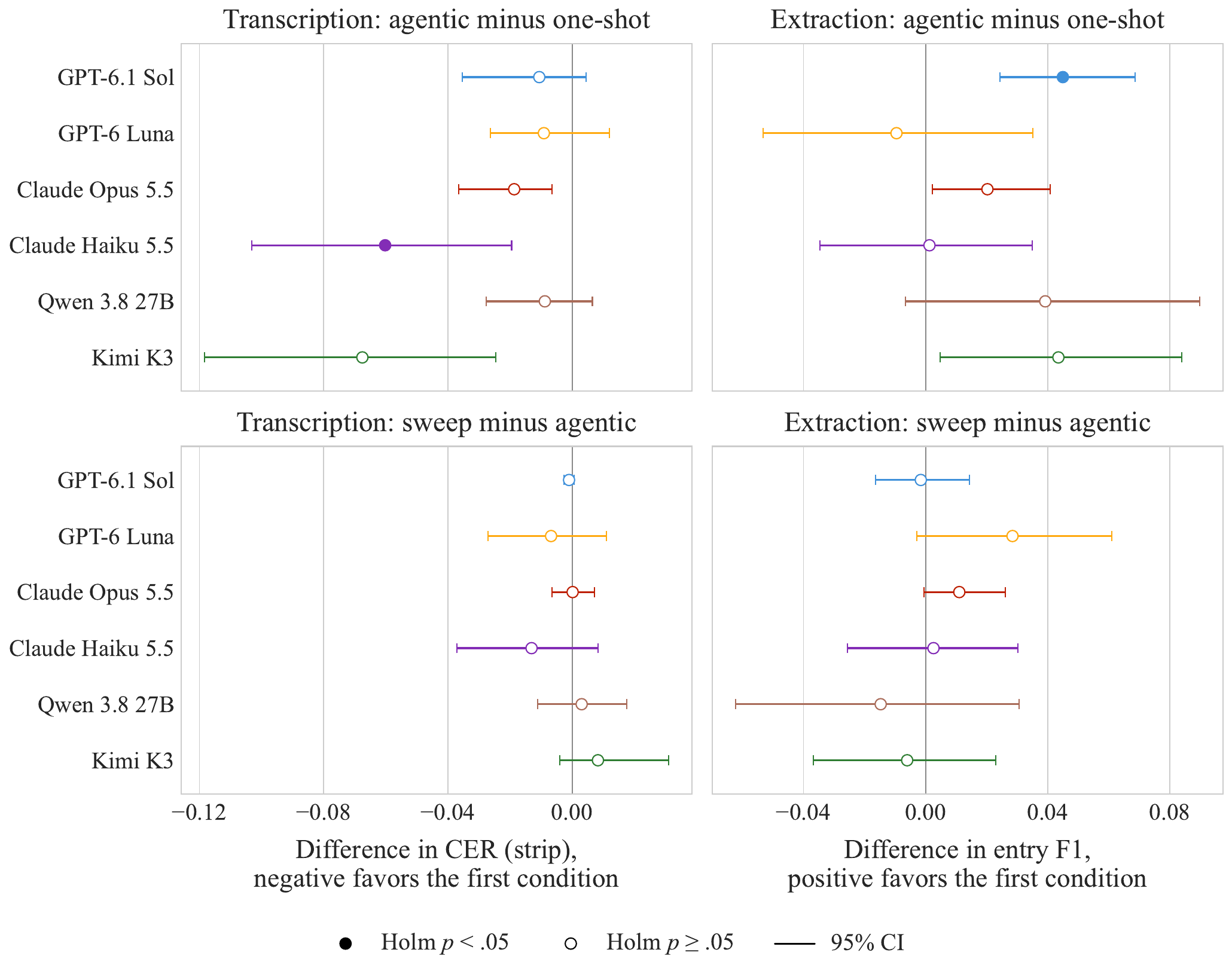}
\caption{Differences between conditions with 95\% intervals, by model and task.}
\label{fig:forest}
\fignotes{Each point is the difference between two conditions of the same model
on the same pages. Agentic minus one-shot on top, sweep minus agentic on the
bottom, for transcription (CER without markup, left) and extraction (entry F1,
right). Bars show uncorrected 95\% intervals. Filled points have a
Holm-corrected $p$-value below .05 within their family of \nFamily{} contrasts;
hollow points do not. Negative CER and positive F1 differences are in favor of
the first-named condition.}
\end{figure}

\begin{figure}[htbp]
\centering
\includegraphics[width=\linewidth]{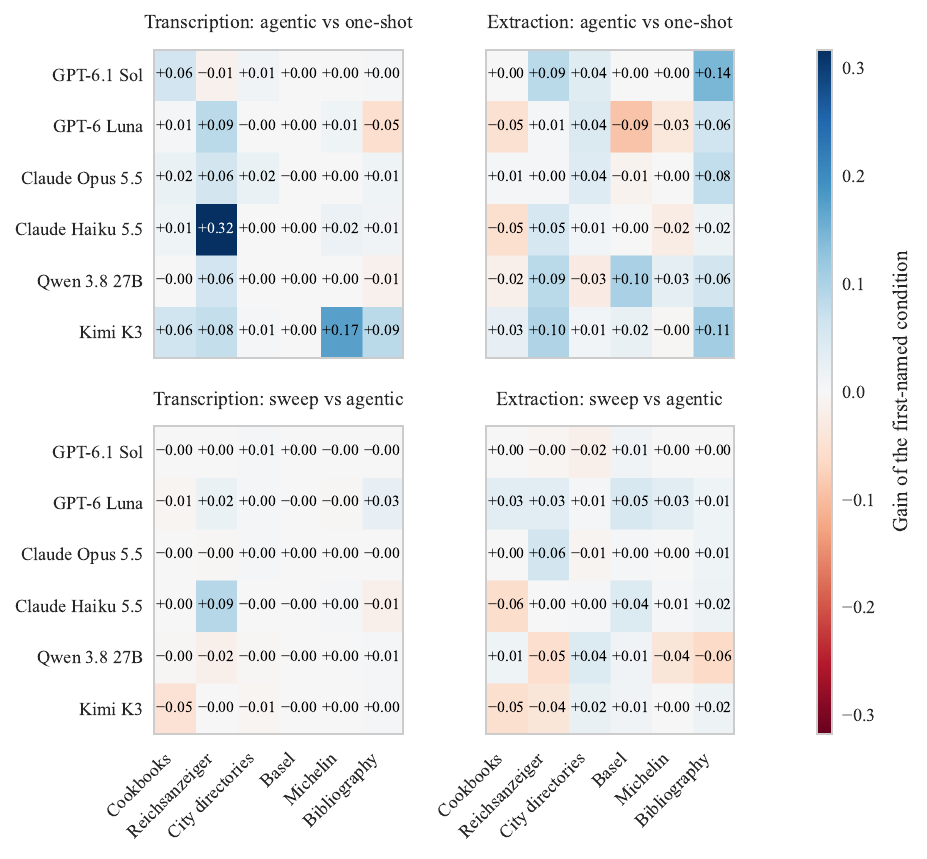}
\caption{Differences between conditions by model and source.}
\label{fig:heatmap}
\fignotes{Each cell is the difference of source means between two conditions of
the same model on the same ten pages (each averaged over two repeats). Agentic
versus one-shot on top, sweep versus agentic on the bottom, for transcription
(CER without markup, left) and extraction (entry F1, right). Signs are set such
that a positive value favors the first-named condition. Cells are point
estimates, no intervals; the tests pool all sources
(Table~\ref{tab:contrasts}).}
\end{figure}

Two of the \nFamily{} contrasts of the main family (agentic minus one-shot;
Table~\ref{tab:contrasts}, Panel A, and Figure~\ref{fig:forest}) survive Holm
correction. For Haiku, transcription CER falls from \cerToneshotstdHaiku{} with one call
to \cerTagenticHaiku{} under the loop, by more than two fifths (difference
$\effStdTHaiku$ [$\effStdTHaikuLo$, $\effStdTHaikuHi$], Holm $p$ =
\effStdTHaikuPholm{}).\footnote{Without \texttt{reich\_t\_01}, a page that the models
read in different orders, skewing its CER (Section~\ref{subsec:res_failures}), the
contrast for Haiku is $\effStdTHaikuNoReichOne$ [$\effStdTHaikuNoReichOneLo$,
$\effStdTHaikuNoReichOneHi$], while for Sol it is $\effStdTSolNoReichOne$
[$\effStdTSolNoReichOneLo$, $\effStdTSolNoReichOneHi$], which then excludes zero before
correction.} Sol's entry F1 rises from \entryFXoneshotstdSol{} to \entryFXagenticSol{},
which removes almost half of its distance to perfection (difference \effStdXSol{}
[\effStdXSolLo{}, \effStdXSolHi{}], Holm $p$ = \effStdXSolPholm{}). The remaining ten
are non-significant, but not shown to be equivalent, because gains smaller than the
half-widths of the intervals (\hwMainTMin{}--\hwMainTMax{} CER and
\hwMainXMin{}--\hwMainXMax{} entry F1) are unlikely to be detected.
Figure~\ref{fig:heatmap} and Table~\ref{tab:app_by_source} show where these two gains
come from.

The values by source are point estimates, without intervals, as the tests pool all
sources. On the \emph{Reichsanzeiger}, Haiku's CER decreases by more than half, from
\cerToneshotstdHaikuReich{} with one call to \cerTagenticHaikuReich{} in the agentic
condition ($\effStdTHaikuReich$). The decrease is below 0.02 in absolute terms on the
other sources, with the largest decrease of $\effStdTHaikuMichelin$ for the Michelin
pages. Sol's entry F1 improves on three sources, by \effStdXSolWhitaker{} on the cookery
bibliography, \effStdXSolReich{} on the \emph{Reichsanzeiger}, and \effStdXSolGreif{} on
the city directories. On the other sources, the cookbooks, Michelin guide, and Basel
address book, it does not change (\effStdXSolRecipe{} each). On the cookbooks and the
Michelin guide, one call effectively finds every entry. I interpret this as an
improvement on pages that a single call reads poorly, rather than an improvement
distributed across the benchmark.

In four further contrasts, the uncorrected interval excludes zero but the Holm $p$
exceeds .05. Two are Opus's: one, its transcription, is $\effStdTOpus$, about two fifths
of its one-call error. The other is its extraction, which is \effStdXOpus{}. The other
two are Kimi's. Its transcription contrast of $\effStdTKimi$ [$\effStdTKimiLo$,
$\effStdTKimiHi$] is the largest transcription point estimate of the family, and just
misses the threshold (Holm $p$ = \effStdTKimiPholm{}); its extraction contrast is
\effStdXKimi{}. Kimi's transcription contrast is driven largely by its truncated
one-shot answers (Section~\ref{subsec:res_failures}), \nKimiTrunc{} page-runs, the same
four pages in both repeats. These are from the Michelin guide ($\effStdTKimiMichelin$),
the bibliography ($\effStdTKimiWhitaker$), and the cookbooks ($\effStdTKimiRecipe$). For
comparison, the contrast on the \emph{Reichsanzeiger}, which has no truncated page, is
$\effStdTKimiReich$. Without the truncated page-runs, the contrast is
$\effStdTKimiNoTrunc$ [$\effStdTKimiNoTruncLo$, $\effStdTKimiNoTruncHi$], about a third
of the full contrast, but its uncorrected interval still excludes zero. Its extraction
contrast is largest on the bibliography (\effStdXKimiWhitaker{}) and the
\emph{Reichsanzeiger} (\effStdXKimiReich{}), the same two sources as for Sol.

For the remaining six contrasts, the agent condition is not distinguishable from one
call. In transcription, these are Sol, Luna, and Qwen, all with a difference of about
$-0.01$ and an interval that includes zero. For extraction, they are Luna
($\effStdXLuna$), Haiku (\effStdXHaiku{}), and Qwen (\effStdXQwen{}). Even ignoring
statistical significance, the direction is nearly uniform: all six transcription point
estimates are in favor of the agent, and Luna's extraction contrast is the only point
estimate in the family in favor of one call.

It does not seem to be the length of pages that determines where the gains arise. To
examine this, I rank-correlate the gain per page with the size of its reference
(characters in transcription, entries in extraction). Pooled across the models, the
correlation is low, with \rhoDensTAll{} [\rhoDensTAllLo{}, \rhoDensTAllHi{}] for
transcription and \rhoDensXAll{} [$\rhoDensXAllLo$, \rhoDensXAllHi{}] for extraction.
Two models gain more on longer pages, Haiku (\rhoDensTHaiku{} [\rhoDensTHaikuLo{},
\rhoDensTHaikuHi{}]) and Luna (\rhoDensTLuna{} [\rhoDensTLunaLo{}, \rhoDensTLunaHi{}]),
in transcription, where their one-call answers most often come back near-empty, while
Sol gains less ($\rhoDensTSol$ [$\rhoDensTSolLo$, $\rhoDensTSolHi$]) on them. For Opus
(\rhoDensTOpus{}), Qwen (\rhoDensTQwen{}) and Kimi ($\rhoDensTKimi$), the intervals
include zero. For extraction, all intervals include zero, with correlations from
$\rhoDensXLuna$ (Luna) to \rhoDensXHaiku{} (Haiku). Thus, where the loop gains is better
described in terms of where one call fails than in terms of page length.

For the second family (Table~\ref{tab:contrasts}, Panel B), none of the \nFamily{}
contrasts is significant. Holm $p$ is at or near 1 across all contrasts, with the lowest
on the Luna extraction (\effSweepXLunaPholm{}). Haiku's contrast on transcription is
largest ($\effSweepTHaiku$ [$\effSweepTHaikuLo$, \effSweepTHaikuHi{}]), while Luna's is
largest on extraction (\effSweepXLuna{} [$\effSweepXLunaLo$, \effSweepXLunaHi{}]). Both
intervals include zero. Without the 18 pilot pages, the values change little
($\effSweepTHaikuNoPilot$ [$\effSweepTHaikuNoPilotLo$, \effSweepTHaikuNoPilotHi{}] and
\effSweepXLunaNoPilot{} [$\effSweepXLunaNoPilotLo$, \effSweepXLunaNoPilotHi{}]). Sol's
contrast on transcription has the narrowest interval, $\effSweepTSol$
[$\effSweepTSolLo$, \effSweepTSolHi{}], because there is little room to improve on an
agentic CER of \cerTagenticSol{}. By source (Table~\ref{tab:app_by_source}, Panels C and
D), the largest transcription contrast is still Haiku's on the \emph{Reichsanzeiger},
where its CER falls by more than a third, from \cerTagenticHaikuReich{} agentic to
\cerTsweepHaikuReich{} in the sweep. Since the sweep changes the prompt and the view
tool, the family tests this more thorough configuration as a whole, and it shows no
detectable gain over the default loop. Its point estimates favor the sweep in only half
of the \nFamily{} contrasts.

\subsection{Tool Use and Letter Forms}
\label{subsec:res_process}

How much do the agents use the tools available to them (Table~\ref{tab:app_tool_use})?
For the closed models, mean tool calls per transcription page rise from Luna's
\toolsTLuna{} through Haiku's \toolsTHaiku{} and Opus's \toolsTOpus{} to Sol's
\toolsTSol{}, whereas the open-weight models, Qwen (\toolsTQwen{}) and Kimi
(\toolsTKimi{}), use about twice as many as Sol, the most active closed model. At the
median, Luna uses \toolsTLunaMedian{}, Haiku \toolsTHaikuMedian{}, Opus
\toolsTOpusMedian{}, Sol \toolsTSolMedian{}, Qwen \toolsTQwenMedian{}, and Kimi
\toolsTKimiMedian{}. For extraction, the mean calls per page are \toolsXLuna{} for Luna,
\toolsXHaiku{} for Haiku, \toolsXOpus{} for Opus, \toolsXSol{} for Sol, \toolsXQwen{}
for Qwen, and \toolsXKimi{} for Kimi. The view tool is used on nearly all transcription
pages by Qwen (\shareViewToolTQwenPct{}), Kimi (\shareViewToolTKimiPct{}), and Sol
(\shareViewToolTSolPct{}), and on fewer by Opus (\shareViewToolTOpusPct{}), Haiku
(\shareViewToolTHaikuPct{}), and Luna (\shareViewToolTLunaPct{}). Yet it seems that
calls and gain are only weakly related. To assess this, I rank-correlate the number of
tool calls per page with the agentic difference, which yields $\rhoToolsTAll$ in
transcription (a negative value means more calls where the gain is larger) and
\rhoToolsXAll{} in extraction. By model, the correlation in transcription is strongest
for Opus ($\rhoToolsTOpus$) and Haiku ($\rhoToolsTHaiku$) and weakest for Luna
($\rhoToolsTLuna$).

\begin{figure}[htbp]
\centering
\includegraphics[width=\linewidth]{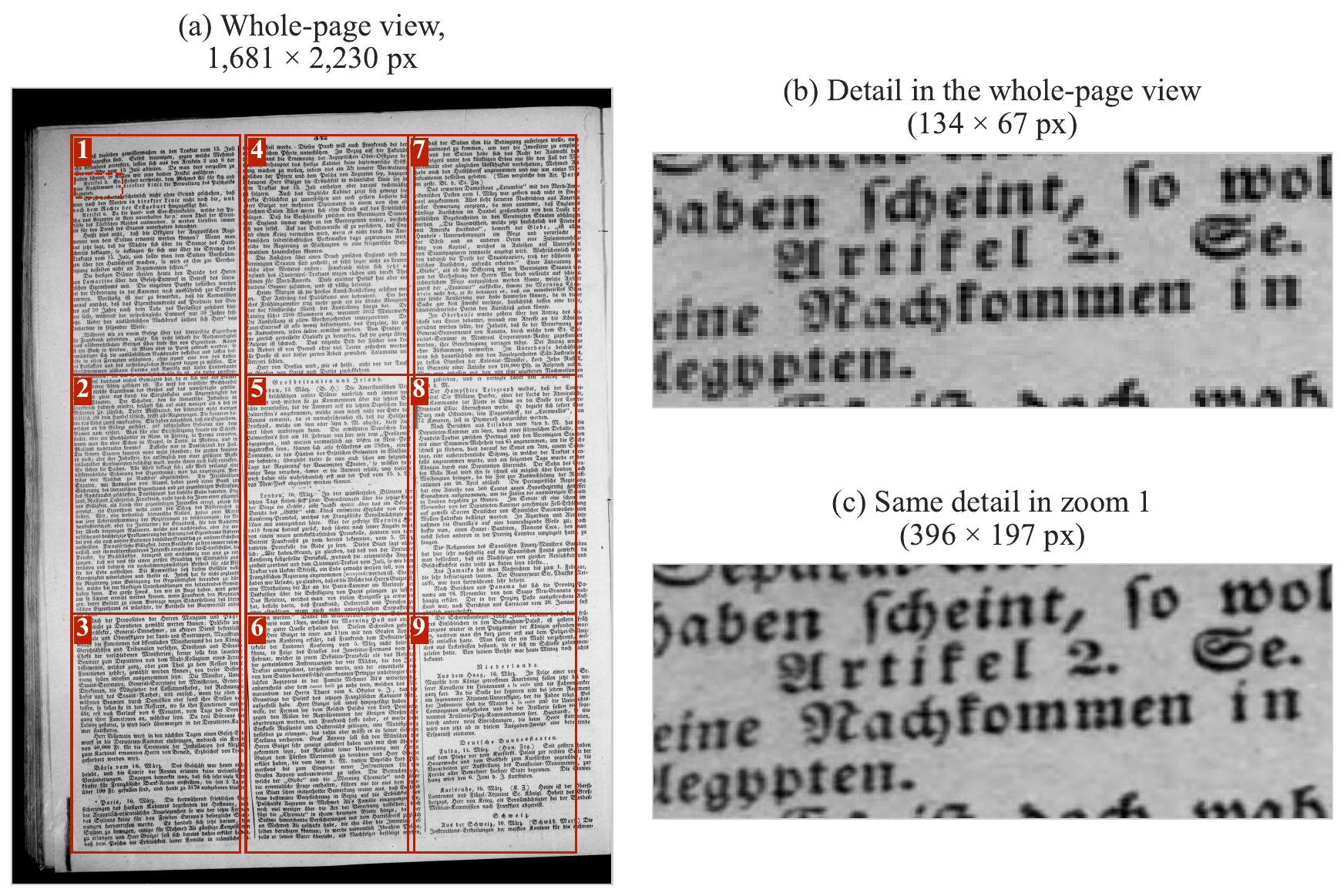}
\caption{Page 342 of the \emph{Reichsanzeiger} (\texttt{reich\_t\_02}) and the
nine regions of Haiku's first agentic run.}
\label{fig:zoom}
\fignotes{(a) Whole-page view that the Claude models receive, 1,681 by 2,230
pixels, with the nine zoom regions of the first repeat labeled in the order of
calls; (b) a close-up of one detail of that view; and (c) the same detail in
the first zoom, cut from the full-resolution scan. The page has three columns.}
\end{figure}

The agents use the view tool especially on gazette pages. The models receive the
\emph{Reichsanzeiger} pages (scans 4,111--5,396 px) at different widths. The Claude
models receive them at 1,423--1,681 px, about a third, Sol and Luna at 4,345--4,764 px,
Qwen at 3,232--3,520 px, and Kimi at 2,828--3,080 px. For \texttt{reich\_t\_02}, the
page discussed in the introduction, the whole-page view measures 1,681 of 4,951 px
(Figure~\ref{fig:zoom}). Here, Haiku cuts nine full-resolution crops in repeat 1 and
reaches a CER of 0.052, against 0.988 with one call. In repeat 2, it cuts six crops and
reaches 0.063, against 0.951. At the source level, this is Haiku's fall from
\cerToneshotstdHaikuReich{} to \cerTagenticHaikuReich{} on the \emph{Reichsanzeiger}.
Yet a higher resolution is not the whole story, as Luna receives images more than twice
as wide as Haiku's and still returns near-empty answers (\nNearEmptyOneshotLuna{} with
one call, \nNearEmptyAgenticLuna{} agentic). Opus, which receives the same image size as
Haiku, produces no near-empty answer in either condition. Model size and architecture
may thus play an independent role in the quality of transcription. Since image size is
not varied systematically in the benchmark, this remains a conjecture.

Next, I investigate whether the loop changes the content of the transcriptions. All
three conditions instructed the models to keep historical letter forms as printed
(Online Appendix~\ref{app:oneshot}). There are, in total, \nLongsPages{} pages with a
long s in the reference, with \longsGT{} per page (Table~\ref{tab:app_cer_variants}).
Overall, more long s are produced under the loop condition. Opus goes from
\longsToneshotstdOpus{} with one call to \longsTagenticOpus{} agentic, a more than
tenfold increase, Sol from \longsToneshotstdSol{} to \longsTagenticSol{}, and Kimi from
\longsToneshotstdKimi{} to \longsTagenticKimi{}. Fewer are produced under the loop by
Haiku (\longsToneshotstdHaiku{} to \longsTagenticHaiku{}), Luna (\longsToneshotstdLuna{}
to \longsTagenticLuna{}), and Qwen (\longsToneshotstdQwen{} to \longsTagenticQwen{}).

The highest count of any model (Opus, agentic) is well under half of the reference's.
Tesseract keeps \longsTtesseractTesseract{}. If the long s is folded into the round s,
even for Opus, \longsShareFoldOpus{} of the gain disappears, with $\effStdTOpusFold$
[$\effStdTOpusFoldLo$, \effStdTOpusFoldHi{}] folded against $\effStdTOpus$ unfolded.
Haiku changes little, with $\effStdTHaikuFold$ against $\effStdTHaiku$, and Sol has
$\effStdTSolFold$ against $\effStdTSol$. Part of the agentic gain can thus be a matter
of letter forms kept, not of the actual characters read.

\subsection{Failures}
\label{subsec:res_failures}

The different conditions all present different failure cases. For the one-call runs, the
most common failure case producing high CER is the model not transcribing the full page
(a near-empty answer, under a tenth of the reference's length). This is true for
\nNearEmptyOneshot{} of \nPageRunsT{} of these runs, in particular, for
\nNearEmptyOneshotReich{} of them on \emph{Reichsanzeiger} pages. By model, it is most
prevalent with Luna (\nNearEmptyOneshotLuna{}) and Haiku (\nNearEmptyOneshotHaiku{}), as
well as Sol (\nNearEmptyOneshotSol{}), and does not occur with Opus, Qwen, or Kimi. In
Sol's case, the cookbook page \texttt{recipe\_t\_07} yields an empty string in one
repeat, both flags false, a combination the agent's validator refuses
(Section~\ref{subsec:verification}). None of the \nNearEmptyOneshot{} show a truncation.
Luna leaves gap markers or bracketed statements in its erroneous transcripts,
e.g.\ \enquote{[Three-column newspaper text in German Fraktur; extensive body text is
visible but cannot be transcribed reliably at this resolution.]}. Haiku instead left
four of six empty with the \texttt{transcription\_not\_possible} flag set. In the
agentic runs, there are only \nNearEmptyAgentic{} near-empty answers (Luna
\nNearEmptyAgenticLuna{}, Haiku \nNearEmptyAgenticHaiku{}), and Sol reads
\texttt{recipe\_t\_07} at CER 0.079. One-call and agentic runs alike can produce a wrong
reading order on \texttt{reich\_t\_01}. This is due to a layout quirk: a horizontal rule
splits the page into two bands of two columns; the lower-left column ends
\enquote{Kolo-}, the lower-right begins \enquote{nialgesetze}; the reference reads the
bands in sequence. The prompt asks for a transcription column by column and does not
say how to treat such bands.

Each model has six runs on this page (three conditions, two repeats). Fourteen runs
follow the band order of the reference (Opus 6, Haiku 4, Qwen 3, Sol 1) and reach a CER
of 0.00--0.04. Another fourteen read down the columns (Kimi 6, Sol 5, Qwen 3), with a
CER of about 0.41. Luna's six runs and two of Haiku's follow neither order, at
0.34--0.64. Scored against a reference in column order, the fourteen column-order
predictions fall to 0.02--0.04. On this page, the score thus measures the order of the
blocks more than the reading of the characters, which is why I rerun the main family
without it (footnote in Section~\ref{subsec:res_contrasts}).

A second one-call failure case is unique to Kimi. For four pages, the same in both
repeats (\nKimiTrunc{} page-runs), the answer ends mid-word or mid-phrase, with 19--47\%
of the reference's characters; for \texttt{whitaker\_t\_01}, the answer ends with
\enquote{Chancellour to Her}. The 131,072-token limit is far from reached, and the
reason for the finish is \enquote{stop} on all page-runs, so the API does not signal the
truncation. Seven of the eight answers lack flags the schema requires.

The agentic runs fail in other ways. The open-weight agents add layout formatting not in
the schema. Qwen centers and indents the lines of \texttt{reich\_t\_08} with 1,062
\texttt{\&nbsp;} entities, a third of the file's characters, and Kimi indents
\texttt{basel\_t\_02} with 156. The stripped CER treats them as layout
(Section~\ref{subsec:metrics}) with 0.045 and 0.007, while the raw CER is 0.55 and 0.30.
That contributes to the higher markup factor of both agents, Qwen with
\markupRatiooneshotstdQwen{} one call and \markupRatioagenticQwen{} agentic, Kimi
\markupRatiooneshotstdKimi{} and \markupRatioagenticKimi{}. An agent may also see text
and not write it. In one run of \texttt{reich\_t\_08}, Haiku cut nine crops and wrote
once, omitted an honors list of about 390 of the page's 1,715 words, and verified
without looking at the page again (CER 0.48 against 0.08 with one call). Luna viewed
none of \texttt{whitaker\_t\_06} and wrote its two-column contents list as rows across
the columns, in both repeats (0.51 against 0.003). In extraction, Haiku split three
recipes in \texttt{recipe\_x\_08} into five entries, none of which matched the reference
(entry F1 0 against 1). These are all well-formed files, as the validator checked only
form, not content.

\subsection{Cost and Accuracy}
\label{subsec:res_cost}

\begin{table}[htbp]
\centering
\caption{Cost per 1,000 pages by model, condition and task (USD).}
\label{tab:costs}
\begin{threeparttable}
\setstretch{1}\footnotesize
\begin{tabular}{@{}l r r r r r r@{}}
\toprule
 & \multicolumn{3}{c}{Transcription} & \multicolumn{3}{c}{Extraction} \\
\cmidrule(l){2-4}\cmidrule(l){5-7}
Model & One-shot & Agentic & Sweep & One-shot & Agentic & Sweep \\
\midrule
\multicolumn{7}{@{}l}{\emph{Panel A. List price}} \\
GPT-6.1 Sol & 47.41 & 128.83 & 146.37 & 45.78 & 119.25 & 145.07 \\
GPT-6 Luna & 2.07 & 4.35 & 5.44 & 2.13 & 5.25 & 6.51 \\
Claude Opus 5.5 & 100.09 & 237.03 & 448.40 & 107.37 & 211.32 & 407.00 \\
Claude Haiku 5.5 & 2.10 & 5.17 & 6.03 & 2.90 & 6.99 & 7.85 \\
Qwen 3.8 27B & 10.21 & 69.00 & 111.45 & 11.87 & 45.96 & 93.83 \\
Kimi K3 & 97.55 & 912.10 & 2,179.19 & 99.92 & 473.37 & 1,354.80 \\
\midrule
\multicolumn{7}{@{}l}{\emph{Panel B. After the batch and flex discounts}} \\
GPT-6.1 Sol & 23.71 & 64.41 & 73.19 & 22.89 & 59.63 & 72.53 \\
GPT-6 Luna & 1.04 & 2.18 & 2.72 & 1.07 & 2.62 & 3.25 \\
Claude Opus 5.5 & 50.04 & 237.03 & 448.40 & 53.68 & 211.32 & 407.00 \\
Claude Haiku 5.5 & 1.05 & 5.17 & 6.03 & 1.45 & 6.99 & 7.85 \\
Qwen 3.8 27B & 10.21 & 69.00 & 111.45 & 11.87 & 45.96 & 93.83 \\
Kimi K3 & 97.55 & 912.10 & 2,179.19 & 99.92 & 473.37 & 1,354.80 \\
\bottomrule
\end{tabular}
\begin{tablenotes}[flushleft]
\footnotesize
\item \emph{Notes:} Costs from the tokens the runs recorded, at the providers' list prices; the runs of GPT-6.1 Sol and GPT-6 Luna through the ChatGPT login are priced at OpenAI's API rates. Panel B applies the 50\% batch discount to the one-shot runs of the OpenAI and Anthropic models and the 50\% flex discount to the agentic and sweep runs of the OpenAI models \parencite{openai2026batch, openai2026flex, anthropic2026pricing}; other cells are unchanged. Tesseract, Kraken and GLiNER2 ran locally at no API cost.
\item \emph{Sources:} Author's calculations from the run records of the benchmark.
\end{tablenotes}
\end{threeparttable}
\end{table}

\begin{figure}[t]
\centering
\includegraphics[width=\linewidth]{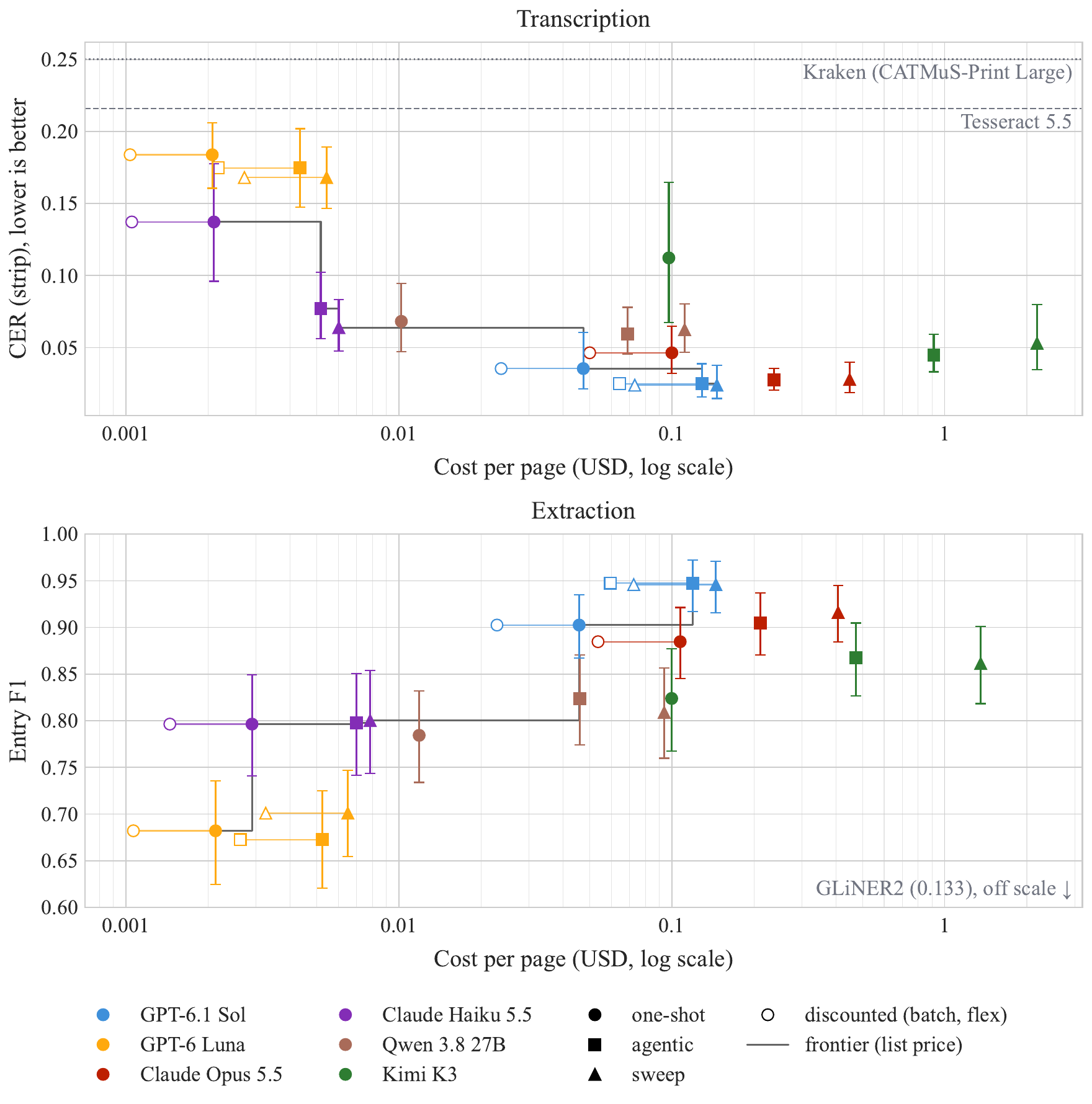}
\caption{Accuracy and cost per page, by model and condition.}
\label{fig:cost_accuracy}
\fignotes{Cost per page at list price (log scale), with 95\% intervals on the
accuracy axis. Hollow markers give the cost after the 50\% batch discount
(one-shot runs of the OpenAI and Anthropic models) and the 50\% flex discount
(agentic and sweep runs of the OpenAI models). The gray step line is the
frontier at list price: the systems for which no other system is both cheaper
and more accurate. The dashed line is the Tesseract transcription baseline. The
extraction panel shows entry F1 from .6 to 1 (GLiNER2 lies below, at
\entryFXglinerTwoGlinerTwo{}, and is marked at the bottom). Scores are on the
reviewed ground truth.}
\end{figure}

Table~\ref{tab:costs} gives the cost per 1,000 pages, the unit in which historians
budget, for every model and condition. At list price, the agent costs \costRatioMinT{}
to \costRatioMaxT{} times as much as one call in transcription and \costRatioMinX{} to
\costRatioMaxX{} times as much in extraction. Per 1,000 transcription pages, Haiku rises
from \$\costkToneshotstdHaiku{} to \$\costkTagenticHaiku{} and Sol from
\$\costkToneshotstdSol{} to \$\costkTagenticSol{}. The factor is smallest for Luna
(\$\costkToneshotstdLuna{} to \$\costkTagenticLuna{}) and largest for Kimi
(\$\costkToneshotstdKimi{} to \$\costkTagenticKimi{}). The sweep costs another
\sweepRatioMin{} to \sweepRatioMax{} times the agentic run, without a detectable gain in
accuracy, and Kimi's sweep is the costliest system at \$\costkTsweepKimi{}.

Figure~\ref{fig:cost_accuracy} plots these costs against accuracy. Its frontier consists
of the systems for which no other system is both cheaper and more accurate, and no Opus,
Kimi, or Qwen model lies on it in either task. The loop moves two models along the
frontier. In transcription, Haiku's CER falls from \cerToneshotstdHaiku{} to
\cerTagenticHaiku{} at \$\costkToneshotstdHaiku{} and \$\costkTagenticHaiku{}. In
extraction, Sol's entry F1 rises from \entryFXoneshotstdSol{} to \entryFXagenticSol{} at
\$\costkXoneshotstdSol{} and \$\costkXagenticSol{}. These are the two contrasts that
survive the Holm correction. The loop moves the other models mainly up the cost axis.

Discounts change this picture differently for the providers. OpenAI gives its batch
discount on one call and a flex discount, with slower processing, on the agentic and
sweep runs \parencite{openai2026flex}. Both of Sol's costs thus halve, to
\$\costkToneshotstdSolDisc{} and \$\costkTagenticSolDisc{}, with the ratio unchanged.
Anthropic's 50\% discount applies to the asynchronous Batch API only
\parencite{anthropic2026pricing}, so that one call halves and the agent does not (Haiku
\$\costkToneshotstdHaikuDisc{} and \$\costkTagenticHaikuDisc{}), and the gap widens. I
apply no discount to the open-weight models. The agent is also slower. A transcription
page takes Haiku \wallToneshotstdHaiku{} seconds with one call and \wallTagenticHaiku{}
agentic, Sol \wallToneshotstdSol{} and \wallTagenticSol{}, and Kimi
\wallToneshotstdKimi{} and \wallTagenticKimi{}.

\section{When the Agent Is Worth Its Cost}
\label{sec:discussion}

\subsection{Where One Call Fails}
\label{subsec:when_loop_pays}

Overall, Mabillon helps on particular pages where a single API call fails. Of the
\nFamily{} main contrasts, only two survive Holm, both driven by sources where one call
visibly fails (Section~\ref{subsec:res_contrasts}). Moreover, page length alone does not
predict the gain, with a pooled rank correlation of \rhoDensTAll{} [\rhoDensTAllLo{},
\rhoDensTAllHi{}] in transcription, and \rhoDensXAll{} [$\rhoDensXAllLo$,
\rhoDensXAllHi{}] in extraction. Haiku on the \emph{Reichsanzeiger} is the clearest case
where, likely through its whole-page view at about a third of the scan width
(Section~\ref{subsec:res_process}), one call produces \nNearEmptyOneshotHaiku{}
near-empty answers. In the agent condition, on the other hand, full-resolution crops
likely restore transcription fidelity, and near-empty answers fall to
\nNearEmptyAgenticHaiku{}.

For extraction, only Sol produces a significant gain, mostly on the cookery bibliography
and the \emph{Reichsanzeiger}; these are also sources that are long and contain many
entries, which one call once again leaves out. The entry F1 rises by
\effStdXSolWhitaker{} and \effStdXSolReich{} there and shows no change where one call
already finds every entry (cookbooks, Michelin). Thus, for extraction, the advantage of
the agentic condition may be a gain in completeness: the agent records entries one call
leaves out, due to its tool use, loop instructions and file output procedure
(Section~\ref{subsec:tools}). Such omitted entries are, moreover, a known failure of one
call, as \textcite{stelterDataRetrievalLocal2026} find that source-specific Python code
beats LLMs on local heritage books, mainly because the models omit or invent entries.
Sol's gain thus answers the omission half of that failure, yet the benchmark does not
show a gain against invented entries.

These results are generally in agreement with the extant literature.
\textcite{buhler2026} find image size a constraint and show that a column split leads to
gains in output quality on their Munich city directories, and zooming more generally
helps on detailed images \parencite{wu2023, shen2024}. Page by page, for the example of
\texttt{reich\_t\_02}, the validator passed at the first commit, so the gain likely came
from the nine views the model performed (Section~\ref{subsec:unit_protocol}). Across
pages, calls and gain are also only weakly related, with a rank correlation of
$\rhoToolsTAll$ in transcription and \rhoToolsXAll{} in extraction. Nevertheless, the
mean of one run on one source type may hide where the failures sit.
\textcite{buhler2026} and \textcite{greif2025} report CERs of 0.007 and 0.0084 from one
run each; both sources are directories, which one call also reads without near-empty
answers here. The near-empty answers show the complement: failures that sit on one page
type (\nNearEmptyOneshotReich{} of \nNearEmptyOneshot{} on the gazette) and that a mean
over a single source type would not show. Interestingly, this is the same pattern as in
traditional OCR, where, as \textcite{hill2019} show, errors are not random either,
though here the mechanism may be the resolution of the view, not long s and ligatures.

The gains cannot be attributed to zooming alone, since the validator and re-reading are
measured together in the agentic conditions (Section~\ref{subsec:verification}). Luna
failed on the \emph{Reichsanzeiger} despite wider images, \nNearEmptyOneshotLuna{}
near-empty answers with one call, \nNearEmptyAgenticLuna{} agentic, and
\emph{Reichsanzeiger} CER still \cerTagenticLunaReich{}. Sol's \texttt{whitaker\_x\_03}
gain came without a view, although the parts of the loop are not separable from
resolution. One call per tile or column, as in the column split of
\textcite[6, 10]{buhler2026}, might recover dense pages without a loop, but the
benchmark design has no such condition.

Where one call already reads the page accurately, the agentic condition only adds cost,
at no detectable gain in accuracy, and the sweep condition, which adds additional
instructions that should nudge the agent to be more thorough, changes none of its
\nFamily{} contrasts, although non-significance is not equivalence, as most intervals
are wide (half-widths \hwMainTMin{}--\hwMainTMax{} CER, \hwMainXMin{}--\hwMainXMax{}
entry F1). No gain worth the price is shown, which is weaker than no gain.

\textcite[7]{li2026} find that untrained zoom gained nothing on average in question
answering over modern long documents, whereas in my benchmark untrained agents did
indeed gain on pages one call reads poorly. Importantly, this may be due simply to a
difference in the task: for transcription every region matters, and a character metric
checks the answer programmatically. \textcite{hufe2026} had moved page reading out of
the Chronos agent after, in their judgment, images hurt performance; I instead find no
significant agentic loss among \nFamily{} contrasts, though single pages lose. Moreover,
unlike for Chronos, for Mabillon each benchmark page is its own session, so images do
not accumulate across pages in the agent's context, which may prevent the loss of
accuracy that comes with a long context. With regard to prompted re-reading, where
\textcite{crosilla2025} found small, inconsistent gains on handwriting, I note that
Mabillon's feedback is external, which self-correction needs \parencite{gou2023}, but
checks form via the schema validator only; reading errors are left to the agent and the
image. \textcite[186]{humphries2025} find no gains for a model correcting its own
transcription against the image; their correction pass sees the same downscaled image
again. By contrast, Mabillon's agent adds full-resolution crops and a validator outside
the model, which may be the reason why a same-model loop gains here on pages one call
reads poorly.

At the same time, there seems to be some cost of the freedom to rewrite: an agent free
to rewrite can lose text one call read correctly. Indeed, Haiku omitted an honors list
on \texttt{reich\_t\_08}, and Luna read a contents list across columns on
\texttt{whitaker\_t\_06} (Section~\ref{subsec:res_failures}). The cost of rewriting is
known from studies on OCR post-correction with language models, as
\textcite[139]{boros2024} find that LLM correctors mostly degrade the input across
fourteen models, and systems in HIPE-OCRepair improve noisy input but overcorrect clean
input \parencite{ehrmann2026}. This is paralleled by the findings of this paper---the
loop gains where the first reading is poor and can lose where it was good; the two lost
pages above had a one-call CER of 0.08 and 0.003. Yet, there is one important
difference. Those correctors see text only, whereas Mabillon's agent sees the page, and
still sometimes loses text it had read.

\subsection{Transcription as Measurement}
\label{subsec:measurement}

Importantly, where the errors cluster seems to matter as much as their overall quantity.
\nNearEmptyOneshotReich{} of \nNearEmptyOneshot{} near-empty one-shot answers are on
\emph{Reichsanzeiger} pages. One call per page with Luna or Haiku would lack exactly the
dense gazette pages (\nNearEmptyOneshotLuna{} and \nNearEmptyOneshotHaiku{} near-empty
answers), yet each call still returns a well-formed file. Error that varies in this
manner with page type can correlate with covariates and bias estimates even at small
average error \parencite{egami2023, battaglia2025, ludwig2025}.

Moreover, what a transcription records is in itself a measurement choice: instructing
models to produce markup leads to a factor of raw over stripped CER of
\markupRatiooneshotstdOpus{}--\markupRatioagenticSol{} for Sol and Opus
(Section~\ref{subsec:res_transcription}). Thus, how much of the remaining error is
structure (headings, emphasis, tables, page-number tags, etc.) that models deliver and
OCR does not is a relevant question to the transcription process
\parencite[see also][]{goetz2026}, since producing a certain deterministic output
structure for varied inputs may be one of the main advantages of LLMs over OCR.

Since later extraction reads the text, the main metric is still text alone, for
comparability with OCR. The loop leaves Sol's and Opus's markup error largely
uncorrected, and agents can add markup nobody requested. Counted as text, the
\texttt{\&nbsp;} entities of Qwen and Kimi alone would make two pages among the largest
agentic losses of the benchmark (raw CER 0.55 and 0.30); counted as layout, neither page
is a large loss (0.045 and 0.007, against 0.27 and 0.006 with one call). A user of the
loop should therefore check how the metric treats what the agent adds. Letter forms
raise the same question. Opus, Sol, and Kimi keep more long s under the loop, and Haiku,
Luna, and Qwen fewer (Section~\ref{subsec:res_process}), and folding the long s into the
round s removes \longsShareFoldOpus{} of Opus's gain. Diplomatic (as printed) and
normalized transcriptions serve different questions, and a digitization should state
which of the two it is. Reading order is a third convention. On \texttt{reich\_t\_01},
the same model (Sol, Qwen) reads the page in both orders, with a CER of about 0.41
against 0.04 or less, although nearly all characters are right
(Section~\ref{subsec:res_failures}). The order matters for sentences that run across
column breaks, but not for word counts. On letter forms and silent correction,
\textcite[1]{lee2026} find that, given scrambled words, many VLMs return the correct
spelling instead of what the image shows, and
\textcite{levchenkoEvaluatingLLMsHistorical2025} finds that, on print, Gemini and Qwen
add archaic letters not on the page to the transcription. The long-s counts are the same
question looked at from the other side. Every model keeps well under half of the
reference's long s, so all normalize, and the loop changes how much (in both
directions). As \textcite[204--205]{cordell2017} argues, the provenance of machine-made
text belongs in the source description, which the checklist in Table~\ref{tab:checklist}
takes up.

\subsection{Choosing and Validating a Workflow}
\label{subsec:framework}

In general, the model seems to be more important than the workflow. For transcription,
one call with Sol performs at \cerToneshotstdSol{} against Luna's \cerToneshotstdLuna{},
and \cerTtesseractTesseract{} for Tesseract. The largest agentic differences of any
model are Kimi's ($\effStdTKimi$) and Haiku's ($\effStdTHaiku$), but both remain smaller
than the overall gap between Sol and Luna. For extraction, one call with Sol at an entry
F1 of \entryFXoneshotstdSol{} is much better than Luna at \entryFXoneshotstdLuna{}, and
the largest agentic gain is Sol's \effStdXSol{}.

Thus, the loop helps mostly where one call visibly fails---namely on near-empty answers
or omitted entries---and where the model can read the zoomed crops. This is most
prominently the case with Haiku on the \emph{Reichsanzeiger}, with a CER that improves
from \cerToneshotstdHaikuReich{} to \cerTagenticHaikuReich{}. For Luna, most of its
near-empty answers are removed (\nNearEmptyOneshotLuna{} to \nNearEmptyAgenticLuna{}) in
the agentic condition, but crops remain misread, especially for the
\emph{Reichsanzeiger}, where its CER goes from \cerToneshotstdLunaReich{} to
\cerTagenticLunaReich{}. Haiku overall goes from \cerToneshotstdHaiku{} to
\cerTagenticHaiku{} at \$\costkTagenticHaiku{} per 1,000 pages, whereas one call of Sol
stands at \cerToneshotstdSol{} with a cost of \$\costkToneshotstdSol{}. In summary, the
gap between small and large models narrowed under the agentic condition, but it did not
close.

Based on my findings, a useful heuristic for historians is that a strong model on
sources with a clean layout should first be tested with one call on a pilot. Only if one
call visibly fails on the pilot---i.e., it produces near-empty answers or omitted
entries---may the loop be worth its cost. Either way, a hand-checked ground truth should
be used to detect and correct non-random error patterns \parencite{ludwig2025,
angelopoulos2023}. Costs can be estimated from the pilot. Validation remains highly
important, with or without the agent.

\begin{table}[tbp]
\centering
\caption{What a dataset digitized with a language model should report.}
\label{tab:checklist}
\begin{threeparttable}
\setstretch{1}\footnotesize
\begin{tabular}{@{}L{0.18\linewidth}L{0.76\linewidth}@{}}
\toprule
Item & What to report \\
\midrule
Source scans & Holding institution, digitization, and pixel size of the page images \\ \addlinespace[5pt]
Model & Identifier, provider and serving host, date of the run, reasoning level \\ \addlinespace[5pt]
Workflow & One call or agent; tools and limits on tool calls; prompt or its hash; schema and its version \\ \addlinespace[5pt]
Image sent & Size of the image the model received; downscaling, cropping, or padding \\ \addlinespace[5pt]
Conventions & Diplomatic or normalized transcription; treatment of letter forms, markup, and reading order \\ \addlinespace[5pt]
Failures & Empty or near-empty answers, pages closed for review, pages rerun \\ \addlinespace[5pt]
Validation & Size of the hand-checked sample and how it was drawn; metric and scoring code; error rate with its interval \\ \addlinespace[5pt]
Deposit & Where the run record, prompts, and hand-checked sample are kept \\
\bottomrule
\end{tabular}
\begin{tablenotes}[flushleft]
\footnotesize
\item \emph{Notes:} The items apply to any workflow, with or without an agent.
Mabillon's run record (Section~\ref{subsec:run_record}) holds most of the model,
workflow, and image items and the pages closed for review; the other items are the
researcher's to state.
\item \emph{Sources:} Author's compilation.
\end{tablenotes}
\end{threeparttable}
\end{table}

\subsection{Outlook}
\label{subsec:outlook}

Today the loop shows no detectable gain in most comparisons. The agent costs
\costRatioMinT{}--\costRatioMaxT{} times as much as one call in transcription, and
\costRatioMinX{}--\costRatioMaxX{} in extraction, with only two of \nFamily{} contrasts
significant (Section~\ref{subsec:res_cost}), and where one call reads the page, a
stronger model reaches a lower error than the loop, though at a higher price: Haiku with
the loop \cerTagenticHaiku{} at \$\costkTagenticHaiku{} per 1,000 pages, Sol with one
call \cerToneshotstdSol{} at \$\costkToneshotstdSol{}. Importantly, both procedures
remain cheap against hand keying, as \textcite{griesshaber2025}, for their patent
registers, put a model pipeline at a 205th of the cost of research assistants, so that
two to nine times one call is likely still far below the cost of a person, although much
higher than the cost of using freely available OCR models such as Tesseract and Kraken.

As prices for a given level of LLM capability fall, these calculations may change.
\textcite{cottier2025} find that the price of reaching a fixed benchmark score fell by a
factor of 9 to 900 per year, depending on the milestone, although the fastest declines
are recent and may not persist. On two historical source types, \textcite{goetz2026cdsi}
compare the best proprietary model of 2026 against that of 2025 with one call, which
yields a transcription CER of 0.038 against 0.047 at \$12.85 against \$33.62 per 1,000
pages, and an extraction entry F1 of .97 in both years at \$15.56 against \$75.58. This
leads me to conjecture that, if capabilities continue to develop at the current pace,
small models may in the future serve as general-purpose transcribers and extractors,
once models of the size of Haiku and Luna reach today's strong-model accuracy at a
fraction of the price, considering that the loop's cost factor applies to a small base,
too. It is also true, however, that the evidence from the benchmark in this paper cuts
both ways: Haiku's loop narrows the gap to Sol (\cerToneshotstdHaiku{} to
\cerTagenticHaiku{}, against Sol's \cerToneshotstdSol{}); Luna's does not yet
(\emph{Reichsanzeiger} CER still \cerTagenticLunaReich{}, the crops misread).

Compared to general-purpose OCR and fine-tuned models, such a general small-model
transcriber-extractor may have a number of advantages. It requires no additional
training data and no separate model per typeface---OCR models may need retraining on
hand-transcribed lines for a new typeface \parencite{wick2020calamari, muehlberger2019},
although \textcite{semnani2025} find that a fine-tuned 3-billion-parameter model beats
frontier models used without training, such that fine-tuning keeps an edge where labeled
training data exist readily.

If the small-model general-purpose transcriber-extractor becomes a reality, it would
considerably simplify many workflows. The user supplies a JSON schema and the source
files, and the agent returns validated output in that structure, with a run record.
Validation stays important throughout. The benchmark can also be rerun with the same
pages, scorer, and analysis, to track the agentic gain per model generation.

\subsection{Limitations}
\label{subsec:limitations}

The paper faces a number of limitations. The ground truth of the benchmark was drafted
by GPT-6.1 Sol, one of the six models, and hand-corrected on \gtPagesCorrected{} of
\nPages{} pages (Section~\ref{subsec:ground_truth}). The drafts against the reviewed
reference yield a CER of \gtDraftCerT{}, and an entry F1 of \gtDraftEntryFX{}
(Table~\ref{tab:app_gt_review}). Although I hand-corrected the drafted GT, the results
may nevertheless favor Sol in levels, and the draft may also affect within-model
contrasts.

The paper is also limited by the number of benchmark pages and how they were chosen.
There are ten pages per source and task, and \nClustersT{} clusters per task. For the
three single-volume sources (Basel, Michelin, Oxford), the bootstrap resamples pages,
which may lead to under-coverage of the intervals \parencite{bowyer2025}. The one-shot
runs came last, after the agentic and sweep results were known, and the sweep
configuration was chosen on a pilot of 18 benchmark pages.

There is also no tiled one-call condition, so the gains on poorly read pages may owe
more to full-resolution crops than to the loop, and the gains of the validator and of
zoomed re-reading are effectively measured together. Each page is its own session, so
cross-page handoff and compaction are untested. The benchmark covers printed pages only
and says nothing about handwriting. Public datasets may be in training data
\parencite{levchenkoEvaluatingLLMsHistorical2025, humphries2025}. Hosted models and
routes change, so I report dates and identifiers but claim no exact replication.

\section{Conclusion}
\label{sec:conclusion}

This paper has asked a simple question: does an LLM agent that views the page, zooms
into doubtful regions, and validates before moving on beat one call with the same prompt
(apart from the loop instructions), image, model, and schema on the same page? The paper
has answered this question on \nPages{} pages from six different sources, with six
models and two repeats. The result depends on the source and on the model. Two of
\nFamily{} contrasts survive Holm, both driven by sources where one call visibly fails.
The only significant results are found for Claude Haiku 5.5---on transcription its CER
falls from \cerToneshotstdHaiku{} to \cerTagenticHaiku{}, and this result is driven
almost entirely by stark reductions in CER on the \emph{Reichsanzeiger}---and GPT-6.1
Sol, whose entry F1 on extraction rises from \entryFXoneshotstdSol{} to
\entryFXagenticSol{}, mostly on the cookery bibliography and the \emph{Reichsanzeiger}.
In the other contrasts, there is no detectable gain over one call, at
\costRatioMinT{}--\costRatioMaxT{} times the cost in transcription and
\costRatioMinX{}--\costRatioMaxX{} in extraction. For the sweep condition, there is no
detectable gain over the default loop in any of its \nFamily{} contrasts, at
\sweepRatioMin{}--\sweepRatioMax{} times its cost. Importantly, no detectable gain is
not no gain, and the intervals are wide.

The clearest benefit of the agentic loop is that it turns most near-empty answers into
readings. Their number falls from \nNearEmptyOneshot{} with one call to
\nNearEmptyAgentic{} agentic, but the loop brings some failures of its own, in
particular dropped text and unrequested markup. What moves error more than the workflow
is model choice: the one-call CER ranges from \cerToneshotstdSol{} for Sol to
\cerToneshotstdLuna{} for Luna. The grading of markup leaves raw CER
\markupRatiooneshotstdLuna{} to \markupRatiosweepSol{} times the stripped CER, depending
on the model and condition in question.

For historians, it makes sense to run a small pilot first and to use the agent where one
call visibly fails. A hand-checked sample and the run record are needed either way
(Section~\ref{subsec:framework}).

Several extensions would sharpen these results. First, the benchmark lacks conditions
that would separate the parts of the loop. A tiled one-call condition would separate
resolution from the loop, ablations would separate the zoom from the validator and the
instructions, and an agentic correction of OCR text, in which the agent starts from an
OCR draft instead of an empty file, would show whether the loop can also repair a cheap
first reading. Second, more pages and more runs per page would narrow the intervals that
leave ten of the \nFamily{} main contrasts undecided. Third, handwriting and longer
documents, where notes across pages may matter, remain untested. Finally, the agentic
gain should be measured again as new models appear. If small models keep becoming more
capable and cheaper, as conjectured in Section~\ref{subsec:outlook}, the cost factor of
the loop will apply to a small base, and the question of this paper may have a different
answer for the next generation of models. The benchmark can be rerun on the same pages
with the same scorer and analysis for that purpose. More generally, much larger
benchmarks for transcription and extraction tasks using LLMs on different historical
sources, with different workflows, are necessary to further assess the performance of
models for these tasks.

\subsection*{Note on AI use in this manuscript}

Claude Opus 5.5 (Anthropic) via Claude Code was used to assist with programming
Mabillon, the benchmark harness, and the analysis scripts, with searching for and
organizing relevant literature, and with copy-editing the manuscript. GPT-6.1 Sol
drafted the ground truth, which the author reviewed page by page
(Section~\ref{subsec:ground_truth}). The author takes full responsibility for the
content.

\subsection*{Disclosure statement}

The author developed Mabillon, which is released as open-source software under the MIT
license, and has no financial interest in it. No other potential conflict of interest
was reported by the author.

\subsection*{Funding}

This research received no specific grant from any funding agency in the public,
commercial, or not-for-profit sectors.

\subsection*{Data availability statement}

Mabillon is available at \url{https://github.com/Paullllllllllllllllll/Mabillon}. The
benchmark harness, ground truth, model predictions, scores, and run records
(Mabillon-eval v3.3.0) and the page images are not public because of the rights of
several sources (Online Appendix~\ref{app:data_handling}); they are available from the
author on request and, after acceptance, in a restricted Zenodo record.

\printbibliography

\clearpage
\startappendices
\makeatletter
\renewcommand{\@seccntformat}[1]{%
  \ifnum\pdfstrcmp{#1}{section}=0 Appendix\ \fi\csname the#1\endcsname\quad}
\makeatother
\section*{Online Appendix}
This appendix documents the benchmark behind the paper. Section~\ref{app:items}
describes the pages and their sources. Section~\ref{app:schemas} gives the schemas and
the scoring rules. Section~\ref{app:settings} lists the models, the settings, and the
prompts of both conditions. Section~\ref{app:validity} covers data handling, the
validity rules, and the incidents during the runs. Section~\ref{app:tables} adds results
the paper only summarizes. Section, table, and figure numbers without a letter refer to
the paper.

\section{Benchmark Items}
\label{app:items}

The benchmark consists of \nPages{} printed pages from six sources
(Table~\ref{tab:app_sources}). Each source contains ten transcription pages and ten
other pages for extraction. An identifier specifies the source, the task, and a running
number: \texttt{reich\_t\_02}. The manifest has one record per page. It lists the
original page identifier, the cluster (physical volume or issue), strata (language,
century, typeface, layout), the rights status, pixel size and hash of the image, context
files, extraction schema, and the paths of the draft and the reviewed ground truth (GT).
Manifest and pages are available on request.

Pages were selected randomly with a fixed seed (Section~\ref{subsec:sources}). The
development set pages of 04.10.2026 were omitted. These were from cookbooks, Michelin
guide and the Basel address book; for the cookbooks, the whole work was omitted. A
transcription page contains at least 100 letters in the source's existing transcription.
The Michelin pages were exempted, as they have their own filter (below).

\begin{table}[htbp]
\centering
\caption{The six sources of the benchmark.}
\label{tab:app_sources}
\begin{threeparttable}
\setstretch{1}\footnotesize
\setlength{\tabcolsep}{4pt}
\begin{tabular}{@{}L{0.25\linewidth}L{0.11\linewidth}L{0.21\linewidth}L{0.13\linewidth}r L{0.14\linewidth}@{}}
\toprule
Source & Period & Language & Typeface & Clusters & Extraction schema \\
\midrule
Printed cookbooks & 1500s--1800s & French, German (4 each); English, Italian (3); Dutch, Spanish (2); Latin, Portuguese (1) & roman 12, blackletter 7, italic 1 & 20 & recipe entries \\ \addlinespace[3pt]
\emph{Deutscher Reichsanzeiger} \parencite{schmidt2023reichsanzeiger} & 1820--1939 & German & blackletter & 20 & gazette notices \\ \addlinespace[3pt]
German city directories \parencite{greif2025} & 1753--1870 & German & blackletter 18, roman 2 & 10 & directory entries \\ \addlinespace[3pt]
Basel address book & 1900 & German & roman & 1 & directory entries \\ \addlinespace[3pt]
Michelin Red Guide France, English edition & 2008 & English, with French names & roman & 1 & guide listings \\ \addlinespace[3pt]
\textcite{oxford1913}, \emph{English Cookery Books to the Year 1850} & 1913 & English & roman & 1 & bibliographic entries \\
\bottomrule
\end{tabular}
\begin{tablenotes}[flushleft]
\footnotesize
\item \emph{Notes:} Each source contributes ten transcription and ten extraction
pages; language and typeface counts refer to all 20 pages of a source. A cluster
is a physical volume or issue: each cookbook page comes from a different work,
each \emph{Reichsanzeiger} page from a different issue, and the directory pages
from ten directories. \emph{Reichsanzeiger} is the series name of the dataset,
which also covers the earlier titles of the Prussian state gazette.
\item \emph{Sources:} Benchmark manifest (\texttt{bench/manifest.json}).
\end{tablenotes}
\end{threeparttable}
\end{table}

The draw is different per source. The cookbook pages were from the transcription GT of a
corpus of European printed cookbooks \parencite{goetz2026}. There were five pages per
century from 1500 to 1899, with language quotas per task. Typefaces and centuries were
balanced. Each page was from a different work. The \emph{Reichsanzeiger} pages were from
the GT dataset of \textcite{schmidt2023reichsanzeiger}. Most of their images are
microfilm frames with two pages side by side, so an item is one page cut from a frame.
The draw preferred a spread over decades and three layouts (tables, notices, running
text). There was one page per issue. The city directories were the ten three-page
samples of \textcite{greif2025}. Each gave one page per task. The Basel pages were from
one volume, the address book of 1900. The bibliography is one copy of
\textcite{oxford1913}. The extraction pages were body pages that open a dated entry. The
transcription pages were randomly selected from the rest.

Michelin pages are listing pages of the 2008 edition. Candidates are the pages of its
content range (102--2,011). A pixel filter selects text pages, as having at least eight
text-like tiles, a color fraction below .01 and a red fraction below .002. Town plans,
maps, photos and colored tables are dropped, yielding 1,182 pages. The content range is
split into ten equal parts. Each part gets one transcription and one extraction page.

The scans have different provenances and resolutions. Page widths in pixels are taken
from the manifest. Cookbook scans are library scans of 1,097--3,764 pixels (median
1,647). \emph{Reichsanzeiger} frames are from UB Mannheim with 3,765--5,396 pixels
(median 4,981). City directories are the page PDFs provided by \textcite{greif2025}.
They have 986--2,337 pixels (median 1,000), the lowest resolution of the benchmark.
Basel pages are scans from the archive with 2,300--2,650 pixels. Michelin pages are
rendered from the PDF of the Internet Archive digitization, with 1,416--1,424 pixels.
Oxford (1913) pages are rendered from a PDF that was scanned at 300 dpi, leading to
2,481 pixels.

Each item folder contains the context the GT draft was given
(Table~\ref{tab:app_context}). All conditions access the same files. Michelin context is
the same for all 20 pages. It requests one character per symbol in transcriptions and
fixes the distinction field wording using the labels of the edition's key.

\begin{table}[htbp]
\centering
\caption{Context given with each source.}
\label{tab:app_context}
\begin{threeparttable}
\setstretch{1}\footnotesize
\begin{tabular}{@{}L{0.22\linewidth}L{0.72\linewidth}@{}}
\toprule
Source & Context \\
\midrule
Printed cookbooks & Transcription: the work's transcription context from the
corpus pipeline. Extraction: none. \\
\emph{Reichsanzeiger} & None. \\
City directories & A note that the scan may show a facing page. \\
Basel address book & Transcription: a description of the address book, then the
facing-page note. Extraction: the facing-page note. \\
Michelin guide & The edition's codebook context, a description of the key image,
one character per symbol for transcriptions, and the wording of the distinction
field; the key image of the edition is attached. \\
Oxford (1913) & Transcription: a description of bibliographic pages.
Extraction: none. \\
\bottomrule
\end{tabular}
\begin{tablenotes}[flushleft]
\footnotesize
\item \emph{Notes:} The same context goes to the ground-truth draft, the one-shot
call, and the agentic run of a page.
\item \emph{Sources:} Item folders of the benchmark (\texttt{bench/inputs/}).
\end{tablenotes}
\end{threeparttable}
\end{table}

\FloatBarrier
\section{Schemas and Scoring Keys}
\label{app:schemas}

All conditions and the GT use one transcription schema. It is ChronoTranscriber's
Markdown schema \parencite{goetz2026} in its version of 02.10.2026 (commit
\texttt{d4a4afd}), called \texttt{markdown\_transcription\_schema}. Mabillon contains it
unmodified. The schema has four fields. The \texttt{image\_analysis} field describes the
layout and visible elements. The \texttt{transcription} field contains the Markdown of
the whole page. Two flags mark a page without text and a page that cannot be
transcribed. The description of the \texttt{transcription} field contains the rules. It
asks for all visible text, including headers, footers, and page numbers. It asks for
Markdown for emphasis and headings, and it specifies the format for page numbers and
footnotes. Only the \texttt{transcription} field is scored.

Transcription is scored in two ways (Section~\ref{subsec:metrics}). The raw variant only
applies Unicode normalization (NFC), unifies line endings, and removes trailing spaces.
The strip variant is applied to the reference and the prediction, so that plain OCR text
can be compared. It removes image markers with their description. It removes footnote
markers but keeps the footnote text. Tags are removed but the content is kept, so a
tagged page number is counted as the number. Heading, quote, and emphasis markers, table
rules, pipes, and backslash escapes are removed. HTML whitespace entities
(\texttt{\&nbsp;} and similar) are converted into spaces and whitespace is collapsed.
All other entities are kept as written. A missing prediction is counted as empty text,
which gives a CER of 1.

Extraction uses five schemas. All schemas share ChronoMiner's envelope of a flag that
there is no content and an array of entries. Entry fields are of two kinds
(Table~\ref{tab:app_schemas}). Most fields are as printed and keep spelling,
abbreviations, and punctuation. Some are normalized into a number, a date, or a
category.

\begin{table}[htbp]
\centering
\caption{Entry fields of the five extraction schemas.}
\label{tab:app_schemas}
\begin{threeparttable}
\setstretch{1}\footnotesize
\begin{tabular}{@{}L{0.18\linewidth}L{0.42\linewidth}L{0.34\linewidth}@{}}
\toprule
Schema & Fields as printed & Normalized fields \\
\midrule
Recipe entries & incipit (up to twelve words), title, ingredients (list), yield
& servings \\
Gazette notices & heading, issuer, date as printed, text & type (quotation,
official notice, advertisement, other), date (ISO 8601) \\
Directory entries & surname or firm, first names, occupation, address & street,
house number \\
Guide listings & name, locality, address, price as printed & distinction in
words, stars, lowest and highest price, currency (ISO 4217) \\
Bibliographic entries & title, author, place, publisher, year as printed & year
\\
\bottomrule
\end{tabular}
\begin{tablenotes}[flushleft]
\footnotesize
\item \emph{Notes:} Every field may be null except the incipit and the
ingredient list, the heading, type, and text of a notice, the surname, the name
and number of stars of a listing, and the title of a bibliographic entry. The
distinction in words is scored like a field as printed. The full schemas, with the field descriptions that serve as extraction rules, are
available on request with the benchmark.
\item \emph{Sources:} Extraction schemas of the benchmark
(\texttt{schemas/extraction/}).
\end{tablenotes}
\end{threeparttable}
\end{table}

For pair evaluation, predictions and GT entries are paired one to one by a key
(Table~\ref{tab:app_keys}). Keys are normalized and the bracketed numbers are dropped.
Predicted and GT entries are accepted as a pair if the keys are similar at or above the
schema threshold. Entries with a key where one is a prefix of the other and the shorter
key is at least 20 characters long are accepted. Ties are broken by the title for recipe
entries or the year for bibliographic entries. Pairing only determines which predicted
and GT entries are pairs. The fields are then scored. Unpaired predictions are false
positives and unpaired GT entries are false negatives. If a page has no GT entries, it
scores an F1 of 1 if the prediction is empty and 0 otherwise. If the output is missing
or unparsable, it scores an F1 of 0 and every filled GT field counts as a false
negative.

At the field level, a field as printed agrees at a normalized Levenshtein similarity of
at least .85. A normalized field agrees when the values are equal after type
normalization. List elements are paired one to one with the same threshold. A list field
with a single value counts as one element. Disagreements count as one false positive and
one false negative. Fields of unpaired entries count as false negatives or false
positives. The scores are micro and macro precision, recall, and F1 per schema. Null
agreement is the share of fields empty in the GT that are also empty in the prediction,
on paired entries.

\begin{table}[htbp]
\centering
\caption{Keys and thresholds for pairing extracted entries.}
\label{tab:app_keys}
\begin{threeparttable}
\setstretch{1}\footnotesize
\begin{tabular}{@{}L{0.30\linewidth}L{0.45\linewidth}r@{}}
\toprule
Schema & Key & Threshold \\
\midrule
Recipe entries & incipit (title breaks ties) & 0.50 \\
Gazette notices & heading & 0.70 \\
Directory entries & surname and first names & 0.85 \\
Guide listings & name & 0.85 \\
Bibliographic entries & title & 0.50 \\
\bottomrule
\end{tabular}
\begin{tablenotes}[flushleft]
\footnotesize
\item \emph{Notes:} Thresholds are normalized Levenshtein similarities. Keys
that are short and distinctive (names) take a high threshold; long keys that
the models may cut at different points (incipits, titles) take a low one.
\item \emph{Sources:} Scoring script of the benchmark
(\texttt{scripts/score\_bench.py}).
\end{tablenotes}
\end{threeparttable}
\end{table}

\FloatBarrier
\section{Run Settings and Prompts}
\label{app:settings}

\subsection{Models and Settings}
\label{app:models}

Table~\ref{tab:app_arms} lists the models, their identifiers, and the run dates. Access
differs by provider. Sol and Luna ran on the ChatGPT login through pi and are priced at
OpenAI's API rates (Table~\ref{tab:costs}). Opus and Haiku ran on the Anthropic API.
Qwen and Kimi ran on OpenRouter, each with one pinned provider
(Section~\ref{app:data_handling}). Reasoning is set to medium throughout. Kimi K3 is the
exception: it has no medium level and runs at high in every condition, so its agentic
contrast compares the same level. Images are sent at the largest accepted size, and the
fallback to smaller images is off (Section~\ref{subsec:images}).

The conditions ran on different Mabillon versions (Section~\ref{subsec:conditions}). The
agentic runs used 0.7.1 and 0.7.2, and the sweep used 0.9.0. The one-shot requests were
prepared with 0.9.0. All runs used pi 1.0.0 (Section~\ref{subsec:run_record}). The
agentic and sweep runs have the default tools: \texttt{read}, \texttt{write},
\texttt{edit}, \texttt{view}, and \texttt{verify}. Extraction adds
\texttt{add\_entries} and \texttt{update\_entry}. The soft cap is 30 tool calls per page
and the hard cap 40. Two pages run in parallel, and each page is its own document. A
watchdog stops a page and records it as failed in two cases. In the first, a model reply
overflows the context window and does not recover within three minutes. In the second,
the session log stays silent for 45 minutes. The watchdog did not fire in any run.

\begin{table}[htbp]
\centering
\caption{Models of the benchmark.}
\label{tab:app_arms}
\begin{threeparttable}
\setstretch{1}\footnotesize
\begin{tabular}{@{}l l l l l l@{}}
\toprule
Model & Identifier & Reasoning & One-shot & Agentic & Sweep \\
\midrule
GPT-6.1 Sol & \texttt{gpt-6.1-sol} & medium & 29.10. & 08.--09.10. & 15.10. \\
GPT-6 Luna & \texttt{gpt-6-luna} & medium & 29.10. & 08.--09.10. & 15.10. \\
Claude Opus 5.5 & \texttt{claude-opus-5-5} & medium & 29.10. & 08.10. & 25.--26.10. \\
Claude Haiku 5.5 & \texttt{claude-haiku-5-5} & medium & 29.10. & 08.10. & 25.--26.10. \\
Qwen 3.8 27B & \texttt{qwen/qwen3.8-27b} & medium & 29.10. & 09.--10.10. & 26.--28.10. \\
Kimi K3 & \texttt{moonshotai/kimi-k3} & high & 29.10. & 09.--11.10. & 27.--28.10. \\
\bottomrule
\end{tabular}
\begin{tablenotes}[flushleft]
\footnotesize
\item \emph{Notes:} The three right-hand columns give the days in 2026 on which
the runs of both repeats and both tasks took place, in local time.
Qwen 3.8 27B was served by DeepInfra in bf16 precision and Kimi K3 by Moonshot AI,
each pinned for all runs without fallback to other providers, through OpenRouter
endpoints with zero data retention.
\item \emph{Sources:} Run records of the benchmark (\texttt{runs/*/run\_record.json}).
\end{tablenotes}
\end{threeparttable}
\end{table}

\subsection{The One-Shot Condition}
\label{app:oneshot}

The one-shot condition is one call per page without tools. The request is built by the
same Mabillon code as the agentic run. Image, context, schema, reasoning level, and
provider pin are the same. The prompt differs only by the instructions that apply to the
loop.

The one-shot prompt is derived from the system prompt and the first page message of the
agentic run. The role sentence is rewritten to ask for an answer for the attached page.
Several parts are removed: the work organization, the tool descriptions, the unit file,
the commit step, the zoom hints, the session lines, the steps for comparing, correcting,
and verifying, and the completion section of the sweep. The method is kept without its
tool steps. For transcription, the model studies the page, transcribes in reading order,
and marks doubt. For extraction, it locates every entry and records the entries in
source order. The transcription rules (faithfulness before fluency, letter forms as
printed), the schema, and the item context are unchanged. An answer section is added. It
asks for one JSON object that conforms to the schema. The derivation script stops unless
every cut matches and the agentic and sweep runs of every model and repeat agree.

The listings below show the prompts of \texttt{reich\_t\_02} (transcription) and
\texttt{whitaker\_x\_03} (extraction). Neither page has item context, which would go
into the system prompt (Table~\ref{tab:app_context}). The prompts are as sent to Sol,
with three exceptions. The JSON Schema is omitted where marked, line breaks are added,
and the long-s spelling of ``so'' is bracketed, since this typeface has no long s. The
user message differs between models only in the image size shown and in the notes on
downscaling and padding.

\begingroup\footnotesize\singlespacing
\begin{verbatim}
System prompt, reich_t_02 (transcription)

You are Mabillon, an expert transcriber of historical documents: manuscripts, early modern
print, Fraktur and blackletter, tables and forms. You produce a faithful transcription of the
page attached to the message as one JSON object that is validated against a JSON schema.

## Answer
Return one JSON object that holds every schema field, and nothing else: image_analysis
(layout, columns, typeface or hand, languages, page number and catchword position, damage),
no_transcribable_text, transcription_not_possible, and transcription, the transcription of
the page. For a page without text, set no_transcribable_text to true and transcription to
null. Set transcription_not_possible to true only when the page has text that cannot be
transcribed at all (e.g. destroyed or completely illegible); transcription must then be null
as well.

## Method for each page
1. Study the full page attached to the message: layout, columns, script, marginalia, page
number, catchword, signature mark.
2. Transcribe the page in reading order.
3. Mark remaining doubt with <unclear>…</unclear> (best reading inside) or <gap/>. Never guess
silently.

## Transcription rules
- Task: Return a **markdown-converted, verbatim transcription** of the provided image.
- Scope — include everything: Transcribe **all** visible text and structural elements:
headers; footers; page numbers; tables; etc. unless exceptions are given in the system
instructions or additional context.
- Markdown formatting: Use markdown formatting for transcribing text, e.g., `*italic*` or
`**bold**`; `# Heading 1`, `## Heading 2`, etc.
- Equations: Convert any equations to **LaTeX** and enclose them in `$$ … $$`.
- Page numbers — exact format: Write page numbers appearing on headers and footers (not in
the main text or tables) like this example: `<page_number>9</page_number>`.
- Footnotes: Format footnotes (in the main text and in footers) like in this example:
`[^1]: My reference`.
- Images or diagrams: Indicate their presence with a detailed description in square brackets
pre-ceded by '!', e.g., `![Image: diagram of a cell]`.
- Layout preservation: **Preserve all line breaks** exactly as in the image.
- Multi-column text: Transcribe column by column (finish column 1 before column 2, etc.),
keep line breaks within columns intact.
- Cross-page continuity: This is likely one page of a multi-page document. **Preserve any
sentences that continue from the previous or to the next page exactly as shown.**
- Output format: Provide **only** the transcription. If **no transcribable text** is found,
output `null`.
- No fabrication: **Do not hallucinate.** Keep spelling, punctuation, and wording
**verbatim**.
- Faithfulness comes before fluency. Historical spellings, inconsistent spellings and apparent
errors are part of the source; reproduce them. Be especially careful with short common words,
where modern spellings creep in (e.g. "vnto", "haue", "[long-s spelling of so]"), and with
names and numbers.
- Do not complete text from memory of similar books, and do not translate or summarize.

## Schema (markdown_transcription_schema)
The answer must validate against this JSON Schema:
[omitted: JSON Schema with the four fields described in Appendix B; the description of
the field transcription repeats the rules from "Task" to "No fabrication" above]
\end{verbatim}
\noindent\begin{minipage}{\linewidth}
\begin{verbatim}

User message (Sol)

Page p0001: full page; source 4951x6568 px (region 4951x6568 px), shown at 4764x6319 px.

[image 1 attached below]

Return the JSON object for this page.
\end{verbatim}
\end{minipage}
\endgroup
\medskip

\begingroup\footnotesize\singlespacing
\begin{verbatim}
System prompt, whitaker_x_03 (extraction)

You are Mabillon, an expert in extracting structured data from historical documents. You
record every entry of the kind defined by the schema below on the page attached to the
message, as JSON validated against that schema.

## Answer
Return one JSON object that conforms to the schema, and nothing else, typically
{"contains_no_content_of_requested_type": false, "entries": [...]}. If the page has nothing
of the requested kind, set contains_no_content_of_requested_type to true and entries to [].

## Entries that cross page boundaries
- An entry belongs to the page where it begins.

## Method for each page
1. Study the page attached to the message and locate every entry of the requested kind, top
to bottom, including margins.
2. Record all entries in source order, following the field descriptions in the schema
exactly.

## Extraction rules
- The schema's field descriptions define what each field means and how to fill it; they
override habits.
- Use null where the schema allows it and the source gives no value. Never invent values.
- Fields described as verbatim or original must reproduce the source exactly (spelling,
abbreviations, punctuation, line content); normalized, modernized or translated forms belong
only in fields meant for them.
- Do not drop entries: long pages often contain many entries. Count them before you answer.

## Schema (BenchBibliographicEntries)
[omitted: JSON Schema with the entry fields title, author, place, publisher, year_printed,
and year, described in Appendix B]
\end{verbatim}
\noindent\begin{minipage}{\linewidth}
\begin{verbatim}

User message (Sol)

Page p0001: full page; source 2481x3508 px (region 2481x3508 px), shown at 2481x3508 px.

[image 1 attached below]

Return the JSON object for this page.
\end{verbatim}
\end{minipage}
\endgroup
\medskip

Each call uses the provider's native structured output on the schema. The Anthropic
calls set the \texttt{json\_schema} output format, adaptive thinking, and the effort
setting. Sol and Luna go through the Responses API via a local proxy to the ChatGPT
login. The system prompt is sent as instructions, with a strict JSON-schema text format
and the reasoning effort. The OpenRouter calls set a strict JSON-schema response format
and the reasoning effort. Their provider object pins the provider and forbids fallbacks;
for Qwen it also pins the quantization.

The answer is parsed and validated against the item's schema. A schema-invalid answer is
scored as returned, and an answer that is not JSON counts as missing. An OpenRouter
answer cut off at the output limit (stop reason \texttt{length}) is kept and not
retried. A call that fails with a provider error is repeated once at once and then
counts as failed. After a rate limit or a server error, it is first resent after 60,
120, 300, and 600 seconds.

\subsection{The Agentic Condition}
\label{app:agentic}

The agentic condition uses Mabillon's own system prompt, whose hash is in every run
record. The prompt has six parts. The first states role and task: a faithful
transcription, or every entry of the schema's kind. The second is the unit protocol. It
asks for one page at a time and a commit with \texttt{verify} and \texttt{final=true}.
Committed pages are final, there is a tool budget, and no user answers questions. The
third part describes each tool. The fourth is the method, which depends on the task. In
transcription, the agent studies the page, transcribes in reading order, and compares
line by line. It zooms into uncertain passages, marks doubt, verifies, and commits. In
extraction, the agent locates every entry and adds the entries in small batches. It
checks every field, zooms into names, numbers, abbreviations, and faint passages,
verifies, and commits. The fifth part gives the rules: faithfulness before fluency, no
completion from memory, nulls instead of invented values, and no dropped entries. The
last part is the full schema and the item context. The prompt is in Mabillon's public
source, and the derived one-shot prompts are available on request.

The sweep prompt (Mabillon 0.9.0) changes the method and the ending. The agent checks
the page in overlapping bands and magnifies only as far as needed. A completion section
follows the prompting guides of OpenAI and Anthropic \parencite{openai2026gpt6,
anthropic2026opus55}. It states an explicit completion condition, asks the agent to
persist until it holds, and allows one verification after the last change. It also asks
the agent to mark what the source cannot settle, as the transcription rules require. The
section is the same for all six models.

\subsection{Baselines}
\label{app:baselines}

The three baselines run locally, once each, without a model API. The first is
Tesseract~5.5 \parencite{smith2007} with automatic page segmentation
(\texttt{--psm 3}). Its language packs follow the page. Up to the eighteenth century, a
historical pack is added where one exists (Middle English, Middle French, old Italian,
old Spanish). On blackletter pages, the Fraktur model comes first. The second baseline
is Kraken~7.1.1 \parencite{kiessling2019} with CATMuS-Print Large
\parencite{gabay2024catmusprint}. This model covers printed text of the sixteenth to
twenty-first century in Western European languages. It runs after Kraken's default
baseline segmentation.

The third baseline is GLiNER2 \parencite{zaratiana2025} on the page's Tesseract text.
Its labels are the printed fields of the schema and the schema's categories, at a
confidence threshold of .5. Normalized fields come from deterministic parsers for
integers, prices, years (including Roman numerals), dates, stars, and currency symbols.
A field without a parser stays null. GLiNER2 returns spans of at most eight words. Long
fields such as the notice text and the recipe incipit are therefore truncated, which
limits the baseline there.

\FloatBarrier
\section{Data Handling, Validity, and Incidents}
\label{app:validity}

\subsection{Data Handling}
\label{app:data_handling}

For the closed models, training on user data was disabled. The open-weight models ran
on OpenRouter endpoints with zero data retention. Data collection was denied, each model
had one pinned provider, and fallbacks were off. The harness, the GT, the predictions, the
scores, and the run records are those of Mabillon-eval v3.3.0. The pages, the GT, and
the per-page outputs are available on request. A restricted Zenodo record will follow
after acceptance.

Rights differ by source. The \emph{Reichsanzeiger} GT is under CC0 or CC BY 4.0
\parencite{schmidt2023reichsanzeiger}, but the terms of its scans are not recorded. The
cookbook scans are of works in the public domain, and the terms of the holding libraries
are not recorded. The city directories \parencite{greif2025} state no license for the
scans. The repository that distributes them carries an MIT license, but the images are
library digitizations. The Basel archive requires authorization to publish its scans.
\textcite{oxford1913} is in the public domain by age. The Michelin guide is proprietary.

\subsection{Validity Rules}
\label{app:validity_rules}

Every run writes a record, and the analysis checks the record before it uses the scores.
A run is invalid, excluded, and rerun in seven cases. The Mabillon checkout had
uncommitted changes at the start or the end. The implementation commit changed during
the run to one outside the frozen versions. The compiled code was older than its source.
An input file no longer matched its recorded hash. An image fell back to a smaller
profile. A session of an open-weight model lacked the provider pin, allowed fallbacks, or
did not deny data collection. The recorded settings differ between the repeats of a run.

Two events are recorded as notes and do not invalidate a run. One is a session without
a recorded serving provider that a later served session of the same page superseded.
The other is a refused attempt whose pages a later attempt ran.

An agentic page that fails with a provider error is retried once at once. Pages that
still fail run in a later pass of the same run, and completed pages are not touched. The
one-shot retries are described in Section~\ref{app:oneshot}. The scorer has two guards.
It stops if a run's pages differ from the manifest's, or if an image hash differs from
the recorded one. Rescoring needs only the predictions, the ground truth, and the
manifest. It makes no model call and reads no page image. Hosted models change, so the
runs are documented and exact reproduction is not claimed.

\subsection{Incidents}
\label{app:incidents}

One incident changed a setting. It concerned the image size of Kimi K3 in the agentic
condition. OpenRouter refuses Kimi requests with images above 30 MB in total, and
Mabillon 0.7.1 allowed 32 MB for open-weight requests. Agentic sessions accumulate
enlarged views of dense pages, and three pages of repeat 1 failed on this limit.
Mabillon 0.7.2 lowers the budget to 28 MB for Kimi via OpenRouter. The oldest views of
the current page are dropped first. Other models are not affected. Two of the pages
passed on a retry under 0.7.1 and the third under 0.7.2. The second agentic repeats of
both open-weight models ran under 0.7.2.

Other runs were interrupted without a change of settings. Pages were stopped by an
account's spending or usage limit (Kimi, Sol, Luna, Opus, Haiku) or by a terminated
session (Kimi). They were rerun under the same settings, and completed pages were kept.

The validity flags were refined once. Refused attempts and sessions without a serving
provider were first recorded as problems, which flagged Kimi's agentic runs as invalid.
Under the refined rule, a problem that a later successful attempt on the same page
supersedes is a note. The records were revalidated from the stored state without model
calls. All \nRunsLLM{} LLM runs are valid. OpenRouter answers that stop early (finish
reason \texttt{stop}) are kept and scored. They count as failures of the run, not as
incidents (Section~\ref{subsec:res_failures}).

\FloatBarrier
\section{Additional Results}
\label{app:tables}

This section gives results that the paper summarizes or leaves out. The tables are
built from the same analysis outputs as the paper's numbers, so the two agree.

\subsection{Contrasts by Source}
\label{subsec:app_by_source}

Table~\ref{tab:app_by_source} splits both families by source. Each cell is a difference
of source means over ten pages and two repeats. The cells are point estimates without
intervals, since the tests pool the sources (Section~\ref{subsec:res_contrasts}). That
section also reads the two significant contrasts and Kimi's by source.

Three patterns stand out for the other models in the main family. In transcription, the
\emph{Reichsanzeiger} difference is negative for every model except Sol
($\effStdTLunaReich$ Luna, $\effStdTOpusReich$ Opus, $\effStdTQwenReich$ Qwen,
$\effStdTKimiReich$ Kimi; Sol \effStdTSolReich{}). Luna loses on the bibliography
(\effStdTLunaWhitaker{}), which is the page \texttt{whitaker\_t\_06}
(Section~\ref{subsec:res_failures}). In extraction, the bibliography is positive for all
six models, from \effStdXHaikuWhitaker{} (Haiku) to \effStdXSolWhitaker{} (Sol). In the
second family (Panels C and D), the largest transcription difference is again Haiku's on
the \emph{Reichsanzeiger}. No extraction cell comes near Sol's bibliography gain of
Panel B.

\begin{table}[htbp]
\centering
\caption{Contrasts of both families by source and model.}
\label{tab:app_by_source}
\begin{threeparttable}
\setstretch{1}\footnotesize
\begin{tabular}{@{}l r r r r r r@{}}
\toprule
Source & Sol & Luna & Opus & Haiku & Qwen & Kimi \\
\midrule
\multicolumn{7}{@{}l}{\emph{Panel A. Transcription, agentic minus one-shot (CER strip)}} \\
Printed cookbooks & $-$0.061 & $-$0.005 & $-$0.021 & $-$0.013 & 0.002 & $-$0.064 \\
\emph{Reichsanzeiger} & 0.014 & $-$0.086 & $-$0.057 & $-$0.318 & $-$0.062 & $-$0.076 \\
German city directories & $-$0.011 & 0.000 & $-$0.020 & $-$0.002 & $-$0.002 & $-$0.006 \\
Basel address book & $-$0.001 & $-$0.002 & 0.000 & $-$0.001 & $-$0.002 & 0.000 \\
Michelin Red Guide & $-$0.002 & $-$0.014 & $-$0.001 & $-$0.018 & $-$0.002 & $-$0.173 \\
Oxford (1913) & $-$0.003 & 0.053 & $-$0.013 & $-$0.010 & 0.014 & $-$0.086 \\
\midrule
\multicolumn{7}{@{}l}{\emph{Panel B. Extraction, agentic minus one-shot (entry F1)}} \\
Printed cookbooks & 0.000 & $-$0.047 & 0.007 & $-$0.050 & $-$0.015 & 0.025 \\
\emph{Reichsanzeiger} & 0.086 & 0.005 & 0.004 & 0.054 & 0.086 & 0.095 \\
German city directories & 0.039 & 0.045 & 0.041 & 0.008 & $-$0.027 & 0.009 \\
Basel address book & 0.000 & $-$0.090 & $-$0.010 & 0.002 & 0.103 & 0.024 \\
Michelin Red Guide & 0.000 & $-$0.033 & 0.000 & $-$0.023 & 0.031 & $-$0.005 \\
Oxford (1913) & 0.144 & 0.064 & 0.079 & 0.017 & 0.057 & 0.111 \\
\midrule
\multicolumn{7}{@{}l}{\emph{Panel C. Transcription, sweep minus agentic (CER strip)}} \\
Printed cookbooks & 0.001 & 0.006 & 0.001 & $-$0.002 & 0.003 & 0.046 \\
\emph{Reichsanzeiger} & $-$0.002 & $-$0.022 & 0.004 & $-$0.090 & 0.017 & 0.002 \\
German city directories & $-$0.007 & $-$0.003 & $-$0.005 & 0.000 & 0.005 & 0.006 \\
Basel address book & 0.000 & 0.002 & 0.000 & 0.001 & 0.001 & 0.000 \\
Michelin Red Guide & 0.001 & 0.003 & 0.000 & $-$0.003 & 0.000 & 0.000 \\
Oxford (1913) & 0.002 & $-$0.027 & 0.001 & 0.015 & $-$0.007 & $-$0.004 \\
\midrule
\multicolumn{7}{@{}l}{\emph{Panel D. Extraction, sweep minus agentic (entry F1)}} \\
Printed cookbooks & 0.000 & 0.033 & 0.000 & $-$0.056 & 0.012 & $-$0.050 \\
\emph{Reichsanzeiger} & $-$0.005 & 0.032 & 0.059 & 0.001 & $-$0.054 & $-$0.039 \\
German city directories & $-$0.017 & 0.006 & $-$0.009 & 0.004 & 0.042 & 0.024 \\
Basel address book & 0.011 & 0.051 & 0.004 & 0.044 & 0.011 & 0.012 \\
Michelin Red Guide & 0.000 & 0.033 & 0.000 & 0.006 & $-$0.040 & 0.000 \\
Oxford (1913) & 0.001 & 0.015 & 0.012 & 0.017 & $-$0.061 & 0.017 \\
\bottomrule
\end{tabular}
\begin{tablenotes}[flushleft]
\footnotesize
\item \emph{Notes:} Differences of source means between two conditions of the same model on the same ten pages, each page averaged over two repeats. A negative CER difference and a positive F1 difference favor the first-named condition. The differences are point estimates without intervals; the tests of the two families pool all sources.
\item \emph{Sources:} Benchmark runs; \texttt{analysis/by\_source.csv}.
\end{tablenotes}
\end{threeparttable}
\end{table}

\FloatBarrier

\subsection{CER Variants and Long s}
\label{subsec:app_cer_variants}

Table~\ref{tab:app_cer_variants} gives three CERs per model and condition. Strip removes
markup before scoring and is the main metric (Section~\ref{subsec:metrics}). Raw grades
the markup, after Unicode normalization only. Folded is strip with every long s replaced
by s in both texts. Folding lowers every cell by construction. Its distance to strip
shows how much of the error is a letter form. Section~\ref{subsec:res_process} gives the
effect on the main family.

The last column of each condition counts the long s per page. The count is over the
\nLongsPages{} pages whose reference has a long s, where the reference has \longsGT{}
per page. Tesseract keeps \longsTtesseractTesseract{} and Kraken with CATMuS-Print
\longsTkrakenCatmusPrint{}.

\begin{table}[htbp]
\centering
\caption{CER variants and long s in the transcriptions, by model and condition.}
\label{tab:app_cer_variants}
\begin{threeparttable}
\setstretch{1}\footnotesize
\setlength{\tabcolsep}{4pt}
\begin{tabular}{@{}l r r r r r r r r r r r r@{}}
\toprule
 & \multicolumn{4}{c}{One-shot} & \multicolumn{4}{c}{Agentic} & \multicolumn{4}{c}{Sweep} \\
\cmidrule(l){2-5}\cmidrule(l){6-9}\cmidrule(l){10-13}
Model & Strip & Raw & Folded & Long s & Strip & Raw & Folded & Long s & Strip & Raw & Folded & Long s \\
\midrule
Sol & 0.035 & 0.066 & 0.028 & 15.7 & 0.025 & 0.057 & 0.020 & 26.1 & 0.024 & 0.057 & 0.020 & 44.9 \\
Luna & 0.184 & 0.225 & 0.175 & 6.3 & 0.175 & 0.216 & 0.165 & 3.8 & 0.168 & 0.210 & 0.158 & 0.8 \\
Opus & 0.046 & 0.079 & 0.036 & 5.8 & 0.028 & 0.060 & 0.024 & 61.1 & 0.028 & 0.061 & 0.024 & 38.8 \\
Haiku & 0.137 & 0.181 & 0.129 & 13.3 & 0.077 & 0.131 & 0.066 & 6.7 & 0.064 & 0.116 & 0.053 & 9.3 \\
Qwen & 0.068 & 0.110 & 0.063 & 51.5 & 0.059 & 0.112 & 0.052 & 41.2 & 0.063 & 0.113 & 0.055 & 32.7 \\
Kimi & 0.112 & 0.146 & 0.102 & 8.3 & 0.045 & 0.092 & 0.036 & 23.6 & 0.053 & 0.096 & 0.044 & 27.8 \\
\bottomrule
\end{tabular}
\begin{tablenotes}[flushleft]
\footnotesize
\item \emph{Notes:} Means over the transcription pages and two repeats. Strip compares the texts without markup, raw after Unicode normalization only, and folded is the strip variant with every long s replaced by s in both texts. Long s is the mean number of long s per page on the 28 pages whose ground truth has it, where the ground truth holds 155.07 per page. The scorer does not mark ambiguous symbols, so no variant excludes them.
\item \emph{Sources:} Benchmark runs; \texttt{analysis/long\_s.csv}, \texttt{analysis/means.csv}.
\end{tablenotes}
\end{threeparttable}
\end{table}

\FloatBarrier

\subsection{Ground-Truth Review}
\label{subsec:app_gt_review}

Table~\ref{tab:app_gt_review} shows the review of the Sol drafts by source. The review
changed \gtPagesCorrected{} of the \nPages{} pages and accepted \gtPagesUnchanged{} as
drafted. The columns give the pages corrected, the changed lines (transcription) or
fields (extraction) in the review log, and the score of the draft against the reviewed
reference.

The transcription drafts have a CER of \gtDraftCerT{} against the reviewed reference
over all sources. The \emph{Reichsanzeiger} drafts are furthest from it
(\gtDraftCerTReich{}). The city directories (\gtDraftCerTGreif{}) and the cookbooks
(\gtDraftCerTRecipe{}) follow. Oxford (1913) at \gtDraftCerTWhitaker{} and Michelin at
\gtDraftCerTMichelin{} are closest. The extraction drafts reach an entry F1 of
\gtDraftEntryFX{} and a field F1 of \gtDraftFieldFX{} over all sources. The cookery
bibliography is furthest, with an entry F1 of \gtDraftEntryFXWhitaker{} and a field F1
of \gtDraftFieldFXWhitaker{}. For the cookbooks, the review kept every entry of the
drafts (entry F1 \gtDraftEntryFXRecipe{}) and corrected fields (field F1
\gtDraftFieldFXRecipe{}). Section~\ref{subsec:ground_truth} describes the procedure, and
Section~\ref{subsec:limitations} the consequence for Sol's levels.

\begin{table}[htbp]
\centering
\caption{Ground-truth review by source.}
\label{tab:app_gt_review}
\begin{threeparttable}
\setstretch{1}\footnotesize
\begin{tabular}{@{}l r r r r r r r@{}}
\toprule
 & \multicolumn{3}{c}{Transcription} & \multicolumn{4}{c}{Extraction} \\
\cmidrule(l){2-4}\cmidrule(l){5-8}
Source & Corrected & Lines & CER & Corrected & Fields & Entry F1 & Field F1 \\
\midrule
Printed cookbooks & 10 of 10 & 85 & 0.036 & 7 of 10 & 28 & 1.000 & 0.967 \\
\emph{Reichsanzeiger} & 10 of 10 & 817 & 0.072 & 10 of 10 & 426 & 0.985 & 0.955 \\
German city directories & 10 of 10 & 156 & 0.050 & 10 of 10 & 419 & 0.977 & 0.923 \\
Basel address book & 10 of 10 & 130 & 0.012 & 10 of 10 & 88 & 0.968 & 0.963 \\
Michelin Red Guide & 10 of 10 & 98 & 0.003 & 8 of 10 & 29 & 0.983 & 0.962 \\
Oxford (1913) & 8 of 10 & 24 & 0.001 & 8 of 10 & 41 & 0.920 & 0.843 \\
\midrule
All sources & 58 of 60 & 1,310 & 0.029 & 53 of 60 & 1,031 & 0.972 & 0.935 \\
\bottomrule
\end{tabular}
\begin{tablenotes}[flushleft]
\footnotesize
\item \emph{Notes:} Corrected counts the pages whose reviewed ground truth differs from the GPT-6.1 Sol draft. Lines and fields count the records of the review log, one per changed line of a transcription or changed field of an extraction. CER (strip), entry F1 and field F1 score the drafts against the reviewed ground truth with the benchmark's scorer, as means over the ten pages of a source.
\item \emph{Sources:} Review log and ground truth of the benchmark (\texttt{bench/review/}, \texttt{bench/gt/}); \texttt{analysis/gt\_review.csv}.
\end{tablenotes}
\end{threeparttable}
\end{table}

\FloatBarrier

\subsection{Tool Use}
\label{subsec:app_tool_use}

Table~\ref{tab:app_tool_use} gives the tool use per page in the agentic condition. The
values are means per page over both repeats, counted in all sessions of a page. Calls
are all tool calls, and views are calls of the view tool. Edits are edit calls and, in
extraction, updates of a written entry. Checks are verify calls that do not commit.

In transcription, the open-weight models call the view tool more than twice as often as
any closed model. Among the closed models, Sol edits and checks most. In extraction, the
view tool is used on \shareViewToolXQwenPct{} of Qwen's pages, \shareViewToolXKimiPct{}
of Kimi's, \shareViewToolXSolPct{} of Sol's, \shareViewToolXOpusPct{} of Opus's,
\shareViewToolXHaikuPct{} of Haiku's, and \shareViewToolXLunaPct{} of Luna's.
Section~\ref{subsec:res_process} relates tool use to the gain with rank correlations.
The shares of pages with at least one view, edit, or check are in
\texttt{analysis/tool\_use.csv}.

\begin{table}[htbp]
\centering
\caption{Tool use per page in the agentic condition, by model and task.}
\label{tab:app_tool_use}
\begin{threeparttable}
\setstretch{1}\footnotesize
\begin{tabular}{@{}l r r r r r r r r@{}}
\toprule
 & \multicolumn{4}{c}{Transcription} & \multicolumn{4}{c}{Extraction} \\
\cmidrule(l){2-5}\cmidrule(l){6-9}
Model & Calls & Views & Edits & Checks & Calls & Views & Edits & Checks \\
\midrule
GPT-6.1 Sol & 9.66 & 5.24 & 1.33 & 1.00 & 8.14 & 2.54 & 1.12 & 0.97 \\
GPT-6 Luna & 3.73 & 0.84 & 0.28 & 0.57 & 6.72 & 0.72 & 0.16 & 0.43 \\
Claude Opus 5.5 & 7.33 & 3.99 & 0.97 & 0.14 & 7.22 & 3.09 & 0.17 & 0.40 \\
Claude Haiku 5.5 & 5.12 & 2.17 & 0.32 & 0.54 & 5.83 & 2.22 & 0.17 & 0.71 \\
Qwen 3.8 27B & 17.43 & 13.71 & 0.82 & 0.38 & 10.93 & 6.58 & 0.33 & 0.44 \\
Kimi K3 & 19.29 & 15.17 & 0.37 & 0.76 & 14.07 & 7.23 & 0.07 & 0.69 \\
\bottomrule
\end{tabular}
\begin{tablenotes}[flushleft]
\footnotesize
\item \emph{Notes:} Means per page over the pages of both repeats, counted in all agent sessions of a page. Calls are all tool calls; views are calls of the view tool; edits are calls of the edit tool and, in extraction, of the tool that updates a written entry; checks are verify calls without the final flag, that is, verifications that do not commit the unit.
\item \emph{Sources:} Agent session logs of the benchmark runs; \texttt{analysis/tool\_use\_pages.csv}.
\end{tablenotes}
\end{threeparttable}
\end{table}

\FloatBarrier

\subsection{WER}
\label{subsec:app_wer}

Table~\ref{tab:app_wer} gives the WER without markup for every system. The order of the
models is the same as in the paper: Sol and Opus come first and Luna last in every
condition. The WER lies above the CER throughout, since one wrong character makes a
wrong word. The CER with markup graded is in Table~\ref{tab:means}, Panel B.

\begin{table}[htbp]
\centering
\caption{WER by model and condition (markup not graded).}
\label{tab:app_wer}
\begin{threeparttable}
\setstretch{1}\footnotesize
\begin{tabular}{@{}l r r r@{}}
\toprule
Model & One-shot & Agentic & Sweep \\
\midrule
GPT-6.1 Sol & \werToneshotstdSol & \werTagenticSol & \werTsweepSol \\
GPT-6 Luna & \werToneshotstdLuna & \werTagenticLuna & \werTsweepLuna \\
Claude Opus 5.5 & \werToneshotstdOpus & \werTagenticOpus & \werTsweepOpus \\
Claude Haiku 5.5 & \werToneshotstdHaiku & \werTagenticHaiku & \werTsweepHaiku \\
Qwen 3.8 27B & \werToneshotstdQwen & \werTagenticQwen & \werTsweepQwen \\
Kimi K3 & \werToneshotstdKimi & \werTagenticKimi & \werTsweepKimi \\
\midrule
Tesseract 5.5 & \werTtesseractTesseract & & \\
Kraken (CATMuS-Print) & \werTkrakenCatmusPrint & & \\
\bottomrule
\end{tabular}
\begin{tablenotes}[flushleft]
\footnotesize
\item \emph{Notes:} Means over \nPagesT{} transcription pages and two
repeats; the 95\% intervals are in \texttt{analysis/means.csv}. Tesseract and
Kraken ran once.
\item \emph{Sources:} Benchmark runs; \texttt{analysis/means.csv}.
\end{tablenotes}
\end{threeparttable}
\end{table}

\FloatBarrier

\subsection{Field-Level Extraction Scores}
\label{subsec:app_fields}

Table~\ref{tab:app_fields} gives the micro F1 and the null agreement by schema, one
level below entry F1. The micro F1 is over all fields of a schema, with both repeats
pooled. Fields of unpaired entries count as errors. Null agreement is the share of
fields empty in the reference that the model also left empty, on paired entries.

Two schemas score lowest. The bibliographic entries have the lowest field F1 for Sol,
Opus, Qwen, and Kimi in every condition. The gazette notices are lowest for Luna in
every condition and for Haiku with one call. On the bibliographic entries, the field F1
is higher in the agentic run than with one call for all six models. The Michelin null
agreement is low for Qwen and Kimi in every condition, and for Luna in the sweep. These
models often fill fields that the guide leaves empty.

\begin{table}[htbp]
\centering
\caption{Field-level extraction scores by schema, model and condition.}
\label{tab:app_fields}
\begin{threeparttable}
\setstretch{1}\footnotesize
\begin{tabular}{@{}l r r r r r r@{}}
\toprule
 & \multicolumn{2}{c}{One-shot} & \multicolumn{2}{c}{Agentic} & \multicolumn{2}{c}{Sweep} \\
\cmidrule(l){2-3}\cmidrule(l){4-5}\cmidrule(l){6-7}
Model & F1 & Null & F1 & Null & F1 & Null \\
\midrule
\multicolumn{7}{@{}l}{\emph{Recipe entries (printed cookbooks)}} \\
GPT-6.1 Sol & 0.917 & 0.991 & 0.883 & 0.973 & 0.899 & 0.973 \\
GPT-6 Luna & 0.651 & 0.978 & 0.597 & 0.962 & 0.663 & 0.952 \\
Claude Opus 5.5 & 0.909 & 0.991 & 0.957 & 1.000 & 0.947 & 1.000 \\
Claude Haiku 5.5 & 0.831 & 0.945 & 0.775 & 0.970 & 0.767 & 1.000 \\
Qwen 3.8 27B & 0.732 & 0.981 & 0.749 & 0.962 & 0.711 & 0.982 \\
Kimi K3 & 0.819 & 0.971 & 0.891 & 0.964 & 0.821 & 0.969 \\
\midrule
\multicolumn{7}{@{}l}{\emph{Gazette notices (\emph{Reichsanzeiger})}} \\
GPT-6.1 Sol & 0.839 & 1.000 & 0.859 & 0.931 & 0.871 & 0.981 \\
GPT-6 Luna & 0.157 & 0.659 & 0.123 & 0.795 & 0.128 & 0.778 \\
Claude Opus 5.5 & 0.751 & 0.970 & 0.745 & 0.983 & 0.748 & 0.956 \\
Claude Haiku 5.5 & 0.424 & 0.974 & 0.599 & 0.949 & 0.607 & 0.974 \\
Qwen 3.8 27B & 0.507 & 0.844 & 0.597 & 0.954 & 0.539 & 0.909 \\
Kimi K3 & 0.524 & 0.866 & 0.582 & 0.938 & 0.586 & 0.917 \\
\midrule
\multicolumn{7}{@{}l}{\emph{Directory entries (German city directories, Basel)}} \\
GPT-6.1 Sol & 0.899 & 0.973 & 0.913 & 0.973 & 0.921 & 0.976 \\
GPT-6 Luna & 0.522 & 0.902 & 0.477 & 0.919 & 0.501 & 0.902 \\
Claude Opus 5.5 & 0.877 & 0.879 & 0.886 & 0.966 & 0.887 & 0.962 \\
Claude Haiku 5.5 & 0.656 & 0.901 & 0.666 & 0.948 & 0.688 & 0.946 \\
Qwen 3.8 27B & 0.588 & 0.969 & 0.692 & 0.961 & 0.704 & 0.957 \\
Kimi K3 & 0.800 & 0.887 & 0.836 & 0.906 & 0.848 & 0.947 \\
\midrule
\multicolumn{7}{@{}l}{\emph{Guide listings (Michelin Red Guide)}} \\
GPT-6.1 Sol & 0.984 & 0.992 & 0.978 & 0.992 & 0.979 & 1.000 \\
GPT-6 Luna & 0.855 & 0.897 & 0.786 & 0.721 & 0.795 & 0.421 \\
Claude Opus 5.5 & 0.938 & 0.969 & 0.947 & 0.992 & 0.958 & 0.984 \\
Claude Haiku 5.5 & 0.811 & 0.953 & 0.812 & 0.984 & 0.793 & 0.984 \\
Qwen 3.8 27B & 0.806 & 0.407 & 0.824 & 0.328 & 0.772 & 0.570 \\
Kimi K3 & 0.809 & 0.450 & 0.837 & 0.539 & 0.861 & 0.602 \\
\midrule
\multicolumn{7}{@{}l}{\emph{Bibliographic entries (Oxford 1913)}} \\
GPT-6.1 Sol & 0.514 & 1.000 & 0.648 & 1.000 & 0.667 & 1.000 \\
GPT-6 Luna & 0.435 & 1.000 & 0.508 & 0.955 & 0.526 & 0.977 \\
Claude Opus 5.5 & 0.450 & 1.000 & 0.536 & 1.000 & 0.566 & 1.000 \\
Claude Haiku 5.5 & 0.453 & 1.000 & 0.488 & 1.000 & 0.491 & 1.000 \\
Qwen 3.8 27B & 0.384 & 1.000 & 0.428 & 1.000 & 0.396 & 1.000 \\
Kimi K3 & 0.338 & 0.939 & 0.508 & 1.000 & 0.527 & 1.000 \\
\bottomrule
\end{tabular}
\begin{tablenotes}[flushleft]
\footnotesize
\item \emph{Notes:} Micro F1 over all fields of a schema, with the field counts of both repeats pooled; fields of unpaired entries count as false negatives or false positives. Null is the null agreement: the share of fields empty in the ground truth that the model also left empty, on paired entries. Precision, recall, F1 and null agreement per field, the macro averages and the GLiNER2 baseline are in \texttt{analysis/fields.csv}.
\item \emph{Sources:} Benchmark runs; \texttt{analysis/fields.csv}.
\end{tablenotes}
\end{threeparttable}
\end{table}

\FloatBarrier

\end{document}